\documentclass[10pt,letterpaper]{article}
\usepackage{graphicx,booktabs,array,multirow,tabularx}
\usepackage{amsmath,amssymb,amsfonts,enumitem,placeins,url}
\newcommand{\papername}{DexGauge: Benchmarking Dexterous Manipulation Beyond Task Success}
\newcommand{\columnmath}[2]{#2}

\AtBeginDocument{%
}

\newcommand{\scorebest}[1]{#1}

\newcommand{\ntfamily}{\rmfamily}
\newcommand{\ntpad}{}

\newcommand{\ntheadrow}{}
\newcommand{\nthead}[1]{\textbf{#1}}
\newcommand{\ntsetup}[4]{%
  \normalfont\ntfamily\linespread{1}\fontsize{#1pt}{#2pt}\selectfont
  \setlength{\tabcolsep}{#3pt}\renewcommand{\arraystretch}{#4}%
  \setlength{\parindent}{0pt}\setlength{\parskip}{0pt}%
  \setlength{\heavyrulewidth}{.68pt}\setlength{\lightrulewidth}{.32pt}%
  \setlength{\cmidrulewidth}{.29pt}\setlength{\cmidrulekern}{2.5pt}%
  \setlength{\aboverulesep}{2.0pt}\setlength{\belowrulesep}{2.1pt}}
\newcommand{\ntpanel}[2]{\textbf{#1\enspace #2}}
\newcommand{\ntnotefont}{\normalfont\ntfamily\linespread{1}\fontsize{8.7pt}{10.6pt}\selectfont}
\newcommand{\ntlegend}[1]{%
  \if\relax\detokenize{#1}\relax\else
    \par\nobreak\vspace{1.5pt}%
    {\ntnotefont\raggedright\noindent #1\par}%
  \fi}
\newcommand{\ntcaption}[2]{\caption[#1]{#1\ntlegend{#2}}}
\newenvironment{natureinline}[2]{%
  \par\addvspace{6pt}\noindent\begin{minipage}{\linewidth}%
  {\normalfont\ntfamily\bfseries\fontsize{10.8pt}{12.8pt}\selectfont
   #1\ntlegend{#2}\par}%
  \vspace{4pt}\centering
}{\par\end{minipage}\par\addvspace{6pt}}

\usepackage[textwidth=6.75in,textheight=9.20in,top=0.90in,headheight=20pt,headsep=15pt,footskip=29pt]{geometry}
\usepackage{fontspec}
\usepackage{xcolor,fancyhdr,titlesec,caption}
\usepackage[numbers,sort&compress]{natbib}
\usepackage[colorlinks=true,linkcolor=black,urlcolor=black,citecolor=sectionblue,bookmarksnumbered=true]{hyperref}
\hypersetup{pdftitle={\papername},pdfsubject={Evaluating dexterous manipulation beyond task success},pdfkeywords={DexGauge, dexterous manipulation, tactile feedback, robot learning, simulation benchmarks},linktoc=all}
\DeclareMathSizes{8.5}{8}{6}{5}
\DeclareMathSizes{10.5}{10}{7}{5}
\DeclareMathSizes{11.5}{10.95}{8}{6}
\DeclareMathSizes{9.45}{9}{7}{5}
\DeclareMathSizes{7.45}{7}{5}{5}
\DeclareMathSizes{7.6}{8}{6}{5}
\DeclareMathSizes{7.65}{8}{6}{5}
\DeclareMathSizes{7.7}{8}{6}{5}
\DeclareMathSizes{7.8}{8}{6}{5}
\DeclareMathSizes{7.9}{8}{6}{5}
\DeclareMathSizes{8.2}{8}{6}{5}
\DeclareMathSizes{8.3}{8}{6}{5}
\DeclareMathSizes{8.45}{8}{6}{5}
\DeclareMathSizes{8.6}{9}{6}{5}
\DeclareMathSizes{8.65}{9}{6}{5}
\DeclareMathSizes{8.7}{9}{6}{5}
\DeclareMathSizes{8.8}{9}{6}{5}
\DeclareMathSizes{8.85}{9}{6}{5}
\DeclareMathSizes{8.9}{9}{6}{5}
\DeclareMathSizes{9.25}{9}{6}{5}
\renewcommand{\floatpagefraction}{0.68}
\definecolor{sectionblue}{HTML}{204E79}
\titleformat{\section}{\normalfont\Large\bfseries\color{sectionblue}}{\thesection.}{.45em}{}
\titlespacing*{\section}{0pt}{11pt plus 2pt minus 2pt}{4pt}
\titleformat{\subsection}{\normalfont\large\bfseries\color{sectionblue}}{\thesubsection.}{.45em}{}
\titlespacing*{\subsection}{0pt}{8pt plus 2pt minus 1pt}{3pt}
\titleformat{\subsubsection}{\normalfont\normalsize\bfseries\color{sectionblue}}{\thesubsubsection.}{.45em}{}
\titlespacing*{\subsubsection}{0pt}{6pt}{2pt}
\titleformat{\paragraph}[runin]{\normalfont\bfseries}{}{0pt}{}
\titlespacing*{\paragraph}{0pt}{5pt}{0.45em}
\definecolor{projectblue}{HTML}{1751B6}
\newcommand{\projectmark}[2]{%
  \raisebox{\dimexpr 3.4pt-#2/2\relax}[9.6pt][1.9pt]{%
    #1}}
\newcommand{\projectlabel}[1]{\textcolor{projectblue}{\texttt{\fontsize{12.3}{13}\selectfont\bfseries #1}}}
\makeatletter
\renewcommand{\maketitle}{%
  \thispagestyle{empty}
  \begingroup\setlength{\parskip}{0pt}\raggedright
    \noindent\raisebox{0pt}[24pt][0pt]{\includegraphics[viewport=0 0 288 96,clip,height=28pt]{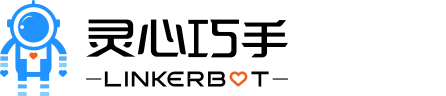}}%
    \hspace{10pt}\institutionmarks\hfill\par
    \vspace{5pt}{\hrule height .65pt}
    \vspace{10pt}%
    {\fontsize{16.8}{20}\selectfont\bfseries
     \noindent\resizebox{\linewidth}{!}{\papername}\par}
    \vspace{7pt}%
    \begingroup\centering
      {\fontsize{11.5}{14}\selectfont\bfseries\@author\par}%
      \vspace{4pt}%
      {\fontsize{10.5}{12}\selectfont\affiliations\par}%
      \vspace{1pt}%
      {\fontsize{9.5}{11.5}\selectfont
       \correspondingmark{}Corresponding author\enspace
       \href{mailto:\contactemail}{\textcolor{projectblue}{\contactemail}}\par}%
    \endgroup
    \vspace{8pt}%
    {\fontsize{10.5}{13}\selectfont
     \noindent\hbox to \linewidth{%
     \href{https://bench.luban.tech}{%
       \projectmark{\includegraphics[height=13.7pt]{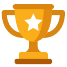}}{13.7pt}\kern3pt\projectlabel{Leaderboard}}\hfil
     \href{https://github.com/linkerbot-org/DexGauge}{%
       \projectmark{\includegraphics[height=11.9pt]{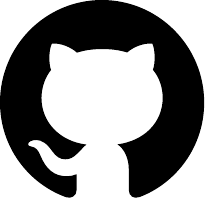}}{11.9pt}\kern3pt\projectlabel{Benchmark}}%
     \kern4pt\textperiodcentered\kern4pt%
     \href{https://github.com/linkerbot-org/DexGauge-Arena}{%
       \projectlabel{Arena}}\hfil
     Dataset\kern3pt%
     \href{https://huggingface.co/datasets/luban-arena/DexGaugeDataset}{%
       \projectmark{\includegraphics[height=18.2pt]{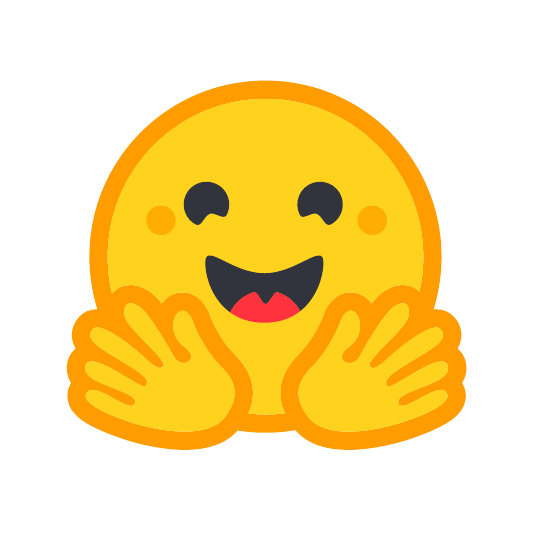}}{18.2pt}\kern1pt\projectlabel{Hugging Face}}%
     \kern4pt\textperiodcentered\kern4pt%
     \href{https://modelscope.cn/datasets/luban-arena/DexGaugeDataset}{%
       \projectmark{\includegraphics[height=13pt]{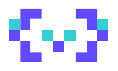}}{13pt}\kern1.3pt\projectlabel{ModelScope}}\hfil
     \href{https://huggingface.co/datasets/luban-arena/DexGaugeAsset}{%
       \projectmark{\includegraphics[height=18.2pt]{pics/link_huggingface.pdf}}{18.2pt}\kern1pt\projectlabel{Assets}}}\par}
  \endgroup}
\newcommand{\papercontents}{%
  \begingroup
    \setlength{\parskip}{0pt}%
    \setcounter{tocdepth}{3}%
    \normalfont\rmfamily\color{black}\fontsize{10.5}{12.8}\selectfont
    \def\@dotsep{4.5}%
    \renewcommand*\l@section[2]{%
      \ifnum\c@tocdepth>\z@
        \addvspace{10pt}%
        {\def\@dotsep{2000}\bfseries
         \@dottedtocline{1}{0pt}{1.5em}{##1}{\textbf{##2}}}%
      \fi}%
    \renewcommand*\l@subsection[2]{\@dottedtocline{2}{1.5em}{2.3em}{##1}{##2}}%
    \renewcommand*\l@subsubsection[2]{\@dottedtocline{3}{3.8em}{3.2em}{##1}{##2}}%
    \pdfbookmark[1]{Contents}{contents}%
    {\noindent\fontsize{15}{18}\selectfont\bfseries Contents\par}%
    \@starttoc{toc}%
    \setcounter{tocdepth}{3}%
  \endgroup}
\newcommand{\appendixbookmarks}{%
  \def\toclevel@section{2}%
  \def\toclevel@subsection{3}%
  \def\toclevel@subsubsection{4}%
  \def\toclevel@paragraph{5}}
\makeatother
\newcommand{\leaderboardlink}{\href{https://bench.luban.tech}{online leaderboard}}

\definecolor{ntInk}{HTML}{202830}
\definecolor{ntBlue}{HTML}{204E79}
\definecolor{ntTeal}{HTML}{07665E}
\definecolor{ntWash}{HTML}{E9F1F5}
\definecolor{ntNote}{HTML}{454F58}
\DeclareSymbolFont{ntdigits}{TU}{\sfdefault}{m}{n}
\SetSymbolFont{ntdigits}{bold}{TU}{\sfdefault}{b}{n}
\makeatletter
\renewcommand{\ntheadrow}{%
  \noalign{%
    \dimen@=\dimexpr\ht\@arstrutbox+\dp\@arstrutbox+2.8pt\relax
    \kern-1.4pt{\color{ntWash}\hrule height\dimen@}%
    \kern\dimexpr1.4pt-\dimen@\relax}}
\renewcommand{\ntfamily}{%
  \sffamily\color{ntInk}
  \count@=48\relax
  \loop\ifnum\count@<58
    \Umathcode\count@=7 \symntdigits\space \count@\relax
    \advance\count@ by 1\relax
  \repeat}
\makeatother
\renewcommand{\nthead}[1]{\textcolor{ntBlue}{\textbf{#1}}}
\renewcommand{\ntpad}{\hspace{2.6pt}}
\renewcommand{\ntpanel}[2]{%
  \rule[-.62em]{0pt}{.62em}\textbf{\textcolor{ntBlue}{#1}\enspace #2}}
\renewcommand{\ntnotefont}{\normalfont\ntfamily\color{ntNote}\linespread{1}\fontsize{8.7pt}{10.6pt}\selectfont}
\DeclareCaptionFont{ntnumber}{\color{ntBlue}\bfseries}
\DeclareCaptionFont{nttitle}{\normalfont\sffamily\color{ntInk}\bfseries\fontsize{10.8pt}{12.8pt}\selectfont}
\DeclareCaptionLabelSeparator{ntbar}{\kern.51em\rule[-.16em]{.74pt}{.91em}\kern.51em}
\DeclareCaptionFont{nfig}{\normalfont\sffamily\fontsize{9.45pt}{11.5pt}\selectfont\color{ntInk}}
\renewcommand{\scorebest}[1]{\textcolor{ntTeal}{\textbf{#1}}}

\newif\ifshowseedresults

\title{\papername}
\newcommand{\correspondingmark}{\raisebox{0.22em}[0pt][0pt]{\fontsize{8}{8}\selectfont *}}
\newcommand{\paperauthors}{%
  Langyong Shi, Pengfei Wang, Runru Zhang, Chengjin Pi, Yulong Zhao, Zhengxu Hou, Shuo Gao,\texorpdfstring{\\}{ }%
  Wenli Li, Lingfei Liao, Qiangang Zhu, Wei Cheng, Chaojie Dong, Xinyi Quan, Zixin Ye,\texorpdfstring{\\}{ }%
  Yongchao Huang, Chunle Gao, Yi He, Yuhang Li, Tongyu Wei, Zhiyu Sun, Huaxia Xia, Xiaoxiao Hu\texorpdfstring{\correspondingmark}{}}
\author{\paperauthors}
\hypersetup{pdfauthor={\paperauthors}}
\newcommand{\affiliations}{LinkerBot Evolabs}
\newcommand{\contactemail}{xiaoxiao@linkerbot.cn}
\newcommand{\institutionmarks}{}
\date{}

\begin{document}
\newgeometry{left=0.64in,right=0.64in,top=0.6in,bottom=0.58in}
\maketitle
\vspace{9pt}
\pdfbookmark[1]{Abstract}{abstract}
\begingroup
\setlength{\parskip}{0pt}
{\centering\Large\bfseries\color{sectionblue}Abstract\par}\vspace{5pt}
A robot can prevent an object from falling either by gripping it tightly from the start or by tightening its grip when tactile sensors detect slippage. Task success alone cannot distinguish between these strategies. We introduce \textcolor{sectionblue}{\textbf{DexGauge}}, a simulation benchmark for evaluating vision-tactile-language-action policies in dexterous manipulation. Seven tasks cover single-hand control, bimanual coordination, and manipulation of deformable objects. We provide 700 scripted demonstrations for two hand designs, LinkerHand L20 and O6. An independent evaluator tracks task progress and detects constraint violations through measurements of contact forces, object motion, and deformation. Across all 11 controllers on the O6 leaderboard, only cup stacking and ball grasping yielded successful trials, leaving success rates unable to distinguish controllers on the remaining five tasks. To examine how policies rely on touch, we conduct paired trials from identical initial states with tactile feedback intact or removed. In ten paired handover trials, an imitation policy never completed the transfer. With tactile feedback, the receiving hand secured the box in every trial. Without it, the two hands never supported the box together. In 20 paired slip recovery trials, removing tactile feedback increased the number of trials reaching every stage from 13 to 15. However, the number of trials with excessive initial grip force also rose from five to 20. The controller passed no trials after tactile feedback was removed, whereas a controller trained without touch passed four. These findings demonstrate how DexGauge reveals differences in manipulation strategies that task success alone cannot capture.

\par\vspace{3pt}\noindent\textbf{Keywords}\enspace Dexterous manipulation, tactile feedback, robot learning, simulation benchmarks.
\par
\endgroup
\vspace{10pt}
\begingroup
\setlength{\parskip}{0pt}
\captionsetup{type=figure,skip=7pt}
\noindent\includegraphics[width=\linewidth]{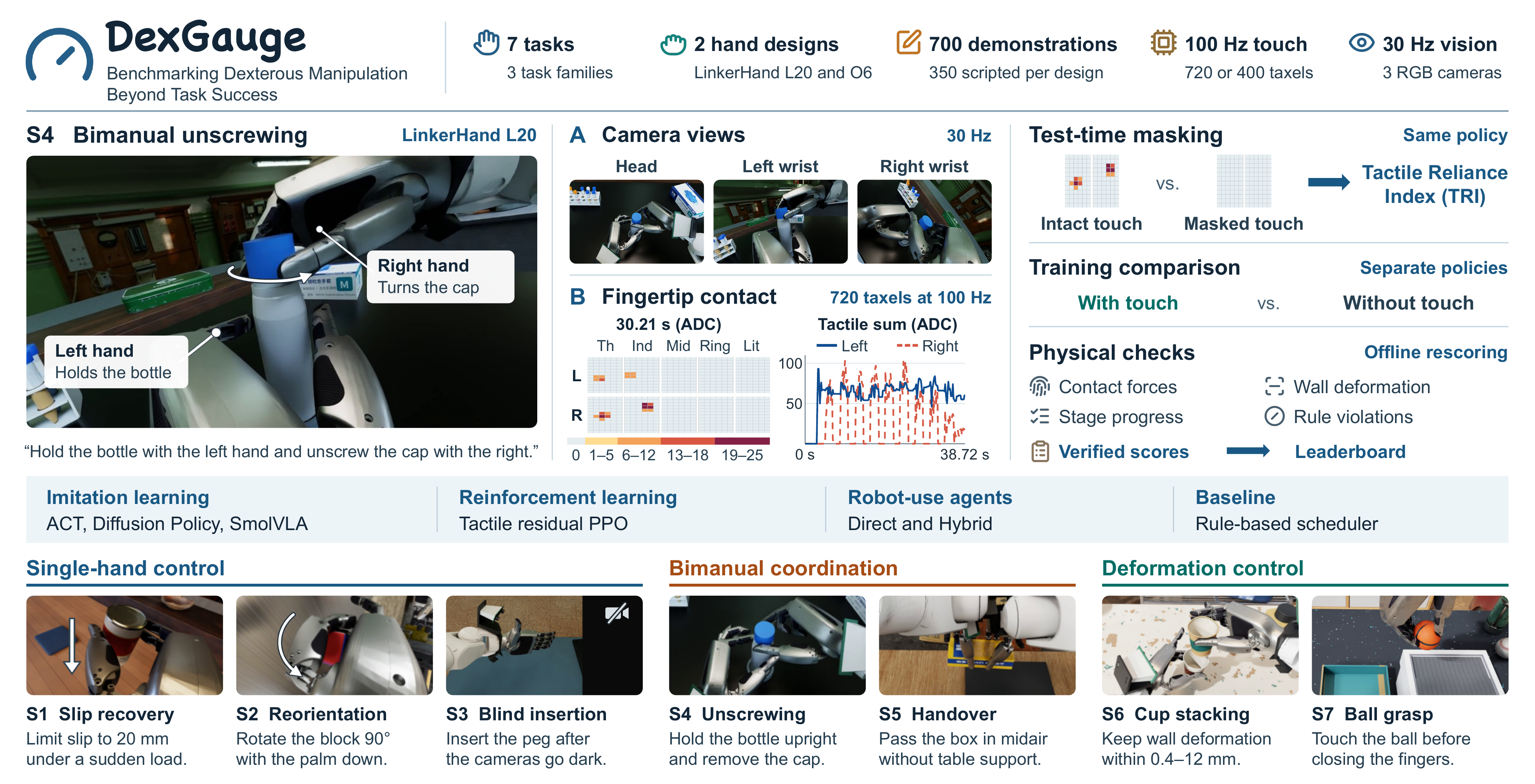}\par
\caption{\textbf{DexGauge tests how dexterous policies use touch across seven tasks and two hand designs.} In the simulated S4 demonstration, the left hand steadies the bottle while the right hand turns the cap. The close-up shows the left wrist view with a shortened instruction. \textbf{A}, Head and wrist camera views. \textbf{B}, The maps show readings from all 720 LinkerHand L20 taxels at 30.21 s. The curves show the total tactile signal from each hand over the full 38.72 s. The curves connect 250 recorded samples per hand over 38.72\,s. We compare intact and masked touch for one policy and separately compare policies trained with and without touch.}
\label{fig:teaser}

\endgroup
\restoregeometry
\papercontents
\clearpage
\begingroup
\renewcommand{\floatpagefraction}{0.91}
\flushbottom
\setlength{\parskip}{4pt plus 1.5pt minus 1pt}
\setlength{\textfloatsep}{11pt plus 4pt minus 2pt}
\setlength{\intextsep}{10pt plus 3pt minus 2pt}
\setlength{\floatsep}{10pt plus 3pt minus 2pt}
\newcommand{\compactprose}{%
  \linespread{1.0}\selectfont
  \setlength{\parskip}{3pt plus 1pt minus 1pt}}
\newcommand{\resultsprose}{%
  \linespread{1.01}\selectfont
  \setlength{\parskip}{3.25pt plus 1.5pt minus 1pt}}
\begingroup
\setlength{\parskip}{4pt plus 2pt minus 1.5pt}
\section{Introduction}
\label{sec:intro}

Following an instruction such as “stack the cups” requires a robot to choose the right objects and to control the forces it applies to them. Vision-language-action (VLA) policies can recognize a requested object, plan a reach and adapt their actions to changes in the scene~\citep{brohan2023rt2,ghosh2024octo,kim2024openvla,black2024pi0,physicalintelligence2025pi05}. As the fingers close around the object, however, they often obscure the surfaces that matter most for control. The camera may show a cup rising from the table while revealing little about the pressure on its wall. Tactile sensors provide local measurements of contact that can guide the next movement~\citep{kappassov2015tactile,sundaram2019scalable,huang20243dvitac}. Recent vision-tactile-language-action models incorporate these signals into policies that also observe images and instructions~\citep{zhang2025vtla,huang2025tactilevla}. Evaluating this progress requires a way to tell when feedback from the fingers actually changes the interaction.

Consider a robot transferring a box from one hand to the other. A successful handover requires the receiving hand to establish a stable grasp before the other hand releases the box. Studies of human handovers have shown that visual information plays an important role in coordinating the timing of release~\citep{dohring2020handover}. While vision provides information about the relative positions of the hands and the object, it can be difficult to determine from images alone whether the receiving hand is supporting the weight of the box. Tactile feedback provides direct information about contact and pressure, enabling the robot to adjust its grasp and coordinate the release. However, even when a robot successfully completes the handover, task success alone cannot reveal whether it relied on tactile feedback during execution.

Existing visuotactile benchmarks commonly evaluate the contribution of touch by comparing policies trained with and without tactile feedback~\citep{vtlaScan250518472,vtlaScan261010384,vtlaScan260818701}. Although this comparison reveals how tactile input affects overall performance, it provides limited insight into how a trained policy uses touch. For example, two policies may achieve similar success rates while adopting different manipulation strategies. To examine whether a policy relies on tactile feedback, we can evaluate the same trained policy with its tactile input intact and with all fingertip readings set to zero~\citep{vtlaScan261023438}. Such an intervention may also introduce a distribution shift if the policy has rarely encountered missing sensory inputs during training~\citep{ma2022missing}. Combining these two evaluations allows us to distinguish a trained policy's reliance on tactile feedback from its ability to learn an alternative strategy without touch.

Evaluating the role of tactile feedback also requires a detailed understanding of how a robot interacts with objects during manipulation. For example, a handover may fail because the receiving hand never establishes a stable grasp or because the robot drops the box later in the transfer. Both attempts are recorded as failures, although they reveal different limitations in the policy. Tracking intermediate task stages helps identify where a failure occurs, but it may overlook differences in force control. A robot lifting a can may maintain its grasp under a sudden load by applying excessive force from the beginning or by adjusting its grip in response to slip. Distinguishing these strategies requires an independent evaluator that continuously measures contact forces, object motion, and deformation, regardless of whether the policy receives tactile feedback.

To address these limitations, we introduce \textcolor{sectionblue}{\textbf{DexGauge}} (\autoref{fig:teaser}), a simulation benchmark for evaluating dexterous manipulation beyond task success. DexGauge combines controlled experiments with physical measurements to examine how robots use tactile feedback during manipulation. For each task, we define intermediate stages and physical constraints that capture both task progress and the quality of physical interactions. To investigate how tactile feedback influences a trained policy, we evaluate the same policy under identical initial conditions, including object positions, orientations, and physical properties, with and without tactile feedback. Throughout both trials, an independent evaluator records contact forces, object motion, and deformation. This allows us to identify when the two behaviors diverge, which stages the robot fails to complete, and whether it violates physical constraints. We further evaluate policies trained without tactile feedback to investigate whether alternative manipulation strategies can achieve the same task objectives.

Our main contributions are summarized as follows.

\begin{itemize}[leftmargin=1.6em,labelsep=.6em,topsep=6pt plus 1pt minus 1pt,itemsep=4pt plus 1pt minus 2pt,parsep=0pt]

\item We introduce \textbf{DexGauge}, a dexterous manipulation benchmark comprising seven tasks across three categories: single-hand control, bimanual coordination, and deformation control. The benchmark supports two dexterous hand designs, LinkerHand L20 and O6, and provides 700 scripted demonstrations with visual, proprioceptive, and tactile observations.

\item We develop a \textbf{physically grounded evaluation framework} that assesses task completion, intermediate progress, and physical constraint violations. By recording physical interactions independently of the observations available to the policy, the framework enables detailed failure analysis and offline reassessment of recorded trajectories.

\item We establish a \textbf{systematic evaluation protocol for tactile feedback} that combines test-time tactile masking with separate training with and without touch. We conduct 110 pairs of trials across three imitation learning policy families on the L20 hand to examine how removing tactile feedback affects manipulation performance under identical initial conditions.

\item We conduct \textbf{extensive evaluations and behavioral analyses} across imitation learning policies, reinforcement learning controllers, and robot-use agents. Our experiments reveal how tactile feedback influences load transfer during handover, grip force regulation during slip recovery, and contact search during occluded grasping. These findings expose differences in manipulation strategies that conventional success rates alone cannot capture.

\end{itemize}
\endgroup

\begingroup
\compactprose
\section{Related Work}
\label{sec:related}

\subsection{Learning Dexterous Manipulation Policies}

Many manipulation policies learn from demonstrations by predicting several actions at a time. The Action Chunking Transformer (ACT) predicts a sequence of joint targets for bimanual tasks~\citep{zhao2023act}, while Diffusion Policy models a distribution over action sequences conditioned on visual observations~\citep{chi2024diffusion}. For generalist policies, training on data from different robots broadens the range of behaviors a model can learn~\citep{openx2024embodiment,ghosh2024octo}, and models such as OpenVLA, $\pi_0$ and SmolVLA connect pretrained visual and language representations to robot actions~\citep{kim2024openvla,black2024pi0,shukor2025smolvla}. In demonstrations of a repeated task, the position of the wrist or the appearance of an object may predict when the fingers should close. Such correlations can become unreliable shortcuts when the object moves unexpectedly~\citep{geirhos2020shortcut}.

Research on tactile manipulation has examined both what a robot can infer from contact and how it can act on that information. Learned representations of vision and touch support contact perception~\citep{lee2019making,chen2022visuotactile,higuera2024sparsh}, object tracking~\citep{suresh2024neuralfeels} and prediction of grasp success~\citep{calandra2017feeling}. A controller can use this information to reposition the fingers after a poor grasp~\citep{calandra2018regrasp,wu2020mat}, sustain object rotation within the hand~\citep{yin2023rotating,qi2023rotateit,yang2024anyrotate} or coordinate the two hands as one turns a lid~\citep{lin2024twisting}. A brief contact may suffice to locate an object, whereas holding a slipping object may require repeated corrections as the pressure distribution changes. We therefore compare behavior at several points during an attempt, from the first contact to the release of the object.

\subsection{Benchmarks for Robot Manipulation}

Manipulation benchmarks differ in the source of variation they ask a policy to handle. RLBench varies tasks and their initial conditions~\citep{james2020rlbench}, CALVIN chains language instructions over long horizons~\citep{mees2022calvin} and LIBERO measures how learning one skill affects performance on others~\citep{liu2023libero}. RoboTwin evaluates bimanual policies under changes in the scene~\citep{chen2025robotwin2}. VLA-Arena perturbs visual and language inputs to probe a policy's sensitivity to each~\citep{zhang2026vlaarena}. RoboDojo organizes simulated tasks around five capabilities and complements them with physical robot evaluations~\citep{chen2026robodojo}. Our emphasis is on variation within a task. We keep the starting state fixed, change the tactile evidence available to the policy and trace the resulting interaction.

Dexterous and deformable-object benchmarks illustrate why this comparison requires measurements specific to the task. Adroit, Bi-DexHands and DexArt study control of articulated hands, coordination across hands and interaction with articulated objects~\citep{rajeswaran2018adroit,chen2023bidexhands,bao2023dexart}. SoftGym, PlasticineLab and DexDeform study control over objects that change shape during manipulation~\citep{lin2021softgym,huang2021plasticinelab,li2023dexdeform}. For a rigid block, the change in orientation relative to the palm distinguishes finger manipulation from wrist rotation. For a compliant cup, the wall can buckle in flight and recover before the final image. The first case calls for a reference frame attached to the hand. The second calls for a measurement made while the hand is still applying force.

\subsection{Evaluating Tactile Feedback}

\begin{table*}[!b]
\centering
\ntcaption{Evidence for the role of touch in manipulation}{The examples distinguish changes in what the policy observes from changes in how the evaluator judges a recorded movement.}
\label{tab:benchmark_comparison}
\ntsetup{9.0}{10.8}{3.7}{1.28}
\begin{tabularx}{\linewidth}{@{\ntpad}>{\raggedright\arraybackslash}p{.24\linewidth}>{\raggedright\arraybackslash}p{.32\linewidth}>{\raggedright\arraybackslash}X@{\ntpad}}
\toprule
\ntheadrow
\nthead{Comparison} & \nthead{What changes} & \nthead{What the result establishes}\\
\midrule
Visibility~\citep{vtlaScan250518472,vtlaScan261132476} & Cameras lose sight of the object or the contact region. & How well the available cues support control under occlusion.\\
Training inputs~\citep{vtlaScan250518472,vtlaScan261010384,vtlaScan260818701} & Separate policies learn with and without touch. & How well each training procedure can exploit its available inputs.\\
Tactile masking~\citep{vtlaScan261023438} & The same trained policy loses touch during execution. & How sensitive the learned behavior is to missing feedback.\\
Physical criteria~\citep{vtlaScan260818701} & A recorded trial is judged under different deformation limits. & Whether a completed movement meets the physical constraint.\\
\bottomrule
\end{tabularx}
\end{table*}

Recent benchmarks vary the sensing conditions more directly. ManiFeel and ViTacLab's ViTacBench restrict visibility during manipulation~\citep{vtlaScan250518472,vtlaScan261132476}. Bench2Dex makes tactile maps available across hand designs~\citep{vtlaScan260915726}, and OpenViTac tests visuotactile policies in simulation and on physical robots~\citep{vtlaScan261010384}. \autoref{tab:benchmark_comparison} summarizes what each comparison can establish. A tactile policy may perform well when the cameras are occluded because joint motion still conveys resistance. Conversely, a policy that learns to exploit pressure may fail abruptly when its sensors go silent, even if another policy can complete the task using those joint cues alone.

Deshmukh et al.~\citep{vtlaScan261023438} combine tactile masking, a separately trained proprioceptive policy and open-loop replay in blind ball rotation. SoftVTBench uses a finite element model to measure how far an object deforms during a successful manipulation~\citep{vtlaScan260818701}. DexGauge connects these approaches across seven tasks. We apply the same physical checks to masked runs and independently trained policies. This lets us locate the first missed stage and detect violations even when two policies reach the same goal. \autoref{app:benchmarks} gives a detailed comparison with other benchmarks.

\endgroup

\section{DexGauge Benchmark}
\label{sec:tasks}

Each task specifies the intended action, the physical events that mark progress and the constraints that make a solution valid. For example, a robot can exchange a box between hands by putting it down and picking it up again. The final pose alone would accept that shortcut. In our handover task, the evaluator must observe both hands supporting the box in midair before the donor releases it. Across the suite (\autoref{fig:task_gallery}, \autoref{tab:task_specs}), we use the same principle to distinguish turning a block within the hand from rotating the whole wrist, and responding to a load from gripping hard in anticipation.

\begin{figure*}[!htb]
  \centering
  \includegraphics[width=\linewidth]{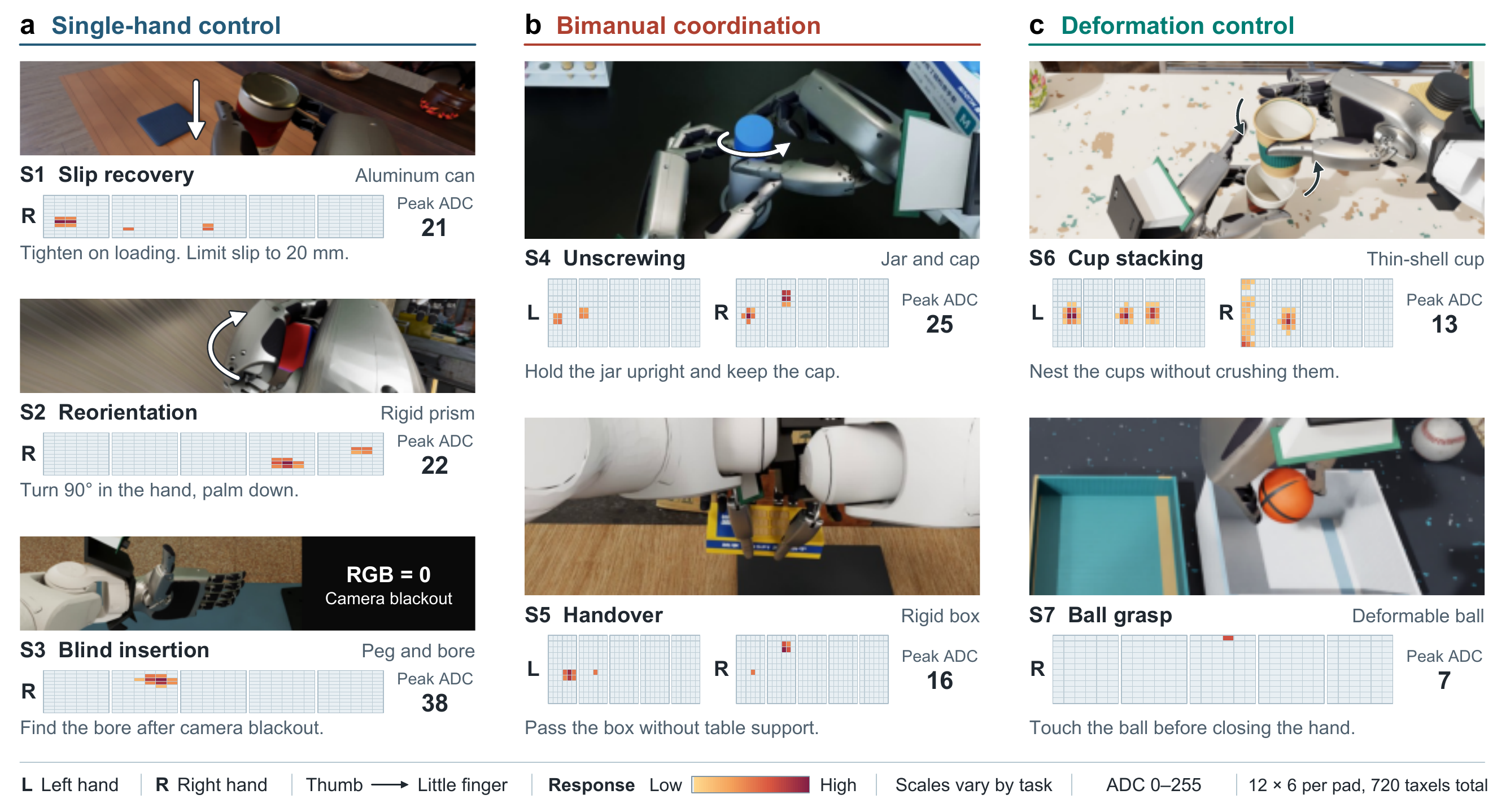}
  \caption{\textbf{Scenes and tactile observations in DexGauge.} The three groups cover single-hand control (\textbf{a}), bimanual coordination (\textbf{b}) and deformation control (\textbf{c}). Each task pairs a camera view with a sample from the $100\,\text{Hz}$ LinkerHand L20 stream. The maps show the right hand for S1--S3 and S7 and both hands for S4--S6. Each of the ten pads has $12\times6$ sensing cells with a range of 0--255 counts per cell. Each task has its own color scale. Peak ADC denotes the highest analog-to-digital converter reading in the sample. Images and readings may differ in time. S3 shows the blackout. S7 uses the open bin.}
  \label{fig:task_gallery}
\end{figure*}

\subsection{Task Design}

\label{sec:tasks_suite}
We group the tasks by what the robot controls during contact. A single hand adjusts its grip or pose, two hands coordinate their forces, and a hand holding a compliant object must limit deformation.

\subsubsection{Single-Hand Control (S1--S3)}
These tasks vary what the robot knows when it must act. In slip recovery (S1), the hand lifts a can before an unexpected downward load. The initial grip limit prevents the hand from clamping the can in advance. In reorientation (S2), the initial orientation of a block is visible, but the hand occludes it during the turn. We subtract wrist rotation to isolate the motion of the block within the hand. In blind insertion (S3), all three cameras go black after grasping. The bore can shift by up to $4\,\mathrm{mm}$, sixteen times the peg clearance, so a path aimed at the nominal center may first hit the fixture.

\subsubsection{Bimanual Coordination (S4--S5)}
The two hands must sometimes maintain different roles and sometimes exchange them. During unscrewing (S4), the left hand holds a free jar upright while the right hand repeatedly adjusts its grasp to turn and retain the lid~\citep{lin2024twisting}. During handover (S5), the donor must instead relinquish support. Requiring a period of shared load makes the timing of the transfer observable, even when both hands hide the contact surfaces from the cameras.

\subsubsection{Deformation Control (S6--S7)}
For a compliant object, more grip can improve stability while damaging the shape required for placement. In cup stacking (S6), a flexible cup must settle inside a rigid cup with limited residual deformation. In ball grasping (S7), the fingers must stay open during the approach, find the ball inside a bin, then compress it enough to carry it over the rim. We test both an open bin and a bin covered with flexible bristles. The cover reduces direct sight of the ball while leaving the wrist free to search.

\begin{table*}[!htbp]
\centering
\ntcaption{Task goals and key evaluation criteria}{For time limits, stage weights and scoring thresholds, see \autoref{tab:appendix_rules}. \autoref{tab:ood_spec} lists the distribution shifts.}
\label{tab:task_specs}
\ntsetup{9.25}{11.1}{4.2}{1.39}
\begin{tabular*}{\linewidth}{@{\extracolsep{\fill}\ntpad}lll@{\ntpad}}
\toprule
\ntheadrow
\nthead{Task} & \nthead{Goal} & \nthead{Key check} \\
\midrule
\textbf{S1\enspace Slip recovery}   & Keep hold of a can under load & The can slips at most 20\,mm after the load changes. \\
\textbf{S2\enspace Reorientation}   & Turn a block in one hand & The block rotates $+90^\circ\pm8^\circ$ relative to the hand. \\
\textbf{S3\enspace Blind insertion} & Insert a peg without vision & The peg reaches at least 95\% of the target depth. \\
\midrule
\textbf{S4\enspace Unscrewing}      & Open a jar and retain the lid & The jar moves at most 20\,mm and tilts at most $8^\circ$. \\
\textbf{S5\enspace Handover}        & Pass a box between hands in midair & Both hands support the box for at least 0.10\,s. \\
\midrule
\textbf{S6\enspace Cup stacking}    & Nest a flexible cup in a rigid cup & The lifted cup wall deforms by 0.4--12\,mm. \\
\textbf{S7\enspace Ball grasp}      & Find and lift a ball from a bin & Fingers move at most 0.06\,rad in 0.5\,s before contact. \\
\bottomrule
\end{tabular*}
\end{table*}

\subsection{Robot Hands and Policy Observations}
\label{sec:tasks_formal}
\label{sec:arch}
\label{sec:arch_embodiment}
\label{sec:arch_vbd}

\begin{figure*}[!htbp]
  \centering
  \includegraphics[width=\linewidth]{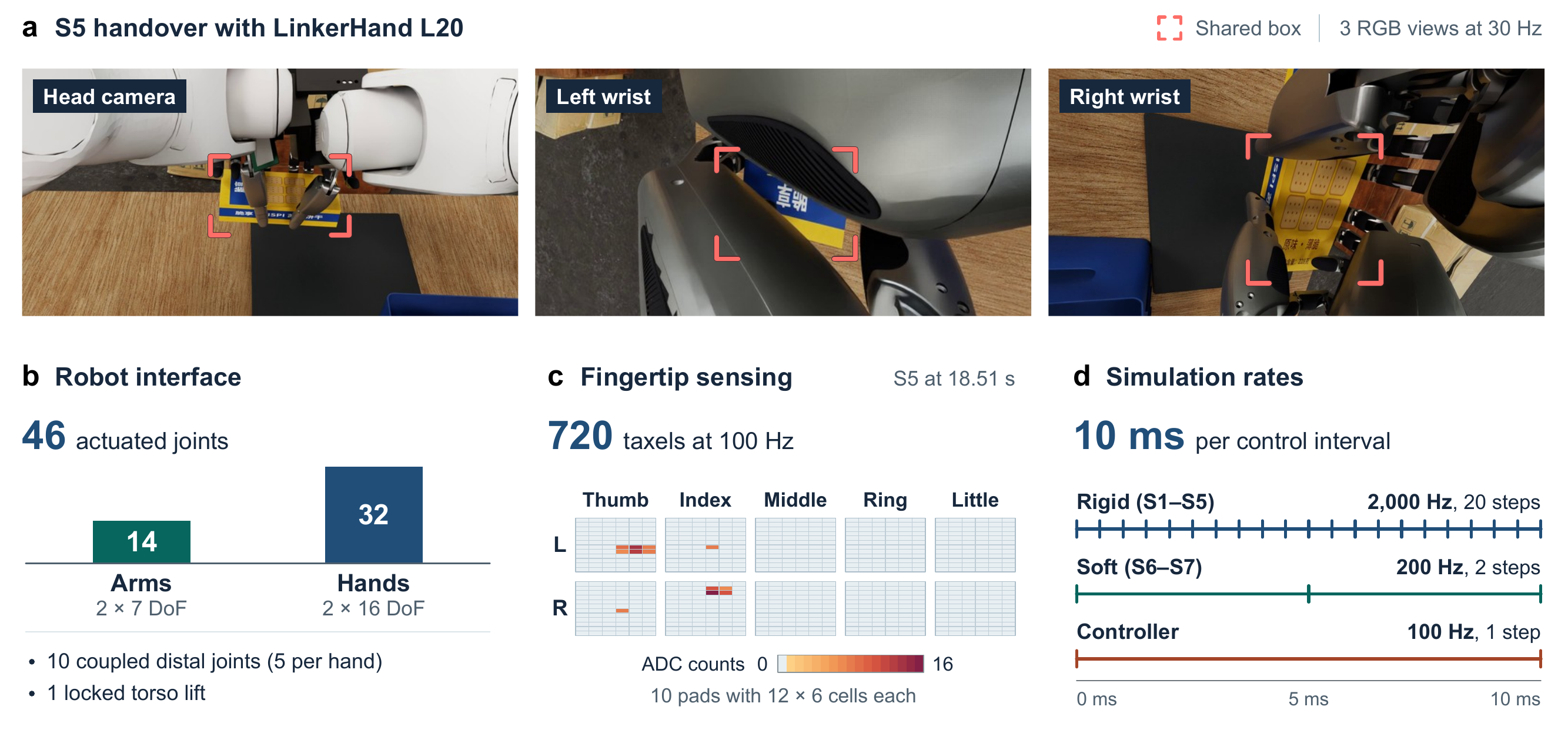}
  \caption{\textbf{Observations available to the L20 policy.} \textbf{a}, Brackets mark the box in three views of the same handover. Camera frames may differ in time. \textbf{b}, The arms and hands have 46 actuated joints. \textbf{c}, At $18.51\,\text{s}$, only the thumbs and index fingers register contact. \textbf{d}, Each control interval spans 20 steps for rigid objects or two for deformable objects.}
  \label{fig:architecture}
\end{figure*}

The two robots share a pair of seven-joint arms. Equipping them with LinkerHand L20 hands gives 46 actuated joints and 720 fingertip sensing cells (taxels). With O6 hands the robot has 26 actuated joints and 400 taxels. We train a separate policy for each design because changing hands alters both the sensory input and the motions available to the controller.

An overhead camera and two wrist cameras record RGB at $30\,\mathrm{Hz}$. The overhead view shows the reach, while the wrist views reveal how the fingers approach the object. Joint positions and fingertip readings are sampled together at $100\,\mathrm{Hz}$ (\autoref{fig:architecture}).

The simulator also determines which cues remain when touch is masked. On rigid tasks (S1--S5), contact changes joint motion. A difference between commanded and measured joint positions may reveal resistance. On S6 and S7, vertex block descent models deformation of the cup and ball~\citep{chen2024vbd,giles2025avbd}. The hand follows its commanded motion without feedback from the deforming surface. A wrist camera may still reveal buckling or bristle motion, but joint tracking errors cannot convey the object's reaction force. The alternatives to tactile input therefore differ by task.

\subsection{Demonstrations and Instructions}

Each hand design has 50 scripted demonstrations per task, giving 700 trajectories in total. The demonstrators can inspect physical states that a learned policy never sees. We use the trajectories to show feasible solutions and train imitation policies, and exclude the scripts from rankings. Retaining only successful demonstrations can narrow the distribution of starting states. For instance, the selected L20 reorientation trials covered only $35.8\%$ of the nominal range of initial yaw. Failure on a new angle can thus reflect extrapolation as well as feedback control (\autoref{sec:exp_signatures}).

The benchmark supplies English and Chinese instructions, with English as the default. ACT and Diffusion Policy receive a task identifier, whereas SmolVLA receives text. Each scene has one goal. A policy can therefore infer the task from the scene, and a paraphrase tests only sensitivity to wording. Asking it to choose the other can in the same scene changes the intended action~\citep{vtlaScan260217659}. We separate these probes from the tactile comparisons and report their limits in \autoref{sec:exp_fusion}.

\section{Evaluation Framework}
\label{sec:evaluation_framework}

\subsection{Independent Measurement of Contact}
\label{sec:evaluation_platform}
\label{sec:arch_tactile}

Removing a sensor from the policy can also remove the evidence needed to judge its actions. If an evaluator declared contact whenever the policy received a nonzero fingertip reading, masking touch would make every grasp appear contact-free by construction. DexGauge therefore records the physical interaction before changing any observation sent to the policy. It retains contact forces, object poses, deformation and the original sensor readings in both conditions (\autoref{fig:evaluation_pipeline}). The policy can change its actions in response to missing feedback. The standard used to judge those actions stays fixed.

\begin{figure*}[!htbp]
  \centering
  \includegraphics[width=\linewidth]{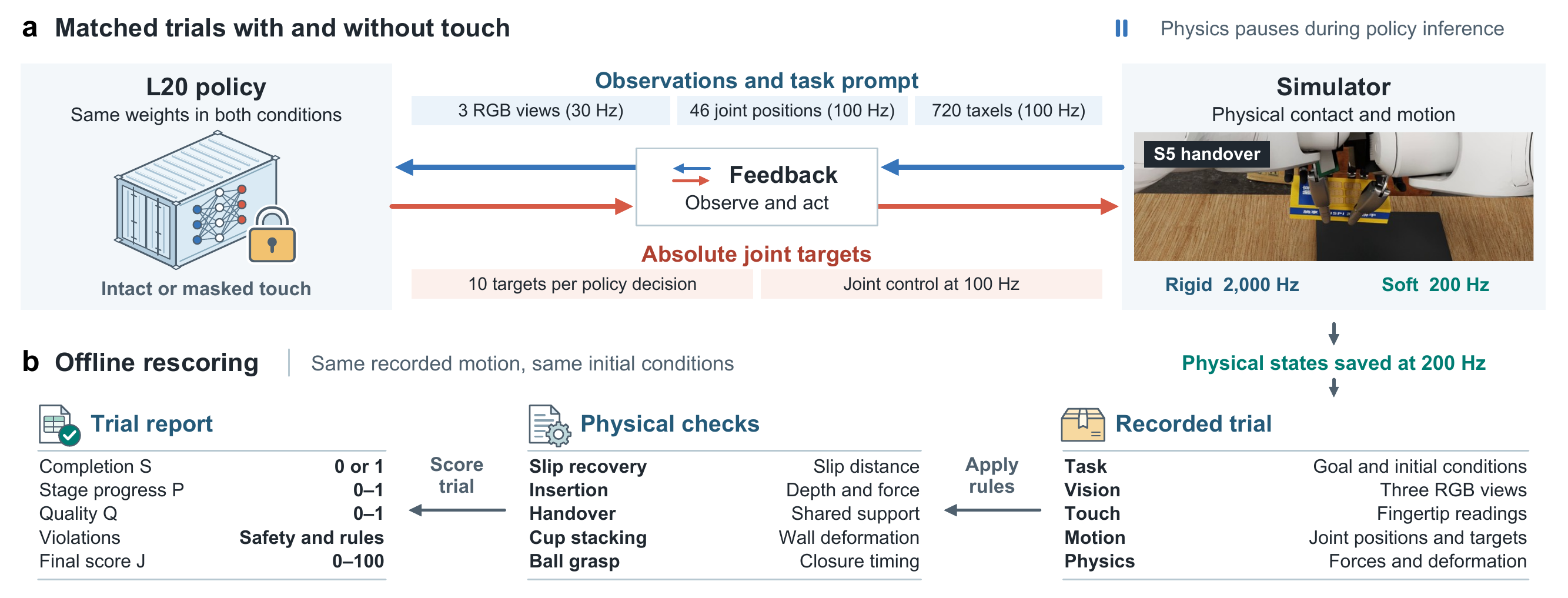}
  \caption{\textbf{How physical observations support independent scoring.} \textbf{a}, The L20 policy receives camera views, joint positions, an instruction and either intact or zeroed fingertip readings. \textbf{b}, The evaluator checks the recorded trajectory against the task rules. The same trial can be rescored under revised rules without repeating the movement.}
  \label{fig:evaluation_pipeline}
\end{figure*}

\begingroup
\compactprose
This separation matters even with intact sensors. The simulated array distributes normal force across nearby cells, each of which must cross an activation threshold to produce a signal. A load spread over several cells can support the object while leaving each reading at zero. In one scripted handover the hands shared the load for $2.96\,\mathrm{s}$, yet their tactile readings overlapped for only $1.42\,\mathrm{s}$ (\autoref{fig:physical_signatures}d). Defining shared support from simultaneous sensor responses would have missed more than half of the overlap. We instead measure the force each hand applies to the box and check how long the two hands support it together.

To test the policy, we start both runs from the same held-out object poses and properties. The simulator pauses while the policy chooses its next actions. Once the hands move, each action changes what the robot observes next~\citep{ross2011reduction}. Replaying a common video after the hands have diverged would break this feedback loop. We therefore let both runs evolve independently. To test a scoring rule, we do the reverse. We keep the recorded motion fixed and rescore it offline, so a change in the verdict can be traced to the rule alone.

\subsection{Task Scores and Constraint Violations}
\label{sec:task_metrics}

A trial produces three records that we read together. Completion $S(\tau)$ is one if the trajectory $\tau$ satisfies the goal and all rules, and zero otherwise. Progress $P(\tau)$ sums the weights of the stages reached, including any prescribed holding periods. These weights sum to one. The set $\mathcal V(\tau)$ records safety violations and violations of task or protocol rules. A violation invalidates a completion while preserving the record of which stages the robot reached. We can thus distinguish a missed grasp from a successful lift achieved with excessive force.

\begin{figure*}[!htb]
  \centering
  \includegraphics[width=.9\linewidth]{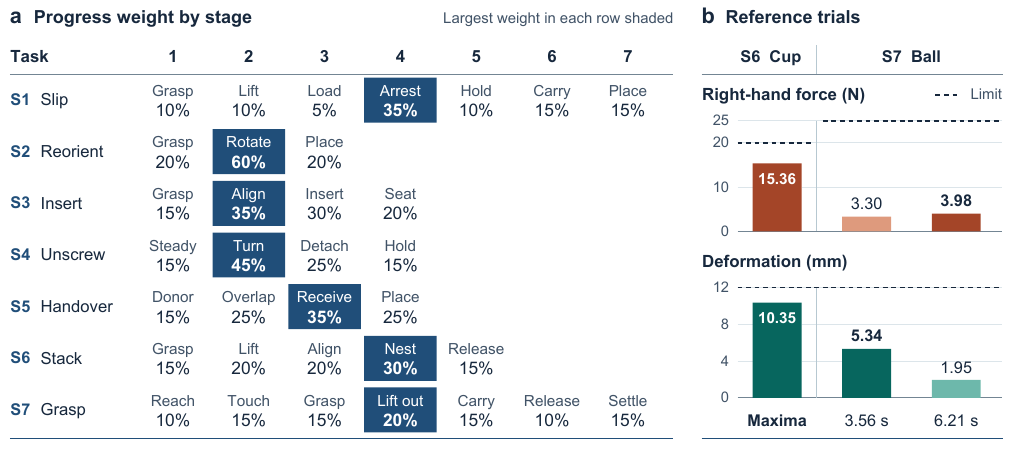}
  \caption{\textbf{Progress weights and deformation limits.} \textbf{a}, Each row allocates $30P(\tau)$ across the task stages. Shading marks the largest weight. \textbf{b}, Dashed lines mark the upper limits on deformation ($0.4$--$12.0\,\text{mm}$ allowed) and right-hand force ($20\,\text{N}$ for S6, $25\,\text{N}$ for S7). The $0.5\,\text{N}$ sensor threshold applies per pad. Dark bars show peaks. In S6, force and cup-wall deformation reach separate maxima. In S7, light bars show the other signal interpolated at each peak. Deformation peaks just after the first taxel response ($5.34\,\text{mm}$ at $3.30\,\text{N}$, $t=3.56\,\text{s}$) and force peaks during grasping ($3.98\,\text{N}$ at $1.95\,\text{mm}$, $t=6.21\,\text{s}$).}
  \label{fig:stage_weights}
\end{figure*}

In handover, a donor hold earns $0.15$, shared support adds $0.25$, a stable receiver hold adds $0.35$ and placement adds $0.25$ (\autoref{fig:stage_weights}a). Suppose two attempts end at shared support. In the first the donor keeps holding the box in the air. In the second the donor rests the box on the table after both hands have supported it. Both earn $P=0.40$. The violation record distinguishes a stalled transfer from one that also relied on external support.

For a scalar comparison we combine these records with execution quality $Q(\tau)$, the mean of task-specific measures such as slip distance or residual deformation. Each measure falls linearly from one to zero between the bounds in \autoref{tab:appendix_rules} and stays at the nearest endpoint outside them. Only valid completions receive quality points. We define
\begin{equation}
  \begin{aligned}
    &J(\tau) = \columnmath{\\&}{}
    \begin{cases}
      60\,S(\tau) + 30\,P(\tau) + 10\,S(\tau)\,Q(\tau), & \text{if } \mathcal{V}(\tau) = \emptyset, \\[4pt]
      30\,\gamma\big(\mathcal{V}(\tau)\big)\,P(\tau), & \text{if } \mathcal{V}(\tau) \neq \emptyset,
    \end{cases}
  \end{aligned}
  \label{eq:episode_score}
\end{equation}
where $\gamma=0.50$ for violations in one category and $0.25$ for both. The two handovers score $30\times0.40=12$ and $30\times0.50\times0.40=6$ points. An incomplete attempt earns at most 30 points and a valid completion at least 60. Among failures, progress can outweigh a penalty, so we also report the individual outcomes that explain each score.

\endgroup
\begingroup
\resultsprose
\subsection{Measuring Reliance on Touch}
\label{sec:paired_reliance}

\subsubsection{Test-Time Tactile Masking}
In one run we supply intact fingertip readings. In the other we zero the tactile input while leaving the policy weights, cameras and joint sensors unchanged. For the set $\mathcal I$ of pairs with valid evidence in both runs, let $n_{10}$ count completions only with intact readings and $n_{01}$ completions only with masking. The Tactile Reliance Index (TRI) measures the paired change in completion rate. Its score counterpart captures changes within unsuccessful trials as well.
\begin{equation}
  \begin{aligned}
    &\text{TRI} = \frac{n_{10} - n_{01}}{|\mathcal{I}|} \in [-1, 1], \columnmath{\\&}{\qquad}
    \text{TRI}_J = \frac{1}{|\mathcal{I}|} \sum_{i \in \mathcal{I}} \Big( J\big(\tau_i^{\text{intact}}\big) - J\big(\tau_i^{\text{masked}}\big) \Big)
    \columnmath{\\&\qquad}{}\in [-100, 100],
  \end{aligned}
  \label{eq:tri}
\end{equation}
where positive values indicate better performance with intact touch. A drop under masking is consistent with sensitivity to touch. Repeated intact runs help assess how much the observations vary without intervention. A persistently silent stream may itself be unfamiliar, so the drop alone cannot identify the feature that guided the action.

\begin{figure*}[!htb]
  \centering
  \includegraphics[width=\linewidth]{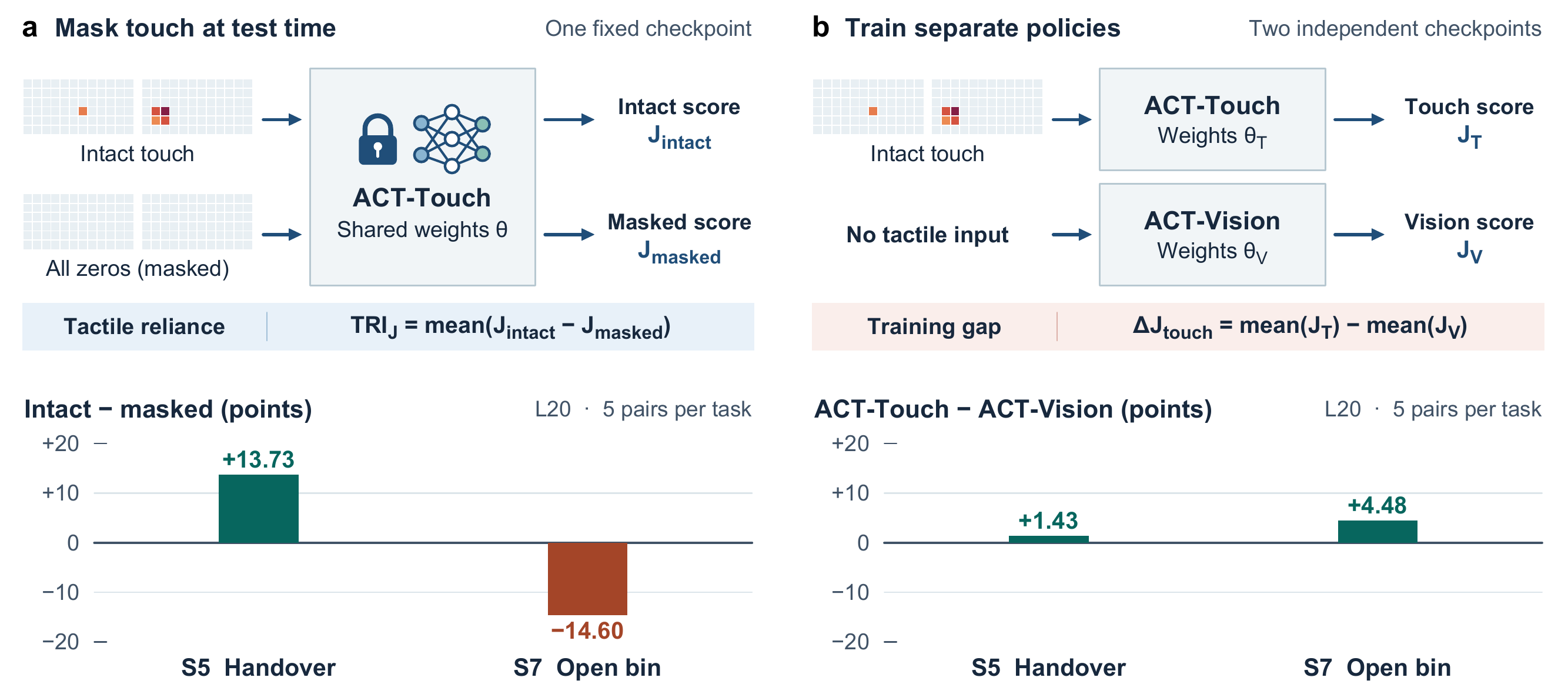}
  \caption{\textbf{Two ways to measure the role of touch.} The maps show right thumb and index finger readings at 18.51\,s in a scripted handover. Both policies receive images, joint positions and a task identifier. \textbf{a}, We fix ACT-Touch's weights and mask touch by setting all readings to zero. \textbf{b}, We compare ACT-Touch with a separately trained ACT-Vision policy. Bars show mean differences on five matched L20 trials per task in the open-bin suite (\autoref{tab:main_baselines}C and \autoref{tab:task_breakdown}B). The ten-pair handover test includes these trials.}
  \label{fig:comparisons}
\end{figure*}

\subsubsection{Training Without Touch}
We also compare independently trained policies using $\Delta J_{\mathrm{touch}}=\bar J(\pi_{\mathrm{touch}})-\bar J(\pi_{\mathrm{vision}})$. Both policies receive images, joint positions and the task instruction or its identifier. Only the first receives fingertip readings. The second can change its strategy during training to exploit alternative cues. The difference therefore includes the effects of representation and optimization. A successful trial without touch demonstrates a feasible alternative under those conditions.

When we concatenated tactile features with the ACT state representation without a contact gate, a zero reading still produced a nonzero activation through the learned bias. Before contact this contribution accounted for $28.5\%$ of the state token norm. Subtracting the response to zero input in a separate tactile token largely removed the bias (\autoref{fig:baseline_ablation}c). A masked input can therefore have a different internal effect from omitting the tactile branch during training. We report the fusion variants separately in \autoref{sec:exp_fusion}.

\subsubsection{Interpreting the Two Comparisons}
In five matched L20 handovers the intact ACT checkpoint scored $13.73$ points above its masked runs but only $1.43$ above the independently trained vision control (\autoref{fig:comparisons}). In open-bin grasping even the signs differed. Intact ACT scored $14.60$ points below its masked runs and $4.48$ above the vision control. The first comparison asks how well an existing strategy survives a loss of information. The second asks what the training procedure produced with a different set of inputs. To interpret either comparison, we also need to know whether the two policies faced the same initial conditions.

\subsection{Evaluation Protocols}
\label{sec:protocols}

\subsubsection{Cloud Evaluation}
We evaluate submissions to the DexGauge \leaderboardlink{} under initial conditions withheld from participants. For the comparisons below, each submission receives five trials per task. We first average $J$ within each task and then give all seven task means equal weight. This makes the contribution of an individual task easy to trace. If the ordering of two policies reverses when we omit one task, the leader's advantage on that task outweighs its combined deficit on the other six. We report pass counts alongside the mean because a lead can come entirely from partial progress.

The covered-bin evaluations comprise 43 submissions and 1,505 trials across both hands (\autoref{app:runbook}). The same policy can appear in several submissions. Because the scoring rules changed between rounds, we compare policies that share a hand design and a common set of rules. We use the open-bin suite separately to study how much a visible target can help the policy before contact.

The leaderboard identifies semantic planning (Sys2), visuomotor control (Sys1) and contact control (Sys0) separately from training history. Readers can filter by training regime or track (\autoref{app:router}). Cross-track scores compare complete systems with different training resources and access to external models.

\subsubsection{Matched Local Trials}
The leaderboard summaries used here omit the initial states needed to match trials across submissions. To isolate a change in sensory input, we run both conditions locally from the same object poses and physical properties. The two trajectories can diverge as soon as the policy acts. We compute uncertainty from paired differences, using bootstrap intervals for scores, paired Newcombe intervals for completion rates~\citep{newcombe1998paired} and exact McNemar tests for discordant outcomes~\citep{mcnemar1947note}.

The leaderboard identifies which tasks separate policies. Matched trials then let us investigate a specific failure on those tasks.

\section{DexGauge Leaderboard}
\label{sec:rank}

A ranking tells us which policy scored higher, but a single skill can account for the entire lead~\citep{raji2021everything}. We examine the covered-bin suite, where flexible bristles obscure the ball in S7. The L20 results illustrate the effect of handover on the ranking of imitation policies. On O6, we examine how cup stacking and ball grasping affect the ranking of controllers with task-specific skills.

\subsection{L20 Policy Rankings}
\label{sec:l20_ranking}

We compare two sets of independently trained ACT, SmolVLA and Diffusion Policy models. Within each family, both policies observe images and joint positions. The touch variant also receives fingertip readings. ACT-Touch led both evaluations (\autoref{tab:clean}). To identify the source of this advantage, we recomputed the two ACT means after omitting each task in turn (\autoref{fig:sensitivity}).

\begin{table*}[!htbp]
\centering
\ntcaption{L20 leaderboard across two evaluations with the covered bin}{Each policy ran five trials per task. Bold marks the highest seven-task mean $J$ in each round. S1--S6 excludes ball grasping. SmolVLA-Touch D uses uniform sampling and adaptive normalization.}
\label{tab:clean}
\ntsetup{9.0}{10.9}{2.8}{1.24}
\begin{tabular*}{\linewidth}{@{\extracolsep{\fill}\ntpad}l*{7}{r}@{\ntpad}}
\toprule
\ntheadrow
\nthead{Policy} & \nthead{S5 score} & \nthead{S7 score} & \nthead{S1--S6} & \nthead{Mean $J$} & \nthead{S7 passes} & \nthead{All passes} & \nthead{Violations}\\
\midrule
\multicolumn{8}{@{\ntpad}l}{\ntpanel{A}{Initial policies}}\\
ACT-Touch & 61.76 & 25.13 & 11.79 & \scorebest{13.70} & 1/5 & 4/35 & 26/35\\
SmolVLA-Vision & 00.00 & 41.87 & 01.10 & 06.92 & 2/5 & 2/35 & 24/35\\
ACT-Vision & 01.35 & 29.10 & 01.83 & 05.72 & 1/5 & 1/35 & 30/35\\
SmolVLA-Touch D & 00.82 & 06.60 & 01.01 & 01.81 & 0/5 & 0/35 & 28/35\\
Diffusion Policy (touch) & 00.00 & 02.70 & 00.49 & 00.80 & 0/5 & 0/35 & 24/35\\
Diffusion Policy (vision) & 00.00 & 02.40 & 00.31 & 00.61 & 0/5 & 0/35 & 28/35\\
\midrule
\multicolumn{8}{@{\ntpad}l}{\ntpanel{B}{Second set of policies}}\\
ACT-Touch & 26.14 & 04.05 & 06.69 & \scorebest{06.32} & 0/5 & 1/35 & 29/35\\
ACT-Vision & 01.20 & 03.52 & 01.73 & 01.98 & 0/5 & 0/35 & 29/35\\
SmolVLA-Vision & 01.05 & 03.15 & 01.13 & 01.41 & 0/5 & 0/35 & 26/35\\
SmolVLA-Touch & 00.45 & 03.00 & 00.48 & 00.84 & 0/5 & 0/35 & 20/35\\
Diffusion Policy (touch) & 00.00 & 03.00 & 00.30 & 00.69 & 0/5 & 0/35 & 27/35\\
Diffusion Policy (vision) & 00.00 & 02.85 & 00.20 & 00.58 & 0/5 & 0/35 & 29/35\\
\bottomrule
\end{tabular*}
\end{table*}

In the first evaluation, ACT-Touch averaged $13.70$ points and ACT-Vision averaged $5.72$. ACT-Touch completed three handovers, scoring $61.76$ on S5 against $1.35$ for ACT-Vision. With equal task weights, handover contributed $(61.76-1.35)/7=8.63$ points to a $7.98$-point lead. The other six tasks together favored ACT-Vision by $0.76$ points when averaged on their own. No other single omission reversed the ranking.

\begin{figure*}[htbp]
  \centering
  \includegraphics[width=\linewidth]{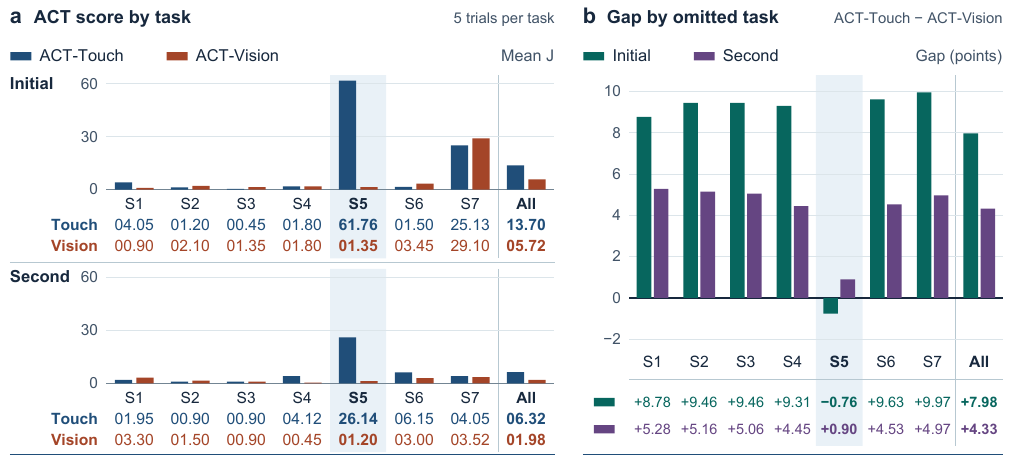}
  \caption{\textbf{Handover and the ACT ranking.} \textbf{a}, Mean $J$ for two sets of independently trained policies (five trials per task). \textbf{b}, ACT-Touch minus ACT-Vision after each omission. The final pair uses all tasks. Gaps use displayed scores before rounding the means. Only omitting S5 reverses the initial ranking ($-0.76$ versus $+0.90$ in the second set).}
  \label{fig:sensitivity}
\end{figure*}

\begin{samepage}
In the second evaluation, handover contributed $3.56$ of the $4.33$ points separating the ACT policies, using task scores before rounding the suite means. This time ACT-Touch led after every omission. Excluding handover left means of $3.01$ and $2.11$ (\autoref{tab:leaveone}). Neither policy completed a trial on the remaining six tasks, so partial progress and penalties explain the residual gap. The same ordering thus arises from different patterns of success.
\par\end{samepage}

In the first evaluation, SmolVLA-Vision ranked second overall despite earning no handover points. It achieved the highest ball grasping score, $41.87$, and passed two of five grasps. In the second evaluation no policy passed a grasp. The overall ranking alone cannot distinguish reliable grasping from a few successful attempts. We examine the loss of shared support in matched handovers (\autoref{sec:handover}) and the conditions under which a policy can find the ball (\autoref{sec:occlusion}).

\FloatBarrier
\subsection{O6 Policy Rankings}
\label{sec:o6_agents}

We compared all 11 O6 entries in the 21 December 2026 snapshot of the revised evaluator (\autoref{tab:o6_agents}). Six imitation policies provide the reference scores in \autoref{tab:revised_cloud}. Direct used a vision-language model to select among eight skills. Hybrid could invoke frozen ACT-Touch or choose among five skills. Rules selected deterministically from the same options. Hybrid and Rules could search with the hand open after a stall.

Two later entries, labeled Robot-Use Agent with reinforcement learning (RUA-RL), combine several controllers. Their configurations assign a residual policy to each of S1--S5, a programmed skill to cup stacking and a hybrid controller to ball grasping. For S7, the online hybrid can query a remote planner and the offline hybrid selects skills by rule. The dedicated S1--S6 controllers bypass the planner (\autoref{app:router}).

\begin{table*}[!htbp]
\centering
\ntcaption{How cup stacking and ball grasping affect the O6 ranking}{Five hidden trials per task. We compute subset means from rounded public task scores and use the official seven-task score for ranking. Bold marks the highest overall score. DP denotes Diffusion Policy. No entry passed any trial on S1--S5. Layers denote leaderboard tags. Rules combines a frozen policy with hand-coded contact skills and uses no RL training.}
\label{tab:o6_agents}
\ntsetup{8.3}{10.0}{1.9}{1.17}
\begin{tabular*}{\linewidth}{@{\extracolsep{\fill}\ntpad}lllrrrrrrrrrr@{\ntpad}}
\toprule
& & & \multicolumn{5}{c}{\nthead{Mean score $J$}} & \multicolumn{3}{c}{\nthead{Passes}} & \multicolumn{2}{c}{\nthead{Violations}}\\
\cmidrule(lr){4-8}\cmidrule(lr){9-11}\cmidrule(l){12-13}
\ntheadrow
\nthead{Controller} & \nthead{Layers} & \nthead{Regime} & \nthead{S1--S5} & \nthead{S1--S6} & \nthead{S6} & \nthead{S7} & \nthead{All} & \nthead{S6} & \nthead{S7} & \nthead{All} & \nthead{S7} & \nthead{All}\\
\midrule
RUA-RL online & Sys2+Sys1+Sys0 & RL & 01.99 & 09.45 & 46.75 & 97.57 & \scorebest{22.04} & 2/5 & 5/5 & 7/35 & 0/5 & 25/35\\
RUA-RL offline & Sys1+Sys0 & RL & 03.48 & 10.71 & 46.82 & 80.93 & 20.74 & 2/5 & 4/5 & 6/35 & 1/5 & 26/35\\
\midrule
Rules & Sys1+Sys0 & Fine-Tuned & 01.84 & 01.91 & 02.25 & 97.55 & 15.57 & 0/5 & 5/5 & 5/35 & 0/5 & 26/35\\
Hybrid & Sys2+Sys1+Sys0 & Fine-Tuned & 00.09 & 00.45 & 02.25 & 97.40 & 14.30 & 0/5 & 5/5 & 5/35 & 0/5 & 24/35\\
Direct & Sys2 & Zero-Shot & 00.00 & 00.19 & 01.12 & 64.07 & 09.31 & 0/5 & 3/5 & 3/35 & 1/5 & 28/35\\
\midrule
ACT-Vision & Sys1 & Fine-Tuned & 01.94 & 01.99 & 02.25 & 27.12 & 05.58 & 0/5 & 1/5 & 1/35 & 4/5 & 31/35\\
ACT-Touch & Sys1 & Fine-Tuned & 01.59 & 01.70 & 02.25 & 12.75 & 03.28 & 0/5 & 0/5 & 0/35 & 5/5 & 32/35\\
DP-Vision & Sys1 & Fine-Tuned & 00.64 & 00.84 & 01.80 & 09.30 & 02.05 & 0/5 & 0/5 & 0/35 & 3/5 & 29/35\\
SmolVLA-Touch & Sys1 & Fine-Tuned & 01.17 & 01.20 & 01.35 & 04.50 & 01.67 & 0/5 & 0/5 & 0/35 & 4/5 & 30/35\\
SmolVLA-Vision & Sys1 & Fine-Tuned & 01.00 & 01.02 & 01.12 & 04.50 & 01.52 & 0/5 & 0/5 & 0/35 & 4/5 & 32/35\\
DP-Touch & Sys1 & Fine-Tuned & 00.33 & 00.31 & 00.23 & 05.25 & 01.02 & 0/5 & 0/5 & 0/35 & 3/5 & 24/35\\
\bottomrule
\end{tabular*}
\end{table*}

Rules, Hybrid and Direct passed 13 of 15 ball grasps and none of their other 90 trials. All three outscored ACT-Vision over seven tasks and fell below it when we removed grasping. For example, S7 alone contributed $(97.55-27.12)/7=10.06$ points to the $9.99$-point lead of Rules over ACT-Vision.

The two RUA-RL entries retained a lead over ACT-Vision without S7. Both passed two of five cup stacks. Removing S6 as well reduced the online mean from $9.45$ to $1.99$ and the offline mean from $10.71$ to $3.48$. Across all 11 entries, only partial credit separated policies on S1--S5. None of those 275 trials passed. All 27 passes came from cup stacking (4) and ball grasping (23).

The online entry led overall but trailed its offline counterpart without S7. Public records do not identify which skills ran on each trial or whether the starting states matched. These rankings cannot isolate the effects of reinforcement learning or language planning. We therefore study search under matched local conditions in \autoref{sec:paired_o6}.

\section{Experiments}
\label{sec:experiments}

Handover separated the L20 imitation policies, while ball grasping accounted for most O6 passes. They also place different demands on touch. During handover the receiver must establish support before the donor lets go. During grasping the hand must first find the ball before any tactile response is possible. We use matched trials to study both decisions. Slip recovery provides a complementary test of grip force when two runs reach the same stages. We then check how reliably the evaluator detects these events and compare simulated fingertip readings with hardware measurements.

\subsection{Reliance on Tactile Feedback}
\subsubsection{Masking Effects Across Tasks}
\label{sec:exp_baselines}

We start with the L20 suite in which the ball is visible in an open bin. This gives a reference for the occlusion experiment in \autoref{sec:occlusion}. We trained ACT~\citep{zhao2023act}, Diffusion Policy~\citep{chi2024diffusion} and SmolVLA~\citep{shukor2025smolvla} with and without touch, using 315 of the 350 L20 demonstrations for training and 35 for validation. All three families received three camera views and 46 joint positions. The tactile variants also received 720 fingertip readings. We used common motion limits and generally replanned every ten actions. Pretraining and optimization differed, so we compare policies within each family (\autoref{tab:baseline_protocol}).

For each of the three tactile policies, we paired intact and masked runs on five initial states per task. These 105 pairs cover the whole suite. Five additional ACT handovers brought the total to 110 pairs.

ACT-Vision led the open-bin cloud evaluation with a mean of $10.20$, compared with $9.34$ for ACT-Touch. All three ACT-Vision passes occurred on ball grasping. ACT-Touch passed one grasp and one handover. Omitting grasping reversed the order, putting ACT-Touch ahead, $6.36$ to $1.89$ on the remaining six tasks (\autoref{tab:main_baselines}A). Locally, both passed two of 35 trials. In this setting the mean favored ACT-Touch by $1.40$ points, with a paired 95\% interval of $[-5.3,+8.1]$. These results give little basis for choosing a sensor configuration from the overall mean.

Two tasks accounted for most of the variation in how ACT responded to masking. The mean intact-minus-masked ACT score difference was just $-0.13$ points across the seven tasks, consistent at first glance with a policy that ignores touch. Yet the five-pair results in \autoref{tab:main_baselines}C show large changes in opposite directions on handover and grasping. Averaging across tasks almost cancels them. The two tasks also differ in when a tactile reading could affect the outcome. The hands must first share a load in S5, whereas a robot in S7 may locate the ball before it touches it.

\begin{table*}[!htbp]
\centering
\ntcaption{L20 policy scores and masking effects with the open bin}{A and B use five trials per task. B lacks local open-bin results for SmolVLA-Vision. Bold marks the best means. C compares intact and masked touch at fixed weights. \autoref{tab:task_breakdown} lists task scores.}
\label{tab:main_baselines}
\ntsetup{8.8}{10.4}{1.9}{1.19}
\begin{tabular*}{\linewidth}{@{\extracolsep{\fill}\ntpad}l*{6}{r}@{\ntpad}}
\toprule
\ntheadrow
\nthead{Policy} & \nthead{S5 score} & \nthead{S7 score} & \nthead{S1--S6} & \nthead{Mean $J$} & \nthead{Passes} & \nthead{Violations}\\
\midrule
\multicolumn{7}{@{\ntpad}l@{\ntpad}}{\ntpanel{A}{Hidden cloud trials}}\\
ACT-Touch & 25.31 & 27.23 & \scorebest{06.36} & 09.34 & 2 & 25\\
ACT-Vision & 04.65 & 60.07 & 01.89 & \scorebest{10.20} & 3 & 27\\
SmolVLA-Touch & 00.60 & 06.00 & 00.84 & 01.58 & 0 & 27\\
SmolVLA-Vision & 00.00 & 03.75 & 01.18 & 01.54 & 0 & 27\\
Diffusion Policy (touch) & 00.00 & 03.30 & 00.45 & 00.86 & 0 & 26\\
Diffusion Policy (vision) & 00.00 & 03.60 & 00.38 & 00.84 & 0 & 26\\
\midrule
\multicolumn{7}{@{\ntpad}l@{\ntpad}}{\ntpanel{B}{Local trials on matched initial states}}\\
ACT-Touch & 15.75 & 47.18 & \scorebest{04.05} & \scorebest{10.21} & 2 & 23\\
ACT-Vision & 14.32 & 42.70 & 03.16 & 08.81 & 2 & 20\\
SmolVLA-Touch & 03.08 & 32.64 & 01.46 & 05.92 & 1 & 28\\
Diffusion Policy (touch) & 00.00 & 05.70 & 00.38 & 01.14 & 0 & 20\\
Diffusion Policy (vision) & 00.00 & 04.35 & 00.42 & 00.99 & 0 & 21\\
\bottomrule
\end{tabular*}
\par\vspace{4pt}
\begin{tabular*}{\linewidth}{@{\extracolsep{\fill}\ntpad}lrrrr@{\ntpad}}
\multicolumn{5}{@{\ntpad}l@{\ntpad}}{\ntpanel{C}{Local score difference under masking (intact minus masked)}}\\
\ntheadrow
\nthead{Task set} & \nthead{Pairs per policy} & \nthead{ACT} & \nthead{SmolVLA} & \nthead{Diffusion Policy}\\
\midrule
Handover (S5) & 05 & +13.73 & +01.73 & 00.00\\
Ball grasp (S7) & 05 & −14.60 & −11.70 & +02.25\\
S1--S6 & 30 & +02.29 & +00.25 & 00.00\\
All seven tasks & 35 & −00.13 & −01.46 & +00.32\\
\midrule
\end{tabular*}
\par\noindent\hbox to \linewidth{\ntpad\nthead{Extended handover test (S5)}\hfil ACT only, 10 matched pairs\hfil Mean difference $+14.85$ points (95\% CI $[11.36,18.34]$)\ntpad}
\par\vspace{3pt}\hrule height \heavyrulewidth\relax
\end{table*}

\FloatBarrier
\subsubsection{Load Transfer During Handover}
\label{sec:handover}

The ten matched handovers gave the same binary result in both conditions. No attempt satisfied the completion criteria, so the completion-based index was zero. The progress records, however, separated the two conditions on every initial state. With intact touch, ACT reached $P=0.75$ in every trial. The receiving hand had established a stable hold. With touch masked, ACT reached only $P=0.15$ each time, corresponding to the donor hold. The first missing event was shared support, which requires at least $0.10\,\mathrm{s}$ of simultaneous support from the hands. Examining the final placement alone would therefore direct attention to a stage that the masked policy never reached.

Masking also reduced the number of violation-free handovers from five to zero. Together these changes lowered the mean score from $16.875$ to $2.025$. All ten paired differences favored intact touch, with a mean of $14.85$ points (95\% paired bootstrap interval $[11.36,18.34]$, exact two-sided sign-flip $p=0.00195$). Adjusting across seven tasks gave $p=0.0137$. The first five pairs motivated the extension to ten, so this remains an exploratory result for one checkpoint. The adjustment does not account for the decision to extend the experiment (\autoref{app:uncertainty}).

One explanation is that receiving an uninterrupted stream of zeros disrupts the policy even before the hands share a load. We therefore tested a milder intervention that retained large readings and discarded weak ones. Raising the detection threshold to $1.0\,\mathrm{N}$ lowered the mean from $15.75$ to $1.80$ on the original five states, with a decline on each state (\autoref{fig:tri_robustness}b). The direction agrees with full masking, although five pairs give a two-sided sign-flip $p=0.0625$. We lack counts of the cells that remained active under this threshold. The result locates a vulnerable stage of the transfer but cannot identify the sensory feature used to coordinate it.

\begin{figure*}[!htbp]
  \centering
  \includegraphics[width=\linewidth]{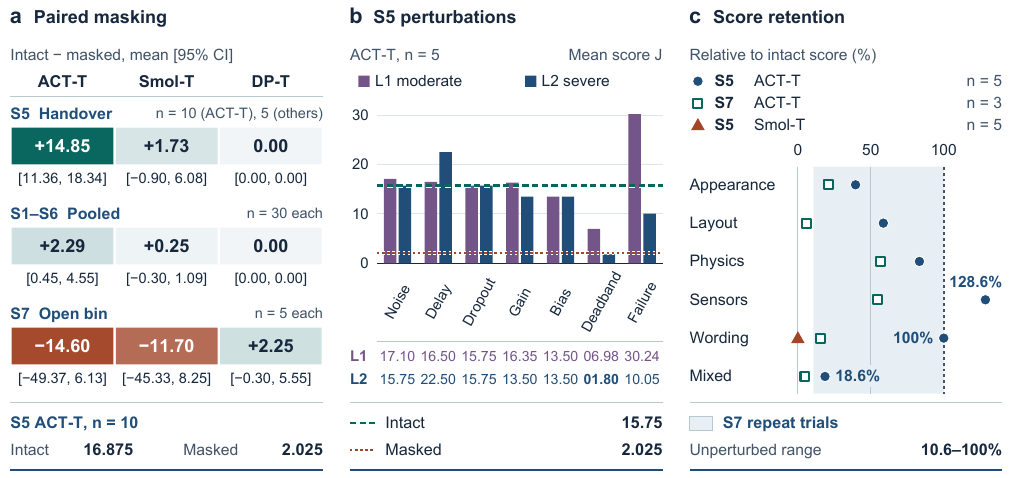}
  \caption{\textbf{Paired masking and perturbation tests on the L20 open-bin suite.} \textbf{a}, Mean paired differences (intact minus masked) with $95\%$ bootstrap intervals ($10{,}000$ resamples) for $n$ pairs. S1--S6 pools five pairs per task. Its plotted ACT bar reflects $10{,}000$ resamples ($[0.45,4.55]$); \autoref{sec:exp_fusion} reports the $500{,}000$-resample interval ($[0.40,4.54]$). Masking reduced the score in all ten ACT handovers ($\text{TRI}_J=14.85$, exact $p=0.0020$, seven-task Holm $p=0.014$). \textbf{b}, T, Smol and DP denote tactile input, SmolVLA and Diffusion Policy. Raising the S5 deadband to $1.0\,\text{N}$ reduced ACT's score from $15.75$ to $1.80$ over five trials. Full masking gave $2.025$. \textbf{c}, ACT retained $100\%$ of its S5 score after paraphrasing and $18.6\%$ under mixed shifts. SmolVLA retained $0\%$ after paraphrasing. Shading spans three unperturbed S7 runs ($10.6$--$100\%$ retention). Rendering variability confounds the S7 estimates (open squares).}
  \label{fig:tri_robustness}
\end{figure*}

\subsubsection{Grip Force During Slip Recovery}
\label{sec:s1_ppo}

The handover result suggests looking for lost stages when feedback is removed. In human lifting, grip depends on friction~\citep{johansson1984roles}, and local slip can elicit a corrective increase in force~\citep{johansson1987signals,delhaye2021slip}. A robot might avoid the need to react by clamping the can before loading. If the evaluation rewards only lifting and placement, this strategy can look as effective as adapting the grip after loading. We limit the initial grip to twice the minimum holding force and measure the ratio of these forces before the load arrives. This check makes it possible to distinguish the two strategies even if their object trajectories end in the same place.

We tested seven controllers on 20 matched initial states for the heavy can with the O6 hand. Each follows the mean of the demonstration trajectories. A recurrent policy trained by proximal policy optimization (PPO) can add small corrections to the arm and finger targets~\citep{johannink2019residual,schulman2017proximal}. Controllers C and D use the same weights with touch masked and intact, respectively. Controller B learns corrections without touch. These 140 local trials use one target and a fixed camera arrangement. We report them separately from the cloud evaluations and give the training procedure in \autoref{app:s1_ppo}.

Masking increased the number of trials reaching all seven stages from 13 to 15. Yet the median initial grip ratio rose from $1.20$ to $3.91$, and the number exceeding the limit rose from five to 20 (\autoref{tab:s1_ppo}). The mean score fell by $30.26$ points (Holm-adjusted $p=0.0029$ across 21 controller pairs). Passes fell from six to zero, but the corresponding adjusted $p=0.50$ leaves considerable uncertainty about the completion rate. The grip ratio identifies when the two conditions diverged, before the extra load arrived.

The totals alone cannot tell us whether the same initial states led to full progress in both conditions. We therefore examined the nine initial states on which both runs reached every stage (\autoref{app:s1_ppo}). In these pairs the progress score was identical by construction. With touch masked, the hand exceeded the grip limit on all nine and passed none. With intact touch, it exceeded the limit on two and passed four. The four masked counterparts also violated force and penetration limits, so excessive initial grip alone cannot explain their failures. This descriptive subset is selected by the outcomes of both runs, so we use it to illustrate the failure mode and retain all 20 pairs for inference. Even when progress agrees exactly, force measurements can change the interpretation of the action.\par

\begin{table*}[!htbp]
\centering
\ntcaption{O6 slip recovery on 20 matched heavy-can trials per controller}{A trial can reach all seven stages and still fail a rule check. Excess grip counts trials above the pre-load limit among those with a measurable grip ratio. E0--E2 use the first camera image to align the reach.}
\label{tab:s1_ppo}
\ntsetup{9.0}{10.7}{3.0}{1.39}
\begin{tabular*}{\linewidth}{@{\extracolsep{\fill}\ntpad}llrrrrr@{\ntpad}}
\toprule
\ntheadrow
\nthead{ID} & \nthead{Controller} & \nthead{All stages} & \nthead{Passes} & \nthead{Any violation} & \nthead{Excess grip} & \nthead{Mean $J$}\\
\midrule
A & Prior only & 03 & 01 & 14 & 05/16 & 10.85\\
B & Proprioceptive PPO & 12 & 04 & 15 & 02/17 & 27.33\\
C & Tactile PPO with touch masked & 15 & 00 & 20 & 20/20 & 07.71\\
D & Tactile PPO & 13 & 06 & 12 & 05/20 & 37.97\\
\midrule
E0 & Aligned prior only & 08 & 02 & 16 & 14/20 & 15.94\\
E1 & Aligned prior with frozen D & 07 & 04 & 09 & 01/20 & 30.89\\
E2 & Aligned tactile PPO & 16 & 12 & 08 & 00/19 & 63.63\\
\bottomrule
\end{tabular*}
\end{table*}

The policy trained without touch passed four trials. Its performance shows why the zero passes after masking cannot establish a physical need for fingertip sensors. Placement of the hand also mattered. A tactile controller trained with noisy position corrections and aligned using the first camera image passed 12 of 20 trials. All eight failures exceeded the penetration limit, including four that reached every stage. On 20 further initial states this controller passed eight times (\autoref{tab:o6_dev}). Training also changed with alignment, so its independent contribution remains uncertain.

\subsection{Ball Grasping Under Occlusion}
\label{sec:occlusion}

\subsubsection{Visual Access to the Ball}

With the bin open, ACT-Vision could in principle locate the ball before reaching in and then follow a learned path to that point (\autoref{tab:main_baselines}). ACT-Touch could also have used this cue. Its score rose when we removed touch, but three unperturbed runs on the same five starting states yielded means from $9.08$ to $47.18$. Rendering the same scene again changed the very first action (\autoref{sec:exp_fusion}). This variability makes the masking result difficult to interpret.

\begin{figure*}[!htbp]
  \centering
  \includegraphics[width=\linewidth]{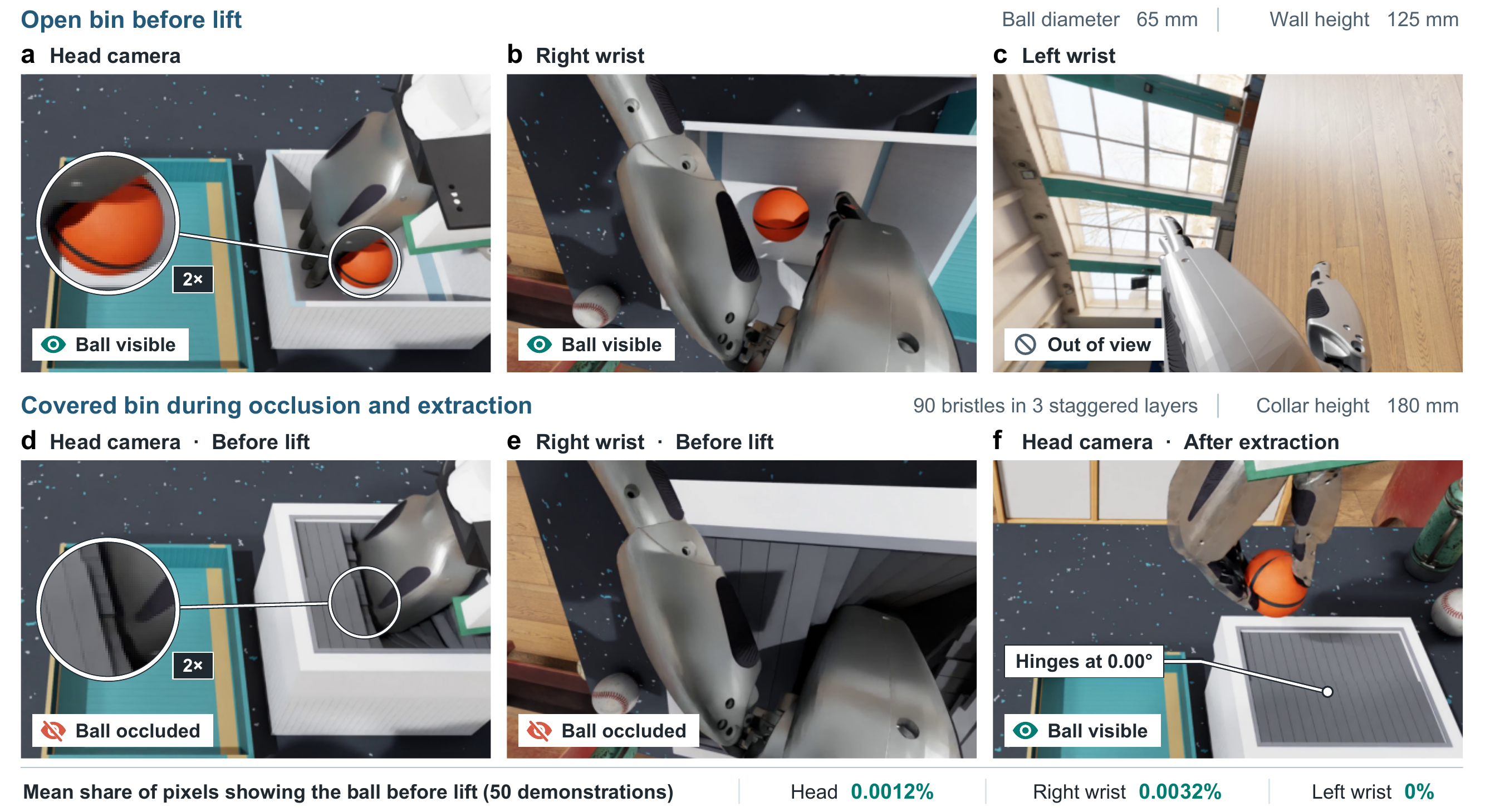}
  \caption{\textbf{Ball visibility in S7.} \textbf{a--c}, In the open bin, only the head and right wrist cameras see the ball. \textbf{d--e}, In the covered bin, the bristles close around the wrist and obscure the ball. \textbf{f}, The hinges return to $0.00^\circ$ after extraction. Percentages are means over 50 reference trajectories. Bristle motion may still provide indirect cues.}
  \label{fig:s7_lid_comparison}
\end{figure*}

To reduce the direct visual cue, we covered the bin with three staggered layers of flexible bristles. The bristles part as the wrist enters and close behind it. We measured what each camera could see in 50 scripted demonstrations (\autoref{fig:s7_lid_comparison}). Before lift, the ball occupied an average of $0.0012\%$ of the head image and $0.0032\%$ of the right wrist image. It was invisible from the left wrist. All 50 reference attempts succeeded, so the lid still allowed a controller with access to the physical state to complete the task.

These measurements describe the reference paths. A learned policy could approach from another angle or track a moving bristle. We also changed the fingertip geometry to prevent the ball from catching in a seam. Because contact dynamics, demonstrations and training differed between settings, we ask which strategies work in the covered bin without attributing the entire score change to occlusion.

\subsubsection{Grasping With and Without Touch}

\begin{table*}[htbp]
\centering
\ntcaption{Paired tactile masking in covered-bin grasping with L20}{Each policy ran on five matched initial states. $\mathrm{TRI}_J$ gives the intact minus masked score. Intervals use bootstrap resampling and $p$ values use sign flips. SmolVLA variants A--D share one vision control: A adds a separate tactile token, B injects touch into the action-expert input projection, and C--D modulate all 16 expert layers via RMSNorm (55\% contact oversampling vs.\ uniform sampling).}
\label{tab:covered_bin}
\ntsetup{9.0}{10.8}{3.4}{1.38}
\begin{tabular*}{\linewidth}{@{\extracolsep{\fill}\ntpad}l*{5}{r}@{\ntpad}}
\toprule
\ntheadrow
\nthead{Tactile policy} & \nthead{Intact} & \nthead{Masked} & \nthead{$\text{TRI}_J$} & \nthead{95\% CI} & \nthead{$p$}\\
\midrule
ACT & 09.60 & 08.40 & +01.20 & [−03.0, +05.4] & 0.750\\
SmolVLA A & 08.25 & 04.95 & +03.30 & [+00.2, +06.2] & 0.188\\
SmolVLA B & 12.00 & 13.80 & −01.80 & [−05.4, \phantom{+}00.0] & 1.000\\
SmolVLA C & 13.50 & 13.50 & 00.00 & [−04.5, +04.5] & 1.000\\
SmolVLA D & 41.82 & 04.50 & +37.32 & [+03.0, +72.2] & 0.125\\
Diffusion Policy & 03.00 & 02.70 & +00.30 & [\phantom{+}00.0, +00.9] & 1.000\\
\midrule
\end{tabular*}
\par\noindent\hbox to \linewidth{\ntpad\nthead{Vision control scores}\hfil ACT \enspace 10.80\hfil SmolVLA (A--D) \enspace 44.75\hfil Diffusion Policy \enspace 02.40\ntpad}
\par\vspace{3pt}\hrule height \heavyrulewidth\relax
\end{table*}

In the first L20 leaderboard evaluation, SmolVLA-Vision retrieved the ball in two of five trials (\autoref{tab:clean}A). It also succeeded in two of five local trials (\autoref{tab:covered_bin}). These successes establish that a policy can solve the covered task without tactile input. How reliably it can do so is less clear. Six subsequent L20 policies, including another SmolVLA vision control, failed all 30 cloud grasps (\autoref{tab:clean}B).

Masking raised SmolVLA B's score by $1.80$ points. Variant D, trained with uniform sampling and adaptive normalization, passed two of five local trials with touch and none without. These two trials accounted for $94.4\%$ of the $37.32$-point mean loss. The paired bootstrap interval was $[3.00,72.23]$, but the exact sign-flip test gave $p=0.125$. The interval and test use different reference distributions (\autoref{app:uncertainty}).

\begin{samepage}
There is a simple reason why tactile and touch-free strategies might coexist. A $65\,\mathrm{mm}$ ball starts within a region of only $15.4\times22.8\,\mathrm{mm}$. An open hand could sweep through much of that region before closing. A sweep can solve the problem of finding the ball while leaving open the question of when to close. To test their contributions directly, we kept one policy fixed and intervened on these two parts of its motion.
\par\end{samepage}

\subsubsection{Contact Search and Finger Closure}
\label{sec:paired_o6}

We chose a frozen O6 ACT-Touch policy because an earlier O6 evaluation showed an extreme discrepancy between progress and compliance. With padded images, ACT-Touch reached every stage in all five grasps and violated a rule in each (\autoref{tab:o6_cloud}). Those records do not identify the offending rule. In a separate evaluation under revised rules, pre-contact finger motion affected 22 of 30 O6 grasps (\autoref{tab:o6_rules}). We asked whether simply postponing closure could turn a failed attempt into a valid one. The local intervention tests a possible strategy on O6 and leaves open how SmolVLA succeeded on L20.

We compared unmodified ACT with two controlled changes. The first held the six right-hand finger targets fixed until two successive observations, $35\,\mathrm{ms}$ apart, registered touch. This gate lets the arm continue to move while delaying closure. The second retained the gate and added a lateral sweep at $25\,\mathrm{mm/s}$ when the arm stalled. The sweep follows a fixed path without access to the ball position. After development we froze the thresholds and ran each controller once on 20 new matched initial states. All three conditions used the same policy weights and local evaluation rules.

\begin{table*}[!htb]
\centering
\ntcaption{Local O6 ball grasping on 20 matched trials per controller}{Intervals are 95\% Wilson limits for the pass rate. Motion flags count trials with a finger target change above $0.06\,\mathrm{rad}$ in either direction during the pre-contact window, among trials that reached confirmed touch. No gate-only trial reached confirmed touch.}
\label{tab:paired_o6}
\ntsetup{9.0}{10.7}{2.5}{1.35}
\begin{tabular*}{\linewidth}{@{\extracolsep{\fill}\ntpad}lrrrrrrr@{\ntpad}}
\toprule
\ntheadrow
\nthead{Controller} & \nthead{All stages} & \nthead{Passes} & \nthead{95\% CI (\%)} & \nthead{Violations} & \nthead{Motion flags} & \nthead{Mean $P$} & \nthead{Mean $J$}\\
\midrule
ACT baseline & 13 & 00 & [00.0, 16.1] & 20 & 20/20 & 0.738 & 10.88\\
Gate only & 00 & 00 & [00.0, 16.1] & 00 & No eligible trials & 0.100 & 03.00\\
Gate + search & 19 & 16 & [58.4, 91.9] & 03 & 02/20 & 0.963 & 80.42\\
\bottomrule
\end{tabular*}
\end{table*}

\begin{figure*}[!htb]
\centering
\includegraphics[width=\linewidth]{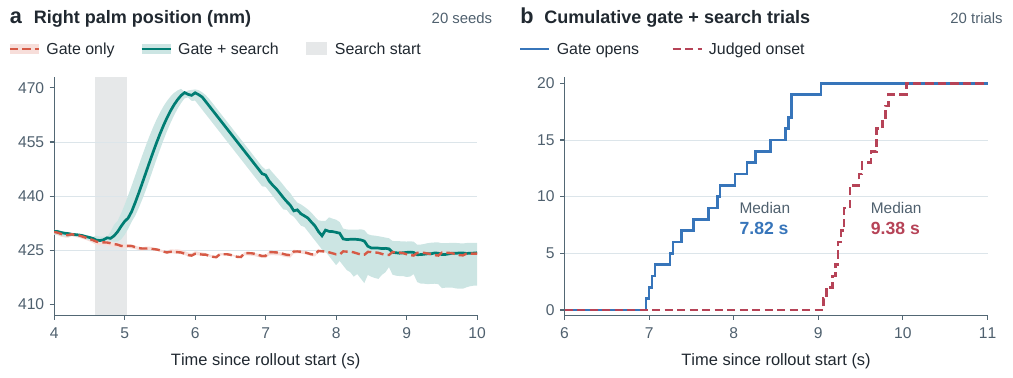}
\caption{\textbf{Motion and contact during the O6 search intervention.} \textbf{a}, Right palm $y$ coordinate in the simulation frame. Lines show medians across 20 trials, ribbons show interquartile ranges and the gray band spans the times at which the stall detector started the search. \textbf{b}, Cumulative trials reaching gate release or the onset of sustained force with a tactile signal. The motion window ends at the earlier of this joint onset and the onset of sustained force alone (not plotted). The panels use different time ranges.}
\label{fig:s7_motion}
\end{figure*}

Unmodified ACT reached every stage in 13 trials but triggered the motion rule in all 20. Holding the fingers open eliminated the recorded violations, yet it produced no passes (\autoref{tab:paired_o6}). A missing violation can mean the robot never reached the point of evaluation. The evaluator checks early finger motion only after the hand reaches the required touch stage. With the gate alone, just one trial registered brief physical contact and none qualified for the check. A comparison restricted to trials with a motion verdict would discard the entire gated condition.

The palm trajectories explain the missing contact. With the gate alone, the median palm position along the search axis stayed within $2\,\mathrm{mm}$ of the same point from 6 to 10 seconds (\autoref{fig:s7_motion}a). The fingers were waiting for a signal that the stationary hand could rarely generate. With the sweep enabled, the arm began searching in all 20 trials. The hand reached the touch stage in every trial, reached all stages in 19 and passed 16 (80\%, 95\% Wilson interval $58.4$--$91.9\%$). Sixteen matched pairs favored adding search and none favored the gate alone (exact two-sided McNemar $p=3.05\times10^{-5}$).

Search changes what the hand can sense. If the fingertips stop just short of the ball, another second of waiting yields the same zero reading as an empty bin. A lateral movement can distinguish the two situations by bringing a finger across the ball's surface. Earlier work on grasping unseen objects used active tactile scanning to locate the object before grasping~\citep{murali2020grasp}. Here the search follows a fixed path. A tactile response along that path releases the constraint on finger motion.

Both controllers use the same tactile trigger and the same underlying policy. Adding search changes the probability of encountering the ball and the configuration of the hand when it does. It might also put the hand in a better position for a largely automatic grasp. A controller that made the same sweep and closed at a preset time would separate that geometric advantage from the value of waiting for a tactile signal. We did not run that control. The gain of 16 passes measures the benefit of adding search to this gated policy.

\endgroup
\subsubsection{Sensitivity to the Definition of Contact}
\label{sec:contact_onset}

Once the hand finds the ball, the evaluation depends on when the fingers begin to move relative to contact. The task is designed to rule out closing around a memorized location before feeling the ball. A brush against the surface creates a difficulty for that rule. A fingertip can register a brief load, roll away as the hand moves and press against the ball again. The robot can react to the first touch even though the evaluator only recognizes the second as sustained contact.

We can distinguish these events because the record contains three separate times. The first physical contact occurs when any finger exerts a positive normal impulse on the ball. The controller permits closure after two positive tactile observations $35\,\mathrm{ms}$ apart. The evaluator requires force and a tactile signal together for $40\,\mathrm{ms}$ and dates the event to the start of that interval. A pair of positive readings cannot establish that the load persisted between them. Conversely, a sustained load distributed across several cells may precede the first detectable tactile reading.

The sweep changed which fingers encountered the ball. The thumb led in 16 of 20 baseline trials and in none with search. With search, the index finger led in 12 trials and the middle finger in seven, with one tie. In every search trial physical contact preceded gate release. Sustained force began before release in 18 trials, yet the joint force and tactile criterion began after release in all 20. These observations place the decision to permit closure between two plausible definitions of contact.

The local O6 rule checks how far a finger target moves over the half-second preceding the earlier of sustained force or the joint criterion. Consider a hand that begins to close after the force stabilizes but before a cell registers enough pressure for sustained touch. Moving the endpoint to the joint criterion shifts the window forward, so it can include part of that response. The same motion can then exceed the $0.06\,\mathrm{rad}$ limit even though the finger was already pressing on the ball (\autoref{app:contact_audit}).

We tested that explanation by rescoring the recorded commands with only the endpoint changed. The number of flagged trials rose from two to 20, including all 16 original passes. Both analyses agree that the sweep brought the hand into contact on all 20 attempts. They disagree on whether the ensuing finger motion was premature. The distinction also matters for diagnosing errors. A motion flag records a change in the target angle in either direction. It cannot tell us whether the finger closed in anticipation, opened to avoid a collision or adjusted to a brief contact.

\subsection{Evaluation Reliability}
\label{sec:validation}

\subsubsection{Validation of Physical Events}

We examined successful scripted trials with a known sequence of actions, from the transfer of support in a handover to the deformation of a cup wall during stacking. We then introduced specific violations into the recordings and checked whether the evaluator rejected them.

\begin{figure*}[!htbp]
  \centering
  \includegraphics[width=.95\linewidth]{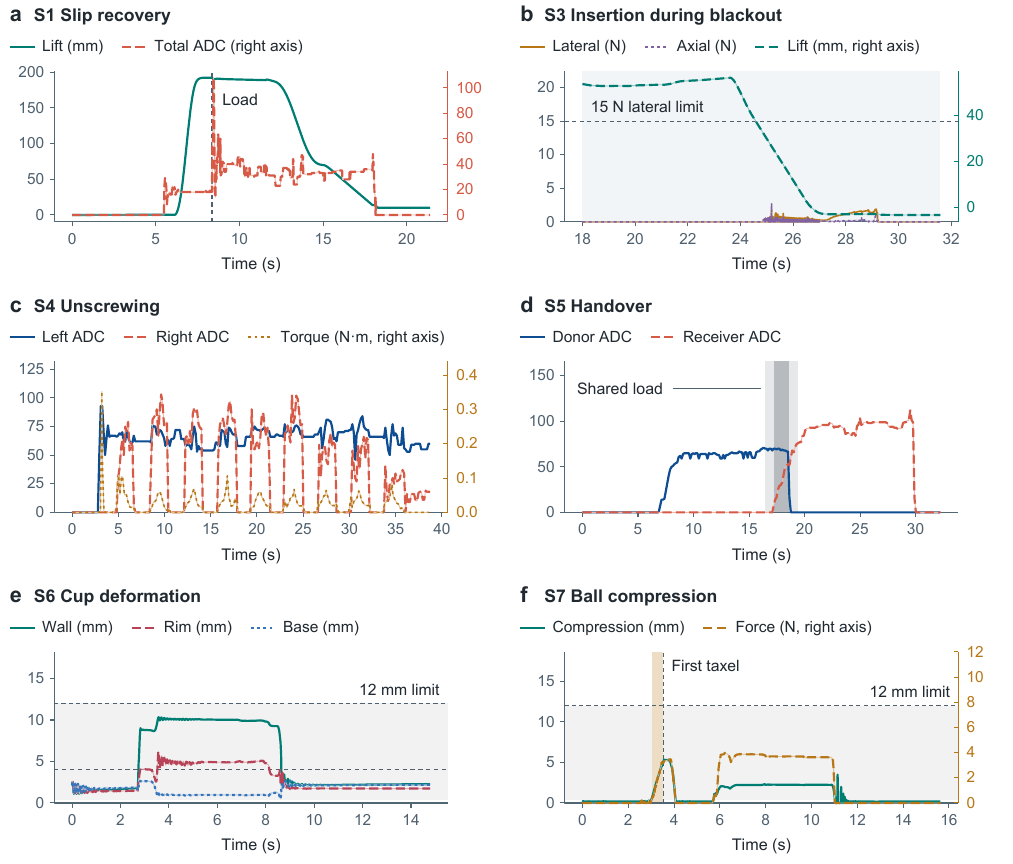}
  \caption{\textbf{Contact events in individual scripted trials.} \textbf{a}, The privileged S1 controller responds to a $2.10\times$ load shock with a $2.34\times$ grip increase. \textbf{b}, The S3 controller searches for the bore with RGB masked. \textbf{c}, Nine regrasp cycles unscrew the cap in S4. The torque envelope uses $2000\,\text{Hz}$ samples. \textbf{d}, In S5, the hands share the load for 2.96 s (light gray band), including 1.42 s of overlapping tactile readings (dark gray band). \textbf{e}, The S6 cup wall deforms and rebounds after nesting. \textbf{f}, In S7, the shaded nudge precedes fingertip contact and closure. In \textbf{e} and \textbf{f}, light gray shading marks the allowed range of deformation during lifting. The lower dashed line in \textbf{e} marks the residual limit of 4 mm.}
  \label{fig:physical_signatures}
\end{figure*}

The reference trajectories illustrate why the timing of each measurement matters. In the handover example, the evaluator detected an interval of shared support that extended beyond the overlap in fingertip readings. In ball grasping, compression peaked at $5.34\,\mathrm{mm}$ just after the first fingertip response. Force peaked more than two seconds later, when compression had already fallen to $1.95\,\mathrm{mm}$ (\autoref{fig:physical_signatures}d,f). Combining the two maxima into a single putative contact state would describe a configuration the hand never occupied. We retain the time of each peak and the value of the other signal at that time.

The evaluator rejected all seven types of injected violation. They included insufficient and excessive cup deformation, premature finger closure, excessive ball compression, excessive initial grip, an upturned palm and a gap in box support. Sampling still limits the check. Rescoring 11 violating rigid-object trials at the full simulator rate and at the recorded $200\,\mathrm{Hz}$ gave the same completion and progress in all 11. The lower rate missed a penetration violation in one reorientation trial, changing its score from $1.50$ to $3.00$. All five handovers agreed. This check supports the particular stage comparisons above while identifying a source of error in penalties for brief events (\autoref{app:scoring_checks}).

\subsubsection{Comparison With Hardware Measurements}
\label{sec:exp_real2sim}

The previous checks concern whether the evaluator reads the simulated trajectory correctly. A different question is whether the sensors on a physical hand would produce comparable observations. We examined motion and touch separately using ten physical ball grasps with a ROKAE AR5-08 arm and an O6 hand. Replaying the arm motions in simulation reproduced wrist positions within $1$--$3\,\mathrm{mm}$. After one shared adjustment of $44.9\,\mathrm{mm}$ to the table height, all ten release poses fell inside the target bin. We supplied the recorded commands throughout, so the test did not require a policy to act on the simulated readings.

\begin{figure*}[!htbp]
  \centering
  \includegraphics[width=.85\linewidth]{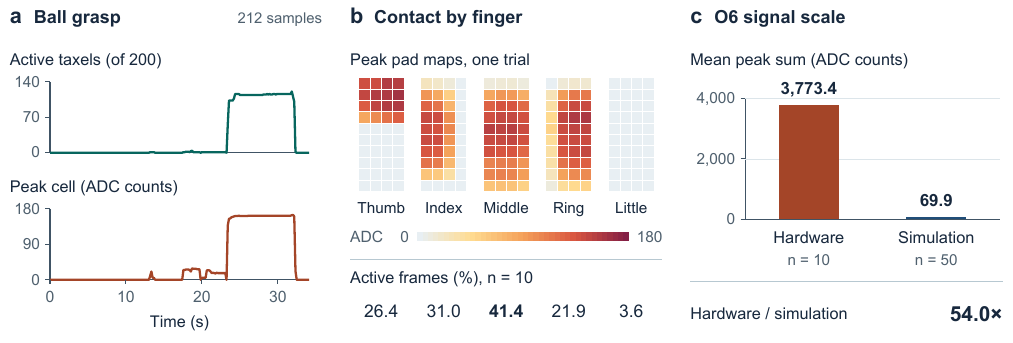}
  \caption{\textbf{O6 tactile signals during occluded ball grasping.} \textbf{a}, Active taxels and peak cell reading on the right hand in one physical trial. \textbf{b}, Peak pad maps for the same trial. Percentages show the mean fraction of active frames per finger across ten physical trials. \textbf{c}, Mean peak single-finger sums for ten physical grasps and 50 simulated S7 demonstrations.}
  \label{fig:real2sim_audit}
\end{figure*}

\begin{samepage}
Peak tactile readings differed sharply. For each grasp we summed the readings over the cells of each finger and took the largest sum across fingers and time. In the physical trials the middle finger registered contact in $41.4\%$ of frames on average, compared with $3.6\%$ for the little finger. This uneven distribution makes the readout sensitive to the shape of a grasp as well as the response of the sensor. The mean peak was $3{,}773.4$ counts in the ten hardware trials and $69.9$ in 50 simulated O6 reference demonstrations (\autoref{fig:real2sim_audit}). Both used a $10\times4$ array per finger, but the contact patterns and force distributions could differ. The $54.0$-fold gap shows that simulated tactile amplitudes are not calibrated to hardware, so a controller using a tactile threshold may close at a different time on the physical hand.\par\end{samepage}

Studies of simulation fidelity compare policy performance in matched real and simulated environments~\citep{li2024simpler}. For touch, we would first apply known loads at matched locations and calibrate the cell responses. Only then could we test whether a policy reacts to the same physical events on hardware.

\subsection{Discussion and Limitations}
\label{sec:discussion}

The handover, slip recovery and ball grasping experiments point to different interventions for improving a policy. In the handover pairs, the receiving hand never secured the load when we masked touch. The relevant question is how the receiving hand establishes support. In slip recovery, the hand can complete the trajectory but starts with too much force. Improving the path alone could leave that behavior intact. In ball grasping, withholding closure prevents an early movement but can also prevent the hand from ever finding the ball. The sweep gives this controller an opportunity to obtain the signal it is waiting for.

The distinction between masking and training provides a practical test for future tactile policies. If removing touch first changes behavior after contact, the time of the first divergence narrows the set of plausible explanations. If the policies already follow different paths before the first signal, an input bias or a change in the visual observations could explain a later score gap. Repeating the intact run from each initial state would establish the variation against which to judge that divergence. This control is especially important when a few successful grasps dominate an average.

The cloud ranking raises a complementary question about task coverage. In \autoref{tab:o6_agents}, a controller can lead the suite while passing only two types of task. Even the highest mean on the five rigid tasks, $3.48$, reflects partial progress alone. Reporting pass counts by task distinguishes broader coverage from a higher score on tasks that a controller can already solve.

With typically one training run per configuration and five cloud trials per task, we have little information about variation across runs~\citep{agarwal2021precipice}. The ten-pair handover extension was exploratory, and the local interventions cover particular checkpoints. The offline RUA-RL controller passed two of five local trials each on slip recovery and handover, but zero of five on each of the same two tasks in the cloud (\autoref{tab:o6_dev}). The starting states and evaluation conditions can differ across these runs. Repeating training would help distinguish a strategy learned consistently from one acquired by chance. Varying the ball's position over a larger area and repeating the render for each position would test whether the touch-free successes depend on a spatial prior. Changing the requested target within a scene would test whether a policy can redirect its search in response to language.\par

Two aspects of the simulator further restrict interpretation. Our array measures normal force and omits shear. The results may differ for optical sensors such as GelSight and DIGIT~\citep{yuan2017gelsight,lambeta2020digit} or their simulated counterparts~\citep{wang2022tacto}. The compliant objects deform without changing the simulated hand motion, which removes one possible source of proprioceptive feedback. In addition, we trained separate policies on L20 and O6. A difference between their scores combines changes in morphology, sensing and training. Transfer of one controller across these hands or to a different design such as LEAP Hand remains an open question~\citep{openx2024embodiment,shaw2023leaphand}.

\begin{samepage}

\section{Conclusion}
\label{sec:conclusion}

We introduce DexGauge, a simulation benchmark for evaluating dexterous manipulation beyond task success. Across seven tasks and two dexterous hand designs, DexGauge combines physical measurements with controlled experiments to investigate how robots use tactile feedback. Our experiments show that policies with identical success rates can exhibit substantially different manipulation behaviors. For example, tactile feedback helps the receiving hand establish a stable grasp during handover, while removing it can lead to excessive grip forces during slip recovery. We also find that a policy may rely on tactile feedback even when another policy can learn the same task without it. These findings highlight the importance of evaluating how robots interact with objects throughout manipulation and provide a foundation for developing more reliable dexterous manipulation policies.\par\end{samepage}

\clearpage
\endgroup
\begingroup
\linespread{1.05}\small
\setlength{\bibsep}{4pt plus 1pt minus 1.5pt}
\renewcommand{\bibsection}{\pdfbookmark[1]{\refname}{references}\section*{\refname}}
\interlinepenalty=10000
\bibliographystyle{unsrtnat}
\bibliography{references}
\endgroup
\clearpage
\appendix
\phantomsection
\addcontentsline{toc}{section}{Appendix}
\addtocontents{toc}{\protect\setcounter{tocdepth}{0}}
\appendixbookmarks
\section{Comparison with Other Manipulation Benchmarks}
\label{app:benchmarks}

\subsection{Task coverage and evaluation settings}
\label{app:coverage}

\autoref{tab:bench_scope} compares the unit of evaluation across manipulation benchmarks. In CALVIN, for example, a policy may finish the first four instructions in a sequence and fail on the fifth~\citep{mees2022calvin}. In DexGauge, a policy can fail a single instruction to pass a box after completing several physical stages. A stage such as shared support has no separate language command. The evaluator infers it from the forces applied by the two hands. We count the transfer once and use its stages to identify where support was lost.

Benchmarks also vary in how they select the initial conditions. RoboTwin varies scene conditions to probe robustness~\citep{chen2025robotwin2}. Our matched trials deliberately reproduce the same object pose and physical properties. If the receiving hand fails to make contact after masking, we can exclude a change in the initial position of the box as an explanation. The two runs can still diverge as soon as the robot moves. We therefore restrict this interpretation to the local paired trials, where we can verify the initial conditions.

The role of hardware also differs across benchmarks. SIMPLER evaluates how closely simulated trials reproduce policy rankings on physical robots~\citep{li2024simpler}. RoboDojo uses complementary task sets to assess capabilities in simulation and performance under physical deployment conditions~\citep{chen2026robodojo}. In DexGauge, physical measurements on the O6 hand help assess the simulated fingertip response (\autoref{sec:exp_real2sim}). All DexGauge policy scores come from simulation.

\begin{table*}[!htbp]
\centering
\ntcaption{Scope and evaluation targets of manipulation benchmarks}{Counts follow each cited study. Simulated and physical tasks are listed separately for distinct suites.}
\label{tab:bench_scope}
\ntsetup{9.45}{11.7}{3.8}{1.50}
\begin{tabularx}{\linewidth}{@{\ntpad}>{\raggedright\arraybackslash}p{.174\linewidth}>{\raggedright\arraybackslash}p{.244\linewidth}>{\raggedright\arraybackslash}p{.240\linewidth}>{\raggedright\arraybackslash}X@{\ntpad}}
\toprule
\ntheadrow
\nthead{Benchmark} & \nthead{Coverage} & \nthead{Capability tested} & \nthead{Representative outcome}\\
\midrule
RLBench~\citep{james2020rlbench} & 100 simulated tasks & Manipulation across task variations & Success under task-specific conditions, including ordered actions.\\
CALVIN~\citep{mees2022calvin} & 34 skills in four simulated environments & Following a sequence of language instructions & Success rates for the first one through five instructions in a chain.\\
LIBERO~\citep{liu2023libero} & 130 simulated tasks in four suites & Transfer across objects, layouts and goals & Success on new tasks and retention of previously learned tasks.\\
RoboTwin~\citep{chen2025robotwin2} & 50 simulated tasks, five dual-arm designs & Coordinated manipulation under scene variation & Success in clean and randomized scenes, with a separate hardware study on four tasks.\\
\midrule
Bi-DexHands~\citep{chen2023bidexhands} & 20 simulated tasks with two dexterous hands & Coordination under single- and multi-agent control & Task rewards, including average reward in the multitask setting.\\
SoftGym~\citep{lin2021softgym} & Six medium and four hard tasks in simulation & Manipulating rope, cloth and fluids & Normalized final performance on the medium tasks.\\
\midrule
SIMPLER~\citep{li2024simpler} & Paired simulation and robot trials on Google Robot and WidowX & Fidelity of simulated policy evaluation & Correlation of success rates and discrepancies in policy rankings across settings.\\
RoboDojo~\citep{chen2026robodojo} & 42 simulated tasks and 18 physical tasks & Generalization, memory, precision, long horizons and open vocabulary & Success and partial progress in simulation, complemented by physical deployment tests.\\
\midrule
\textbf{DexGauge} & Seven simulated tasks, two hand designs & Feedback control during contact, load transfer and deformation & Completion, physical stages reached and constraint violations with intact or altered tactile input.\\
\bottomrule
\end{tabularx}
\end{table*}

\clearpage
\subsection{Tactile observations and experimental controls}
\label{app:tactile_studies}

The availability of tactile data, the inputs a policy receives and the intervention used to test it are separate design choices (\autoref{tab:bench_touch}). For example, Bench2Dex records tactile maps, while its default baselines observe images and joint state~\citep{vtlaScan260915726}. In ManiFeel, separate policies learn from different combinations of vision, proprioception and touch~\citep{vtlaScan250518472}. These distinctions matter when interpreting a failure under occlusion. Poor performance with the camera blocked can indicate that a policy depends on visual guidance to reach the object. If the fingertips never arrive, the trial reveals little about the controller's ability to act on a contact signal.

A comparison at fixed policy weights and a comparison at fixed motion isolate different effects. Deshmukh et al.~\citep{vtlaScan261023438} zero contact observations at deployment and let the resulting actions change the motion of the balls. SoftVTBench~\citep{vtlaScan260818701} can instead hold the recorded trajectory fixed and recompute compliance under a different deformation threshold. DexGauge supports both experiments. In the grasping study, changing the definition of contact onset increased the number of motion violations from two to 20 on the same 20 recorded trials (\autoref{sec:contact_onset}). Every finger trajectory remained the same.

\begin{table*}[!htbp]
\centering
\ntcaption{How tactile studies vary observations and judge outcomes}{The rows describe reported experiments. ViTacBench is the task suite in ViTacLab. The blind ball rotation study tests a single skill.}
\label{tab:bench_touch}
\ntsetup{9.45}{11.7}{3.8}{1.50}
\begin{tabularx}{\linewidth}{@{\ntpad}>{\raggedright\arraybackslash}p{.179\linewidth}>{\raggedright\arraybackslash}p{.221\linewidth}>{\raggedright\arraybackslash}p{.277\linewidth}>{\raggedright\arraybackslash}X@{\ntpad}}
\toprule
\ntheadrow
\nthead{Study} & \nthead{Tasks and setting} & \nthead{Policy comparison} & \nthead{Outcome measured}\\
\midrule
ManiFeel~\citep{vtlaScan250518472} & Nine simulated tasks and three physical tasks & Policies trained with vision and joint state, with or without tactile images or force fields & Task success under different levels of visibility, including occlusion and dim lighting.\\
Bench2Dex~\citep{vtlaScan260915726} & 26 simulated bimanual settings across 12 robot configurations & Default policies use RGB and joint state. Demonstrations also include tactile maps. & Stable completion, stage progress, object drops and excessive object speed.\\
ViTacBench~\citep{vtlaScan261132476} & 15 simulated tasks, physical transfer tests on three gripper tasks & Visual access and tactile pretraining vary across experiments. & Success across grippers, dexterous hands and bimanual systems.\\
OpenViTac~\citep{vtlaScan261010384} & 11 simulated tasks with eight physical counterparts & Vision policies and tactile adaptations with different sensor representations & Task success and agreement in relative performance between simulation and hardware.\\
SoftVTBench~\citep{vtlaScan260818701} & 20 deformable tasks and 20 rigid counterparts in simulation & Policies trained with or without tactile input alongside vision & Task success and compliance with deformation limits. Stored physical states allow rescoring.\\
\midrule
Deshmukh et al.~\citep{vtlaScan261023438} & Blind rotation of two balls in simulation and on hardware & Masking at fixed weights, separate training with proprioception and open-loop replay & Rotations achieved and time until a ball drops.\\
\midrule
\textbf{DexGauge} & Seven simulated tasks with L20 and O6 hands & Matched runs with intact or masked fingertip readings, plus separate training without touch & Contact order, motion, force and deformation, with offline rescoring of the same trial.\\
\bottomrule
\end{tabularx}
\end{table*}

\clearpage

\section{Task Rules, Perturbations and Distribution Shifts}
\label{app:thresholds}

Unless otherwise specified, contact requires at least two pads to sustain $0.2$\,N each for $50$\,ms. The general limits are $35$\,N for hand--object force and $3$\,mm for rigid penetration, both sustained for $50$\,ms. Unsupported intervals may last up to $0.10$\,s. The evaluator detects lift at $8$\,mm of clearance and settling at speed thresholds of $0.01$\,m/s and $0.1$\,rad/s.

\begin{table*}[htbp]
  \centering
  \ntcaption{Task time limits, progress weights and scoring thresholds}{Numbers after each stage give its share of progress in percent. A hard violation sets $S=0$ and caps $J$ at 15. Arrows run from the full-credit to the zero-credit bound for each quality term.}
  \label{tab:appendix_rules}
  \ntsetup{8.5}{10.1}{3.1}{1.15}
  \begin{tabularx}{\linewidth}{@{\ntpad}>{\raggedright\arraybackslash}p{.061\linewidth}>{\raggedright\arraybackslash}p{.228\linewidth}>{\raggedright\arraybackslash}X>{\raggedright\arraybackslash}p{.249\linewidth}@{\ntpad}}
    \toprule
    \ntheadrow
    \nthead{Task} & \nthead{Stage weights (\%)} & \nthead{Key rules} & \nthead{Quality bounds} \\
    \midrule
    \textbf{S1}\newline 30\,s & Grasp~10, lift~10, load~5, arrest~35, hold~10, transport~15, place~15
    & Grip $\le 2F_{\min}$ before loading. After the load ($1.5$--$2.5\times mg$), increase grip by $\ge30\%$ in 1.5\,s. Limit slip to 20\,mm and hold for 2\,s.
    & Slip $5\to20$\,mm\newline Grip latency $0.1\to0.6$\,s\newline Grip ratio $2.5\to5.0$ \\
    \addlinespace[4pt]
    \textbf{S2}\newline 30\,s & Grasp 20, turn 60, place 20
    & Turn $+90^\circ\pm8^\circ$. Limit palm drift to 15\,mm and tilt from downward to $45^\circ$. Hold for 1.5\,s and settle for 2\,s.
    & Angle error $2^\circ\to8^\circ$\newline Palm drift $5\to15$\,mm\newline Contact losses $0\to3$ \\
    \addlinespace[4pt]
    \textbf{S3}\newline 35\,s & Grasp 15, align 35, insert 30, seat 20
    & Insert to $\ge95\%$ depth at $\le5^\circ$ tilt and hold for 1\,s. Limit jamming to 2\,s, fixture drift to 5\,mm and $5^\circ$, axial force to 30\,N and lateral force to 15\,N.
    & Search time $2\to15$\,s\newline Lateral peak $3\to15$\,N\newline Search path $10\to80$\,mm \\
    \midrule
    \textbf{S4}\newline 40\,s & Stabilize 15, turn 45, detach 25, hold 15
    & Limit jar drift to 20\,mm, tilt to $8^\circ$, pitch error to 3\,mm and torque to 2\,N\,m. Hold the detached lid for 1\,s.
    & Turn efficiency $0.9\to0.4$\newline Jar drift $5\to20$\,mm\newline Regrasps $2\to10$ \\
    \addlinespace[4pt]
    \textbf{S5}\newline 35\,s & Donor hold 15, overlap 25, receiver hold 35, place 25
    & Both hands must support the box for $\ge0.10$\,s. No table support or gap over 0.05\,s is allowed. Hold and settle for 2\,s each.
    & Overlap $0.5\to2$\,s\newline Object jump $5\to30$\,mm\newline Tug force $5\to20$\,N \\
    \midrule
    \textbf{S6}\newline 35\,s & Grasp 15, lift 20, align 20, nest 30, release 15
    & Lift A by $\ge100$\,mm and B by $\ge40$\,mm. Nest within 18\,mm horizontally. Keep airborne wall deformation at 0.4--12\,mm, residual deformation $\le4$\,mm and force $\le20$\,N.
    & Wall deflection $2\to12$\,mm\newline Nesting error $3\to18$\,mm\newline Right force $2\to20$\,N \\
    \addlinespace[4pt]
    \textbf{S7}\newline 35\,s & Reach 10, touch 15, grasp 15, lift clear 20, transport 15, release 10, settle 15
    & Limit finger motion to 0.06\,rad over 0.5\,s before contact (\autoref{app:contact_audit}). Keep compression at 0.4--12\,mm, residual deformation $\le3$\,mm and force $\le25$\,N. Clear the rim by 10\,mm.
    & Compression $3\to12$\,mm\newline Touch latency $0.15\to1.5$\,s\newline Right force $4\to25$\,N \\
    \bottomrule
  
\end{tabularx}
\end{table*}

\begin{table*}[htbp]
  \centering
  \ntcaption{Tactile and physical perturbations}{At 100\,Hz, we perturb tactile readings after digitization (\autoref{app:l20_spec}). Detection requires 0.50\,N per cell in S1--S5, or 0.50\,N per pad and 0.04\,N per cell in S6--S7. In the policy-rate probes (\autoref{tab:robustness_ood}), perturbations were applied once per ten-action chunk rather than at 100\,Hz, yielding effective delays of 333--700\,ms.}
  \label{tab:perturb_spec}
  \ntsetup{8.5}{10.1}{3.3}{1.17}
  \begin{tabularx}{\linewidth}{@{\ntpad}lrrr>{\raggedright\arraybackslash}X@{\ntpad}}
    \toprule
    \ntheadrow
    \nthead{Variable} & \nthead{Clean} & \nthead{Moderate (L1)} & \nthead{Severe (L2)} & \nthead{Intervention} \\
    \midrule
    \multicolumn{5}{l}{\ntpanel{A}{Tactile observations}} \\
    Noise SD (counts) & 01 & 02 & 04 & Add Gaussian noise with SD $\sqrt{\sigma^2-1}$ to reach target $\sigma$. \\
    Delay (ms) & 00 & 10 & 30 & Delay delivery by one or three frames. \\
    Packet loss & 00\% & 02\% & 10\% & Hold the last frame for at most three frames. \\
    Pad gain & 1.00 & 0.90--1.10 & 0.70--1.30 & Draw one uniform multiplier per pad. \\
    Pad bias (counts) & 00 & $\pm$01 & $\pm$03 & Apply balanced offsets and preserve zeros. \\
    Deadband (N) & Default & 0.75 & 1.00 & Retain cells with at least 10 or 13 counts. \\
    Sensor failure & None & 5\% of cells & One pad & Zero 36 cells across pads or all 72 on one pad. \\
    \midrule
    \multicolumn{5}{l}{\ntpanel{B}{Physical conditions}} \\
    Mass multiplier & 1.00 & 0.80 or 1.20 & 0.50 or 1.50 & Scale the nominal object mass. \\
    Friction multiplier & 1.00 & 0.85 or 1.15 & 0.70 or 1.30 & Scale static and dynamic friction. \\
    Ball diameter (mm) & 65 & 60 or 70 & 55 or 75 & Keep mass fixed in S7. \\
    Layout & No shift & $\pm10$\,mm & $\pm20$\,mm, $\pm3^\circ$ & Shift the fixture or bin and add yaw at L2. \\
    Joint angles & $0^\circ$ & $\pm2^\circ$ & $\pm5^\circ$ & Perturb the initial arm and hand positions. \\
    \bottomrule
  
\end{tabularx}
\end{table*}

\begin{table*}[htbp]
  \centering
  \ntcaption{Distribution shifts across the seven tasks}{The five weights apply to splits with at least 70\% scripted feasibility. The mixture combines the first four dimensions. The experiments in \autoref{sec:exp_fusion} use selected probes at the action-chunk rate and omit scene relighting.}
  \label{tab:ood_spec}
  \ntsetup{8.5}{10.1}{3.6}{1.15}
  \begin{tabularx}{\linewidth}{@{\ntpad}lr>{\raggedright\arraybackslash}X>{\raggedright\arraybackslash}p{.309\linewidth}@{\ntpad}}
    \toprule
    \ntheadrow
    \nthead{Dimension} & \nthead{Weight} & \nthead{S1--S6} & \nthead{S7} \\
    \midrule
    Appearance & 0.25 & Change can color or object finish. & Change ball visibility, lighting or camera angle. \\
    \addlinespace[3pt]
    Layout & 0.30 & Shift objects or targets by $\pm30$\,mm and rotate by $\pm15^\circ$ ($\pm45^\circ$ for S2). & Rotate the bin by $90^\circ$ or shift it 3--6\,cm along $x$. \\
    \addlinespace[3pt]
    Physics & 0.20 & Vary load or friction (S1--S3), lid preload or friction (S4), box mass or balance (S5) and wall stiffness (S6). & Halve the ball friction coefficient. \\
    \addlinespace[3pt]
    Sensing & 0.15 & Combine $0.70$--$0.75$ gain, 10--20\,ms delay and $\pm2$ counts of pad bias. & Disable the thumb pad, set gain to 0.70 and delay by 20\,ms. \\
    \addlinespace[3pt]
    Instruction & 0.10 & Select a can in S1 or swap cup roles in S6. S5 tests paraphrasing only. & Swap bins or select the ball by color. \\
    \bottomrule
  
\end{tabularx}
\end{table*}

\FloatBarrier
\section{L20 Sensor Geometry and Simulation Parameters}
\label{app:l20_spec}

The L20 has four actuators in the thumb and three in each other finger. Five distal joints follow the actuated joints. Each fingertip has a $12\times6$ array of sensing cells (\autoref{tab:l20_geometry}).

\paragraph{Spatial spread.} Within three cell pitches of contact along each axis, each cell receives a fraction of the force equal to its area times the Gaussian density at its center. The standard deviation is 0.8 pitches along each axis. We leave the weights unnormalized, so the pad can miss part of the load near its edge. In S6 and S7, we project contacts up to 14\,mm outside the pad onto the nearest edge with Gaussian attenuation (width 8\,mm). Depth limits are 9.5\,mm from the curved row surface and 10\,mm from the pad plane.

\paragraph{Gain and saturation.} At 12.75 counts/N, a cell reaches 255 counts at 20\,N before read noise (standard deviation of one count in active cells). A point load centered on an interior cell contributes at most 24.87\% of its force to that cell, so saturation requires about 80.4\,N. This nominal gain awaits direct force calibration on L20 hardware.

\paragraph{Detection thresholds.} In S1--S5, a point contact requires 2.01--2.97\,N to reach 0.50\,N per cell, depending on its location. Experimental peak normalization scales cell loads by 4.02, reducing this range to 0.50--0.74\,N. Reference trajectories and live L20 evaluations retain the original weights. S6 and S7 require 0.50\,N per pad and 0.04\,N per cell.

\paragraph{Friction.} For rigid objects in the open-bin suite, lowering the object coefficient below 0.50 can change sliding against a fixture while fingertip friction stays at 0.50. Deformable contacts use the geometric mean of the fingertip and object coefficients (\autoref{tab:vbd_params}).

\paragraph{Sensitivity to mesh and solver settings.} In S6 and S7, we estimate force from vertex penetration capped at 2.5\,mm (\autoref{tab:vbd_params}). Equal weighting of vertices regardless of area makes this estimate mesh-dependent. In one S6 replay, doubling solver iterations from 45 to 90 reduced static deformation relative to the design geometry from 2.41 to 0.34\,mm, below the 0.4\,mm in-flight threshold. Peak airborne deformation fell from 10.14 to 9.78\,mm relative to the design geometry, from 10.85 to 9.87\,mm relative to the settled mesh and from 11.71 to 9.58\,mm when aligning only the bottom 15\% of the cup.

\paragraph{Force limits.} The estimated peak fell from 30.48 to 20.34\,N, but the replay lacks the force history needed to assess violations. The S6 evaluator sums positive normal impulses between the right hand and cup A and divides by the step duration. A single sample above 20\,N violates the cup rule, whereas the general limit requires more than 35\,N for 50\,ms. The 15.36\,N reading comes from a separate reference trial.

\begin{table*}[htbp]
  \centering
  \ntcaption{LinkerHand L20 fingertip geometry}{Each pad has $12\times6$ cells and a 6\,mm depth tolerance. The open-bin suite pairs measured left pads with right pads from the design model. The covered-bin suite uses measured, tapered right pads.}
  \label{tab:l20_geometry}
  \ntsetup{8.5}{10.1}{3}{1.19}
  \begin{tabular*}{\linewidth}{@{\extracolsep{\fill}\ntpad}llrrrr@{\ntpad}}
    \toprule
    \ntheadrow
    \nthead{Pad source} & \nthead{Finger} & \nthead{Length (mm)} & \nthead{Width (mm)} & \nthead{Cell pitch (mm)} & \nthead{Row offset (mm)} \\
    \midrule
    Left, measured & Thumb & 13.85 & 09.70 & $1.154\times1.617$ & $[-8.99,0]$ \\
    & Index & 14.15 & 07.90 & $1.179\times1.317$ & $[-6.42,0]$ \\
    & Middle & 14.85 & 08.70 & $1.238\times1.450$ & $[-6.85,0]$ \\
    & Ring & 12.65 & 08.70 & $1.054\times1.450$ & $[-6.10,0]$ \\
    & Little & 15.50 & 09.00 & $1.292\times1.500$ & $[-6.55,0]$ \\
    \midrule
    Right, CAD & Thumb & 10.50 & 16.75 & $0.875\times2.792$ & $[-3.19,0]$ \\
    & Index--little & 11.50 & 11.50 & $0.958\times1.917$ & $[-2.85,0]$ \\
    \midrule
    Right, measured & Thumb & 13.80 & 08.40$\to$08.10 & Variable & $[-8.80,0]$ \\
    & Index--little & 14.20 & 06.20$\to$08.80 & Variable & $[-6.42,0]$ \\
    \bottomrule
  
\end{tabular*}
\end{table*}

\begin{table*}[htbp]
  \centering
  \ntcaption{Deformable object and contact settings}{The deformable objects are simulated at 200\,Hz with four substeps. Effective friction is $\sqrt{\mu_{\rm tip}\mu_{\rm object}}$ with $\mu_{\rm tip}=3$. Cup membrane and bending stiffness refer to the wall. The covered bin in S7 uses 90 hinged bristles and one convex hull per fingertip.}
  \label{tab:vbd_params}
  \ntsetup{8.5}{10.1}{3}{1.19}
  \begin{tabular*}{\linewidth}{@{\extracolsep{\fill}\ntpad}lrr@{\ntpad}}
    \toprule
    \ntheadrow
    \nthead{Parameter} & \nthead{S6 cup A} & \nthead{S7 ball} \\
    \midrule
    Solver iterations & 45 & 32 \\
    Mass (g) & 7.5\phantom{0}--9.0\phantom{0} & 53--61 \\
    Stiffness multiplier & 0.88--1.12 & 0.85--1.15 \\
    Object friction coefficient & 0.58--0.72 & 0.68--0.85 \\
    Membrane stiffness (N/m) & $9.0\times10^5$ & $2.4\times10^4$ \\
    Bending stiffness (N/rad) & $1.6\times10^3$ & $1.6\times10^3$ \\
    Contact stiffness (N/m) & $6.0\times10^6$ & $2.8\times10^5$ \\
    Force proxy gain (N/m) & 1,650 & 2,000 \\
    \midrule
    \multicolumn{3}{l}{\textbf{S7 covered bin}} \\
    \ntheadrow
    \nthead{Layers (top to bottom)} & \nthead{Hinge stiffness (N\,m/rad)} & \nthead{Damping (N\,m\,s/rad)} \\
    32, 28 and 30 bristles & 0.018 & 0.0022 \\
    \bottomrule
  
\end{tabular*}
\end{table*}

\FloatBarrier
\section{Policy Training, Evaluation and Compute Costs}
\label{app:runbook}

\subsection{Policy Inputs and Training Settings}
Each L20 policy receives 46 joint angles and three RGB views padded to preserve aspect ratio at $384\times384$ pixels. Tactile policies also receive 720 cell readings divided by 32. Executing ten actions per update at 28.57\,Hz (rigid) or 30\,Hz (deformable) gives replanning rates of 2.86 and 3\,Hz, respectively. We combine predictions with exponential weights ($k=0.25$) and apply a causal moving average ($\alpha=0.65$). Even when replanning at every step, we limit changes to 0.045\,rad for arms and thumbs and 0.080\,rad for other fingers.

ACT and SmolVLA used a learning rate of $10^{-4}$ with 500 warm-up steps, except for ACT's backbone ($2\times10^{-5}$). Diffusion Policy used mixed precision (\autoref{tab:baseline_protocol}).

\begin{table*}[htbp]
  \centering
  \ntcaption{Training and tactile fusion for the L20 baselines}{We used the 350 public L20 demonstrations, training seed 42 and ten actions per update. Training times refer to one RTX 5080.}
  \label{tab:baseline_protocol}
  \ntsetup{8.5}{10.1}{3}{1.18}
  \begin{tabular*}{\linewidth}{@{\extracolsep{\fill}\ntpad}lrrrrr@{\ntpad}}
    \toprule
    \ntheadrow
    \nthead{Policy} & \nthead{Parameters (M)} & \nthead{Chunk length} & \nthead{Batch size} & \nthead{Steps} & \nthead{GPU-hours} \\
    \midrule
    ACT & 051.8 & 50 & 24 & 45,000 & 4.5 \\
    Diffusion Policy & 078.2 & 48 & 32 & 25,000 & 0.3 \\
    SmolVLA & 450.0 & 50 & 16 & 30,000 & 9.0 \\
    \bottomrule
  
\end{tabular*}
  \par\vspace{4pt}
  \begin{tabularx}{\linewidth}{@{\ntpad}lrr>{\raggedright\arraybackslash}X@{\ntpad}}
    \toprule
    \ntheadrow
    \nthead{Tactile encoder} & \nthead{History} & \nthead{Features} & \nthead{How the policy uses touch} \\
    \midrule
    Concatenation & 8 frames & 032 & Concatenate the tactile projection with the state. The gated variant zeros it before contact. \\
    \addlinespace[2pt]
    Separate token & 4 frames & 032 & Sample at stride 10, append per-finger means and maxima and subtract the response to zero input. \\
    \addlinespace[2pt]
    SmolVLA deep fusion & 4 frames & 128 & Sample at stride 10 and use log counts, contact area and temporal changes to modulate 16 expert layers. \\
    \bottomrule
  
\end{tabularx}
\end{table*}

\paragraph{Second cloud evaluation (\autoref{tab:clean}B).}
All six policies used ten actions per update and training seed 42. We evaluated the tactile and vision variants, respectively, after 45,000 and 44,000 steps for ACT, 29,000 and 30,000 for SmolVLA and 25,000 each for Diffusion Policy. Each tactile policy used four samples ten frames apart. ACT and Diffusion Policy used separate tactile tokens, whereas SmolVLA integrated touch into its expert layers. Using one seed leaves variation across training runs unknown.

\paragraph{O6 policies (\autoref{tab:o6_cloud}).}
All six O6 policies used a nominal ten-action horizon. We could not verify matching training splits across tactile and vision variants, so their comparison cannot isolate reliance on touch at fixed weights.

\paragraph{Offline rescoring.}
The archived estimate on a 16-core CPU is 0.08\,s per episode (\autoref{tab:compute_footprint}).

\begin{table*}[htbp]
  \centering
  \ntcaption{Evaluation time and memory per policy}{One condition with ten seeds per task costs an estimated 4.38 GPU-hours using ray tracing for S6 and S7. We scale linearly with seeds and conditions.}
  \label{tab:compute_footprint}
  \ntsetup{8.5}{10.1}{3}{1.18}
  \begin{tabular*}{\linewidth}{@{\extracolsep{\fill}\ntpad}llrrr@{\ntpad}}
    \toprule
    \ntheadrow
    \nthead{Workload} & \nthead{Hardware} & \nthead{Time (s/trial)} & \nthead{Sim. (GB)} & \nthead{With policy (GB)} \\
    \midrule
    S1--S5, rigid & RTX 4090 & 028--046 & 09.4 & 10.6--17.9 \\
    S6--S7, ray tracing & RTX 4090/5080 & 450--950 & 11.6 & 12.8--20.1 \\
    S6--S7, fast rendering & RTX 5080 & 180--240 & 06.2 & 07.4--14.7 \\
    Offline rescoring & 16-core CPU & 0.08 & \multicolumn{2}{c@{\ntpad}}{No GPU required} \\
    \bottomrule
  
\end{tabular*}
  \par\vspace{4pt}
  \begin{tabular*}{\linewidth}{@{\extracolsep{\fill}\ntpad}lrr@{\ntpad}}
    \toprule
    \ntheadrow
    \nthead{Seven-task budget (GPU-hours)} & \nthead{10 seeds per task} & \nthead{50 seeds per task} \\
    \midrule
    Single condition & 04.38 & 21.90 \\
    Intact and masked touch & 08.76 & 43.80 \\
    Both conditions plus deadband and mixed shift & 17.52 & 87.60 \\
    All 22 conditions & 96.36 & 481.80 \\
    \bottomrule
  \end{tabular*}
\end{table*}

\FloatBarrier
\subsection{Training Tracks and Evaluation Budgets}
\label{app:budgets}
\paragraph{Training tracks.}
For each set of 350 demonstrations, separate tracks cover training from scratch and initialization with public visual or vision--language encoders. The open track permits external robot data or reinforcement learning. We could not independently verify external training histories. We report each set of submissions under its own evaluation rules.

\paragraph{Evaluation budget.} The academic quota allows three 35-trial evaluations per day. At ten seeds per task, paired intact and masked runs require 20 trials for one task or 140 across seven tasks. Adding the deadband and mixed shift conditions raises the total to 280. Assuming one charge per episode, these suite evaluations take at least two and three days, respectively.

\subsection{Statistical Tests and Sample Sizes}
\label{app:uncertainty}
\paragraph{Paired score intervals.}
For the open-bin suite, we computed percentile intervals from 10,000 bootstrap samples of matched differences~\citep{efron1979bootstrap}. Pooled estimates treat task--seed pairs as exchangeable without clustering repeated seeds. Resampling can change task weights, so these intervals are descriptive. Single-task intervals apply to the evaluated checkpoints, with uncertain coverage at $n=5$.

\paragraph{Sign-flip tests.} Assuming exchangeable signs, we tested the absolute mean difference by enumerating all sign combinations for $n\le14$ and sampling 20,000 otherwise. With five nonzero pairs the smallest two-sided $p$ is $2/2^5=0.0625$. For pooled ACT (\autoref{tab:main_baselines}), 16 of 30 differences were zero. Enumerating the remaining signs gave $p=0.0356$. We report Wilcoxon signed-rank tests separately~\citep{wilcoxon1945individual}.

\paragraph{Multiplicity.}
The pooled signed-rank comparison covers three model families. The exploratory S5 extension reused five seeds and added five without a documented prespecification. We applied the first step of the Holm procedure~\citep{holm1979simple} separately across seven tasks and three model families. Neither adjustment covers all probes jointly or accounts for the decision to enlarge the S5 sample.

\subsection{Cloud Evaluations and Local Grasping Protocol}
\paragraph{Policy and evaluator changes (\autoref{tab:current_cloud}).}
O6 policies switched from padding to direct resizing, while L20 retained padding. The first two covered-bin evaluations covered 26 distinct submissions (14 L20 and 12 O6) and 910 trials. Revised rules applied to 12 new submissions and 420 trials, including six updated O6 policies (\autoref{tab:revised_cloud}). Five further O6 controllers added 175 trials (\autoref{tab:o6_agents}), bringing the cumulative total to 43 submissions and 1,505 trials. The 17 entries in the revised snapshot account for 595 of these trials. Some policies recur across submissions, so we report results by evaluator.

\paragraph{Local O6 search intervention (\autoref{sec:paired_o6}).}
From step 90, we tracked the seven right-arm angles over 30-step windows. Search began when the endpoint displacement norm fell below $0.035$\,rad and the maximum distance from the window mean fell below $0.030$\,rad. After 35 alignment steps, the palm swept from $y=0.470$ toward $0.382$\,m. In every held-out gate-plus-search trial, the gate opened on the first lane ($x=0.505$\,m) after two right-hand readings of at least one count, 35\,ms apart. The evaluator required both force above $0.2$\,N and at least one count for 40\,ms (nine samples at 200\,Hz).

\subsection{Tactile Masking and Contact Timing}
\label{app:contact_audit}
In local L20 masking trials we zeroed both hands' tactile inputs without independently recording what the policy received. The evaluator retained the latest unmasked maximum across right-hand cells. Every 5\,ms it estimated force by dividing the summed positive normal impulses between the right hand and target by the sampling interval.

In the successful masked ACT trial with the open bin (seed 20261, $J=94.798$), observations arrived 35\,ms apart. From 2.200 to 2.240\,s, the maximum stayed at two counts and force ranged from 0.654 to 0.873\,N. After nine consecutive samples meeting both criteria inside the bin, the evaluator confirmed touch at 2.240\,s and dated onset to 2.200\,s.

The L20 motion window ended at that onset. The local O6 evaluator used the earlier of that onset and the start of an equally long interval of sustained force alone. Both required confirmed touch and at least two command samples. A right-finger target change exceeding 0.06\,rad in either direction from its value at the start of the 0.5\,s window violated the rule.

\begin{natureinline}{Gate release and contact timing in two O6 trials}{The 0.5\,s window ends at the earlier of force and touch onset. Maximum change measures the largest departure of a right-finger target from its initial value in the window.}
\ntsetup{8.9}{10.5}{3.5}{1.25}
\begin{tabular*}{\linewidth}{@{\extracolsep{\fill}\ntpad}lrrrrr@{\ntpad}}
\toprule
\ntheadrow
\nthead{O6 seed} & \nthead{Gate (s)} & \nthead{Force onset (s)} & \nthead{Touch onset (s)} & \nthead{Window (s)} & \nthead{Max.\ change (rad)}\\
\midrule
20304 & 8.610 & 9.800 & 9.830 & $[9.300,9.800]$ & 0.1406\\
20313 & 7.245 & 9.185 & 9.200 & $[8.685,9.185]$ & 0.2857\\
\bottomrule
\end{tabular*}
\end{natureinline}

\subsection{Local Slip Recovery Protocol}
\label{app:s1_ppo}
\paragraph{Trajectory and policy.}
We held out four of 33 heavy-can demonstrations for validation and averaged the other 29, extending shorter trajectories with their final command. We disabled the learned imitation correction and capped nominal finger targets at their step-185 values through step 539. Every 35\,ms a recurrent actor added bounded, exponentially smoothed corrections to seven arm and six hand targets. Inputs comprised two successive sets of joint positions, finite differences, command history, nominal commands, time and optional fingertip features. Trials ended after at most 741 commands. We could not verify equivalence between local and cloud scoring.

\paragraph{Training and alignment.}
Controllers B, D and E2 each trained for 300 iterations (2,457,600 steps) with a critic observing simulator state. Training approximated touch from contact forces and locations. We selected iterations 175, 229 and 259, respectively, prioritizing full placement coverage, then recent pass rate and return. For E2, we added Gaussian noise to simulated can and pad offsets before correcting the trajectory. At evaluation, E0--E2 located the lid and pad by color in fixed image regions and projected them onto calibrated planes. The actor received the corrected trajectory without images or object coordinates.

\paragraph{Paired analysis.}
Each seed supplied one outcome per controller (\autoref{tab:s1_ppo}). For each of 21 pairs we used exact two-sided McNemar tests for passes and sign-flip tests for mean score differences, assuming exchangeability within pairs. We applied Holm correction across all pairs separately for each endpoint. E2 gained eight passes over E1 with no losses (unadjusted $p=0.0078$, adjusted $p=0.148$). These exploratory tests capture variation across evaluation seeds for fixed policies. Training variability remains unknown. On seed 30111, E2 violated force and penetration limits before loading. We counted the failure ($J=3.00$) and excluded the undefined grip ratio.

\paragraph{Matched progress in slip recovery.}
For the 20 pairs of controllers C and D, nine reached all seven stages in both conditions, six only with masking, four only with intact touch and one in neither. Among the nine pairs that reached all stages in both runs, the median initial grip ratios were 3.82 with masking and 1.22 with touch. The four intact passes in this subset occurred on seeds 30104, 30105, 30107 and 30113.

\section{Scoring Details and Checks on Physical Events}
\label{app:scoring_checks}

\subsection{Trial eligibility and sensor thresholds}
\paragraph{Including and ranking trials.}

Invalid actions and timeouts count as policy failures. A trial aborted because of a policy failure earns zero points. We repeat verified platform failures from the same initial state and exclude trials with insufficient physical evidence from rankings.
For example, a trial with $P=0.8$ and one violation category scores 12 points, above a clean trial with $P=0.2$ scoring 6. We therefore report completion, progress and violations alongside the score. The leaderboard ranks trials first by completion, then by whether they were free of violations and finally by score.

\paragraph{Sampling and rescoring.} We record physical states at $200\,\text{Hz}$ during evaluation (\autoref{fig:evaluation_pipeline}b). This captures every step for deformable objects and one in ten steps for rigid objects. A force spike shorter than $5\,\text{ms}$ can fall between samples. Keeping the maximum in each interval can instead obscure brief losses of contact. Either choice can change whether a handover exceeds the $50\,\text{ms}$ limit on unsupported motion. We compare the recorded and full simulation rates in \autoref{sec:exp_fusion}.

\paragraph{Task rules.} In S3, the evaluator checks for a complete camera blackout once the hand grasps the peg. In S4, extreme lid tilt counts as a failed attempt. In S6 and S7, deformation below $0.4\,\text{mm}$ violates the rules even if the hand lifts the object. \autoref{tab:appendix_rules} gives the limits and quality criteria for each task.

\subsection{Demonstration selection and coverage}
\label{sec:exp_signatures}

The reference controller observed the physical state directly, searched in a spiral during the S3 blackout and swept with an open hand until contact in S7. For each task we retained 50 trials that passed smoothness, clearance and task checks without violations (\autoref{tab:l20_demos}).

\begin{table*}[!htbp]
\centering
\ntcaption{Selection and performance of scripted L20 demonstrations with the open bin}{Seed span gives the size of the candidate pool. Peak ADC is the largest single-cell reading across the 50 retained episodes per task.}
\label{tab:l20_demos}
\ntsetup{9.0}{10.7}{3}{1.24}
\begin{tabular*}{\linewidth}{@{\extracolsep{\fill}\ntpad}lrrrr@{\ntpad}}
\toprule
\ntheadrow
\nthead{Task} & \nthead{Seed span} & \nthead{Score $J$} & \nthead{Duration (s)} & \nthead{Peak ADC}\\
\midrule
S1\enspace Slip recovery & 0480 & $100.00\pm0.00$ & $21.35\pm0.53$ & 21\\
S2\enspace Reorientation & 8225 & $094.37\pm1.54$ & $20.82\pm1.26$ & 31\\
S3\enspace Blind insertion & 0150 & $099.86\pm0.40$ & $32.31\pm0.98$ & 46\\
S4\enspace Unscrewing & 0416 & $097.11\pm0.37$ & $38.43\pm0.29$ & 52\\
S5\enspace Handover & 0180 & $094.29\pm0.02$ & $32.49\pm0.26$ & 23\\
S6\enspace Cup stacking & 0230 & $094.64\pm0.11$ & $14.79\pm0.00$ & 19\\
S7\enspace Ball grasp & 0600 & $096.32\pm0.94$ & $15.54\pm0.35$ & 20\\
\bottomrule
\end{tabular*}
\end{table*}

\paragraph{Coverage of initial conditions.}
Selection was strongest in S2, where we retained only $0.61\%$ of candidate trials. Initial yaw spanned $48.9\%$ of the sampled range and $35.8\%$ of the nominal range (one-sample Kolmogorov--Smirnov $p=8.3\times10^{-12}$). Without trial-level angles, aggregate scores cannot distinguish extrapolation from feedback errors. Load ratios in S1 also differed from the nominal distribution ($p=3.3\times10^{-4}$). In S3, S4, S6 and S7, retained values spanned $90.2$--$100.0\%$ of marginal ranges (all $p\ge0.149$).

\paragraph{Teleoperation.}
In a separate study, operators saw camera views and fingertip readings but felt no force feedback. The 445 recordings from the five rigid tasks and calibration informed grasp priors for reinforcement learning. We excluded them from the public demonstrations.

\subsection{Measurements on scripted trajectories}
\subsubsection{Contact timing and load transfer}
Before loading, the S1 controller held the can at $1.66 F_{\min}$, below the $2.0 F_{\min}$ limit. It tightened to $16.55\,\text{N}$ in $8.0\,\text{ms}$, faster than the $10\,\text{ms}$ minimum interval between policy updates. Maximum displacement was $4.18\,\text{mm}$ against a $20\,\text{mm}$ limit (\autoref{fig:physical_signatures}a). The S2 controller achieved a $4.34^\circ$ yaw error. In S3, probing resolved a $2.92\,\text{mm}$ offset with peak lateral and axial forces of $1.90$ and $2.76\,\text{N}$ (\autoref{fig:physical_signatures}b).

Across 50 S4 trials, the jar drifted $4.40\,\text{mm}$ and tilted $1.51^\circ$ on average. The controller averaged $8.94$ strokes with $95.7\%$ turn efficiency and a mean peak torque of $0.16\,\text{N}\cdot\text{m}$ (\autoref{fig:physical_signatures}c). In S5, the hands shared the load for $3.13\,\text{s}$ on average, with a mean object jump of $0.20\,\text{mm}$.

\subsubsection{Deformation During Grasping}
For S6, we rigidly aligned the original and deformed cups and measured the largest residual displacement in each region. Peak airborne wall deformation averaged $11.09\pm0.51\,\text{mm}$ (range $10.26$--$11.91\,\text{mm}$), close to the $12\,\text{mm}$ limit. Rim and base deformation averaged $5.84\pm0.16$ and $3.81\pm0.64\,\text{mm}$, respectively. The right-hand grip averaged $17.09\pm0.61\,\text{N}$, while the left hand registered a constant $12.60\,\text{N}$. Peak readings averaged 16.2 counts for the rigid outer cup and 8.1 for the flexible inner cup (\autoref{fig:task_gallery}).

In the example in \autoref{fig:physical_signatures}e, settling alone accounted for about $1.8\,\text{mm}$ of displacement. Residual deformation after nesting was $2.25\,\text{mm}$ in this trial and $2.63\pm0.40\,\text{mm}$ across trials.

In S7, peak readings averaged 11.9 counts. In the example in \autoref{fig:physical_signatures}f, an open-hand nudge preceded the first fingertip signal at $3.525\,\text{s}$. Compression peaked at $5.34$\,mm at $3.56$\,s, when force was $3.30$\,N. Force peaked later at $3.98$\,N at $6.21$\,s, when compression was $1.95$\,mm. Residual deformation was $0.17\,\text{mm}$.

\subsubsection{Tests with Injected Violations}
All seven violations introduced into recorded trajectories prevented completion. The evaluator rejected cup-wall displacements of $0.1$ and $15\,\text{mm}$, premature finger closure of $0.25\,\text{rad}$, ball compression of $15\,\text{mm}$, excessive grip before loading, an upturned palm and unsupported transfer exceeding $0.05\,\text{s}$. In a separate test, visible pixels during blind insertion invalidated the trial and yielded zero points.

\subsection{L20 sensor calibration}

\paragraph{L20 pad geometry.}
Accounting for curvature increased the number of left-hand cells meeting the geometric criterion from 312 to 354 of 360. Maximum distance error fell from $14.64$ to $2.58\,\text{mm}$. Residuals were at most $0.7\,\text{mm}$ across ten simulated presses at $10\,\text{N}$. Right-hand pad widths ranged from $6.2$ to $8.8\,\text{mm}$ along the finger. The original demonstrations used nominal right-hand geometry (\autoref{tab:l20_geometry}).

\paragraph{Force calibration.}
Correcting for force spread reduced the predicted point-contact threshold to $0.50$--$0.74\,\text{N}$ (\autoref{app:l20_spec}). At $2.0$--$2.5\,\text{N}$, the correction predicted 25.5--31.9 counts for centered contact. Physical pinches gave 94--122 counts at similar loads, but the load distribution and whether the peak represented a cell or a pad remain unknown. We therefore excluded this unvalidated correction from policy evaluation.

\FloatBarrier
\section{Additional L20 Experiments}
\label{sec:exp_fusion}

\subsection{Training and masking comparisons on the open-bin suite}

Cloud and local S7 scores differed despite identical rendering and sampling settings (five trials each). SmolVLA-Touch scored $6.00$ and $32.64$, ACT-Vision $60.07$ and $42.70$, and ACT-Touch $27.23$ and $47.18$, respectively. Initial states and images could vary, and cloud pairing was unverified. Pooled across tasks, 95\% Wilson intervals for cloud pass rates were $3.0$--$22.4\%$ for ACT-Vision, $1.6$--$18.6\%$ for ACT-Touch and $0.0$--$9.9\%$ for each other policy.

With five pairs per task, S5 accounted for the entire mean ACT difference across S1--S6 ($+2.29$, $n=30$). Pooling all 30 pairs, $500{,}000$ bootstrap resamples gave a 95\% interval of $[0.40,4.54]$ (earlier $10{,}000$-resample runs gave $[0.45,4.55]$ in \autoref{fig:tri_robustness}a and $[0.39,4.60]$ in the archived summary due to random-seed variance; stratifying by task gave $[1.31,3.26]$). The pooled signed-rank test gave $p=0.0353$ before adjustment and $p=0.106$ across three families. Enumerating all $2^{14}=16{,}384$ sign flips of the 14 nonzero pairs gave exact $p=0.0356$ (earlier $20{,}000$-draw Monte Carlo gave $0.0378$).

Across all seven tasks, completion differences were small (TRI in percentage points, paired 95\% Newcombe intervals). The estimated differences were $-2.9$ for both ACT and SmolVLA ($[-14.7,+7.8]$ and $[-15.2,+8.2]$, respectively) and zero for Diffusion Policy ($[-9.9,+9.9]$, all McNemar $p=1.00$). For Diffusion Policy on S7, masking lowered the violation-free fraction from $100\%$ to $40\%$ at unchanged mean progress ($0.190$), giving $\mathrm{TRI}_J=+2.25$.

\subsubsection{Tactile Fusion and Validation Loss}
\begin{figure*}[!tb]
  \centering
  \includegraphics[width=\linewidth]{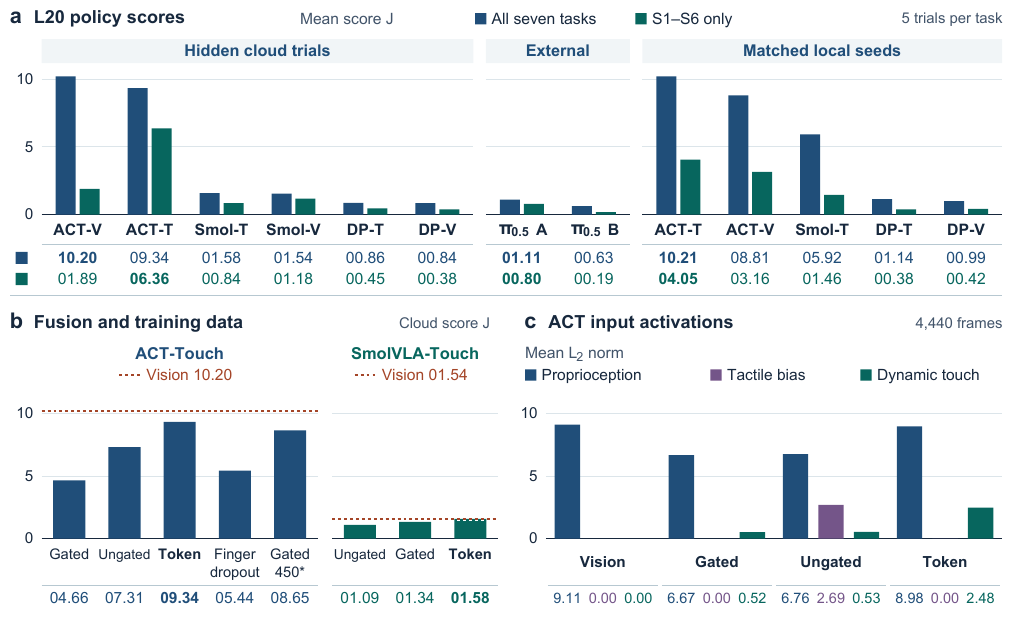}
  \caption{\textbf{Policy scores and input activations on the L20 open-bin suite.} \textbf{a}, ACT-Touch led locally with and without S7 ($10.21$ versus $8.81$ overall, $4.05$ versus $3.16$ on S1--S6). DP and the VLAs scored below 6 with at most one pass in 35. Local Smol-V scores were unavailable. \textbf{b}, Cloud scores rose from $4.66$ to $7.31$ to $9.34$ across ACT fusion variants and from $1.09$ to $1.34$ to $1.58$ for SmolVLA. T and V denote training with and without touch. Smol denotes SmolVLA, DP denotes Diffusion Policy and Token denotes a separate tactile token. Dotted lines mark touch-free controls. The $450^*$ run adds 100 internal demonstrations. \textbf{c}, Mean activation norms on $4{,}440$ frames distinguish proprioception, zero-contact bias and the response to contact.}
  \label{fig:baseline_ablation}
\end{figure*}

Among tactile ACT variants trained on the same split, gated concatenation gave the lowest validation loss ($0.0168$), slightly below ACT-Vision ($0.0171$). Yet its S7 score fell from the vision baseline's $60.07$ to $7.20$ (\autoref{tab:tactile_ablation}). A separate tactile token gave the highest seven-task mean among tactile variants ($9.34$ versus $4.66$ for gating). We compared input activations to examine these differences (\autoref{tab:baseline_protocol}, \autoref{fig:baseline_ablation}c).

\begin{table*}[!tb]
\centering
\ntcaption{Tactile fusion and L20 performance with the open bin}{A and B use the same 350 demonstrations and five cloud trials per task. Bold marks the lowest L1 and highest mean score. C gives 95\% bootstrap intervals. All three trials at 30\,Hz scored 3.00. In A, gated concatenation (\texttt{bdea37cd}) and finger/token dropout (\texttt{31672992}) are distinct cloud submissions (differing in image digest, latency and S1--S4/S6) whose archived task-level aggregates coincide on S5 and S7; per-episode logs were not retained.}
\label{tab:tactile_ablation}
\ntsetup{8.9}{10.5}{2.4}{1.17}
\begin{tabular*}{\linewidth}{@{\extracolsep{\fill}\ntpad}lrrrrrrr@{\ntpad}}
\toprule
\ntheadrow
\nthead{Tactile input} & \nthead{L1} & \nthead{S5} & \nthead{S7} & \nthead{S1--S6} & \nthead{Mean $J$} & \nthead{S7 passes} & \nthead{Violations}\\
\midrule
\multicolumn{8}{@{\ntpad}l@{\ntpad}}{\ntpanel{A}{ACT}}\\
No touch & 0.0171 & 04.65 & 60.07 & 01.89 & \scorebest{10.20} & 3/5 & 27/35\\
Gated concatenation & \scorebest{0.0168} & 16.35 & 07.20 & 04.24 & 04.66 & 0/5 & 24/35\\
Concatenation & 0.0169 & 11.25 & 31.03 & 03.35 & 07.31 & 1/5 & 27/35\\
Separate token & 0.0169 & 25.31 & 27.23 & 06.36 & 09.34 & 1/5 & 25/35\\
Finger and token dropout & 0.0177 & 16.35 & 07.20 & 05.15 & 05.44 & 0/5 & 22/35\\
\midrule
\multicolumn{8}{@{\ntpad}l@{\ntpad}}{\ntpanel{B}{SmolVLA}}\\
No touch & 0.0093 & 00.00 & 03.75 & 01.18 & 01.54 & 0/5 & 27/35\\
Concatenation & 0.0109 & 00.00 & 03.60 & 00.68 & 01.09 & 0/5 & 24/35\\
Gated concatenation & 0.0102 & 00.00 & 03.75 & 00.94 & 01.34 & 0/5 & 23/35\\
Separate token & \scorebest{0.0089} & 00.60 & 06.00 & 00.84 & \scorebest{01.58} & 0/5 & 27/35\\
\bottomrule
\end{tabular*}
\par\vspace{4pt}
\begin{tabular*}{\linewidth}{@{\extracolsep{\fill}\ntpad}lrrcr@{\ntpad}}
\multicolumn{5}{@{\ntpad}l@{\ntpad}}{\ntpanel{C}{Local ACT policies trained only on ball grasping (S7)}}\\
\ntheadrow
\nthead{Tactile input} & \nthead{L1} & \nthead{S7 score} & \nthead{95\% interval} & \nthead{Passes}\\
\midrule
No touch & 0.0208 & \scorebest{78.90} & [45.3, 96.1] & 4/5\\
Concatenation & 0.0194 & 24.98 & [04.8, 59.9] & 1/5\\
Concatenation at 30\,Hz & 0.0194 & 03.00 & [03.0, 03.0] & 0/3\\
Gated concatenation & 0.0202 & 03.00 & [03.0, 03.0] & 0/5\\
Separate token, intact & \scorebest{0.0147} & 27.05 & [08.4, 61.7] & 1/5\\
Separate token, masked & \scorebest{0.0147} & 27.89 & [09.3, 62.4] & 1/5\\
\bottomrule
\end{tabular*}
\end{table*}

Concatenation expanded ACT's input from 53 to 85 dimensions. The root-mean-square weight per proprioceptive input fell from $1.82$ to $1.46$, close to the factor $\sqrt{53/85}$ expected from initialization. We measured activations on $4{,}440$ held-out frames across seven tasks, $1{,}470$ before and $2{,}970$ during contact.

\emph{Zero-input bias.} With ungated concatenation, zero tactile readings still contributed $28.5\%$ of ACT's state token norm before contact. The projected bias ($2.69$) was $5.1$ times the response to contact ($0.53$). In S7, $74.7\%$ of frames lacked contact.

\emph{Gated concatenation.} Suppressing the tactile signal before contact removed the bias. Contact changed activations by $0.52$ in ACT and $0.72$ in SmolVLA. Relative to the vision controls, pre-contact proprioceptive activation fell from $9.11$ to $6.67$ in ACT and $17.63$ to $13.85$ in SmolVLA. Reducing the eight-frame sampling rate from $30$ to $3\,\text{Hz}$ extended the history from $0.27$ to $2.67\,\text{s}$.

\emph{Separate tactile token.} Encoding touch separately and subtracting the response to zero input preserved $98.6\%$ of ACT's and $99.9\%$ of SmolVLA's proprioceptive activation relative to vision controls. ACT's residual bias was $1.4\times10^{-7}$ and its contact response was $4.7$ times the gated value ($2.48$ versus $0.52$). Tactile histories also differed across models. With one training seed per model, we cannot isolate the contribution of each change.

\subsubsection{Control Rate and Training Data}
\paragraph{Replanning rate.}
Increasing the replanning rate from $2.86$ to $28.6\,\text{Hz}$ at fixed motion limits raised ACT-Touch's S1 mean from $0.45$ to $2.10$ but lowered its S5 mean from $15.75$ to $7.35$. One trial accounted for the entire S1 score at the higher rate ($P=0.70$, $J=10.50$). Trials with violations fell from five to one in S1 and from eight to three across both tasks.

\paragraph{Demonstration mixture.}
Outside the public ranking, we trained gated ACT with 50 additional demonstrations each for S6 and S7 (450 total). S6 rose from $2.25$ to $4.80$ and S7 from $7.20$ to $43.34$ (two passes in five). The overall mean rose from $4.66$ to $8.65$ despite a decline from $4.24$ to $2.86$ on S1--S6. Trials with violations rose from 24 to 27 of 35.

\paragraph{Single-task grasping.}
After training on 45 S7 episodes (\autoref{tab:tactile_ablation}C), ACT with a tactile token completed one of five grasps in each condition without violations (paired difference $-0.83$, exact two-sided sign-flip $p=1.00$). With intact touch, it scored $51.85$ points below ACT-Vision (95\% interval $[-87.1,+16.3]$, $p=0.1875$). All four failures reached contact at $3.04$--$3.92\,\text{s}$, but grip force reached only $1.90$--$2.88\,\text{N}$ versus $7.68\,\text{N}$ on the successful trial. Masking yielded a similar pattern. These failures implicate closure but cannot isolate model capacity.

\subsection{Sensor perturbations, instructions and rendering}

The sensor protocol specifies two perturbation levels at $100\,\text{Hz}$ (\autoref{tab:perturb_spec}). In the policy tests we applied the perturbation once per ten actions. A delay of one or two sequences therefore lasted 350 or 700\,ms on S5 and 333 or 667\,ms on S7. We compared scores on matched initial states wherever possible. The mixed shift combined exposure, object pose, mass or friction, and sensor perturbations. Only shifts with at least $70\%$ reference success entered the aggregate. We tested wording separately (\autoref{tab:ood_spec}).

\begin{table*}[!tbp]
\centering
\ntcaption{L20 score changes under sensor perturbations and distribution shifts}{Changes are relative to intact scores (five seeds for S1 and S5, three for S7). L1 and L2 denote moderate and severe perturbations.}
\label{tab:robustness_ood}
\ntsetup{8.9}{10.5}{2.1}{1.19}
\begin{tabular*}{\linewidth}{@{\extracolsep{\fill}\ntpad}l*{8}{r}@{\ntpad}}
\toprule
\multicolumn{9}{@{\ntpad}l@{\ntpad}}{\ntpanel{A}{Changes in mean score under tactile perturbations}}\\
& \multicolumn{2}{c}{\nthead{ACT (S5)}} & \multicolumn{2}{c}{\nthead{ACT (S7)}} & \multicolumn{2}{c}{\nthead{SmolVLA (S7)}} & \multicolumn{2}{c}{\nthead{Diffusion Policy (S7)}}\\
\cmidrule(lr){2-3}\cmidrule(lr){4-5}\cmidrule(lr){6-7}\cmidrule(lr){8-9}
\ntheadrow
\nthead{Perturbation} & \nthead{L1} & \nthead{L2} & \nthead{L1} & \nthead{L2} & \nthead{L1} & \nthead{L2} & \nthead{L1} & \nthead{L2}\\
\midrule
Noise & +01.4 & 00.0 & −60.1 & −56.6 & −03.9 & −30.1 & −04.3 & −04.3\\
Delay & +00.8 & +06.8 & −56.6 & −56.9 & −05.3 & −03.0 & −04.0 & −04.3\\
Dropout & 00.0 & 00.0 & −28.7 & −25.5 & −26.9 & +24.1 & −04.3 & −03.3\\
Gain & +00.6 & −02.3 & −58.8 & −29.2 & −27.1 & −31.4 & −04.5 & −03.3\\
Bias & −02.3 & −02.3 & −58.1 & −27.5 & −30.6 & −30.6 & −04.0 & −04.0\\
Deadband & −08.8 & −14.0 & −28.9 & −54.6 & −03.5 & −29.4 & −04.5 & −01.0\\
Sensor failure & +14.5 & −05.7 & −56.6 & −59.6 & +23.9 & −30.6 & −02.8 & −04.3\\
\bottomrule
\end{tabular*}
\par\vspace{4pt}
\begin{tabular*}{\linewidth}{@{\extracolsep{\fill}\ntpad}l*{8}{r}@{\ntpad}}
\multicolumn{9}{@{\ntpad}l@{\ntpad}}{\ntpanel{B}{Intact performance and changes under distribution shifts}}\\
& \multicolumn{2}{c}{\nthead{Intact}} & \multicolumn{6}{c}{\nthead{Change in mean score}}\\
\cmidrule(lr){2-3}\cmidrule(lr){4-9}
\ntheadrow
\nthead{Policy and task} & \nthead{Score} & \nthead{Passes} & \nthead{Exposure} & \nthead{Layout} & \nthead{Physics} & \nthead{Sensors} & \nthead{Wording} & \nthead{Mixture}\\
\midrule
ACT (S5) & 15.75 & 0/5 & −09.5 & −06.5 & −02.6 & +04.5 & 00.0 & −12.8\\
\midrule
ACT (S7) & 67.13 & 2/3 & −53.1 & −63.0 & −29.1 & −30.6 & −56.6 & −63.9\\
SmolVLA (S7) & 44.40 & 1/3 & −30.1 & −40.1 & −30.6 & −26.9 & −40.4 & −41.5\\
Diffusion Policy (S7) & 07.50 & 0/3 & −04.5 & −04.6 & −02.0 & −04.3 & −04.3 & −04.0\\
\midrule
\end{tabular*}
\par\noindent\hbox to \linewidth{\ntpad\nthead{Wording only (intact score, passes, change)}\hfil ACT (S1) \enspace 00.45, 0/5, +00.30\hfil SmolVLA (S5) \enspace 03.08, 0/5, −03.08\ntpad}
\par\vspace{3pt}\hrule height \heavyrulewidth\relax
\end{table*}

\paragraph{Handover under sensor changes.}
ACT-Touch scored $15.75$ with intact sensors, $1.80$ at a $1.0\,\text{N}$ deadband and $2.93$ under the mixed shift (\autoref{tab:robustness_ood}, \autoref{fig:tri_robustness}). Both interventions reduced scores on all five seeds (exact sign-flip $p=0.0625$ each, respective 95\% bootstrap intervals for change $[-18.7,-9.2]$ and $[-15.7,-10.1]$). The deadband retained readings of at least 13 counts, requiring an estimated $4.02$--$5.94\,\text{N}$ for an isolated contact. Full masking scored $2.025$, but without counts of active cells we cannot establish equivalent inputs.

\paragraph{Sensitivity to wording.}
Paraphrasing the handover instruction left ACT's task indicator and score unchanged. SmolVLA-Touch fell from $3.08$ to zero. In S1, SmolVLA scored zero for either target can, so we cannot distinguish errors in selection from execution failures. We did not test swapped cup roles, alternative bins or selection by ball color (\autoref{tab:ood_spec}).

\subsubsection{Rendering Variability and Offline Rescoring}
Replaying 120 S7 actions reproduced positions and contact forces exactly, yet rendering a static scene again changed $15.5$--$18.1\%$ of pixels. ACT's first action varied by $0.0027$--$0.0136\,\text{rad}$ before contact. Across three unperturbed ACT-Touch evaluations of the same five initial states, mean S7 scores ranged from $9.08$ to $47.18$ ($2/15$ passes). On the three states used for perturbation tests, repeats scored $7.13$--$67.13$. Retention under layout and mixed shifts ($6.1\%$ and $4.8\%$) fell below the lowest unperturbed value ($10.6\%$, \autoref{fig:tri_robustness}). Three repeats cannot establish a reliable lower bound, so we restrict robustness conclusions to handover.

\paragraph{Effect of sampling rate on scoring.}
We rescored 11 trials with violations on S2--S5 at $2000$ and $200\,\text{Hz}$. Completion and progress agreed in all 11 trials. Scores and violations agreed in ten, including all five handovers (mean $|\Delta J|=0.14$ across all trials). In one reorientation trial, the lower rate missed a $50\,\text{ms}$ penetration violation and raised the score from $1.50$ to $3.00$.

\subsection{The covered bin and the sensitivity of rankings}

The covered bin has a $180\,\mathrm{mm}$ collar with 90 spring-loaded bristles (\autoref{tab:vbd_params}). We measured visibility and deformation on 50 successful scripted trials, separately from the policies in \autoref{tab:covered_bin}.

The demonstrations averaged $J=95.00\pm0.45$ (range $94.14$--$96.19$) with no violations or pre-contact finger motion. Peak and residual deformation averaged $9.54$ and $0.15\,\text{mm}$. Five marginal Kolmogorov--Smirnov tests against the nominal distributions gave $p\ge0.069$ after rounding.

We paired intact and masked trials on five initial states per tactile policy, with separately trained vision controls (\autoref{tab:covered_bin}). From the open to the covered bin, local $\text{TRI}_J$ rose from $-14.60$ to $+1.20$ for ACT and from $-11.70$ to $+3.30$ for SmolVLA (variant A). Diffusion Policy remained positive ($+2.25$ to $+0.30$), with one nonzero pair and identical mean progress ($0.10$) in the covered bin.

The tactile variants also differed in when they closed their fingers. SmolVLA C, trained with $55\%$ contact oversampling, closed its fingers before contact in all five intact trials. With uniform sampling and adaptive normalization, SmolVLA D passed twice locally with touch but had no cloud passes on S7. With five trials per setting we cannot attribute the difference to sampling alone.

\begin{figure*}[!htb]
\centering
\includegraphics[width=\linewidth]{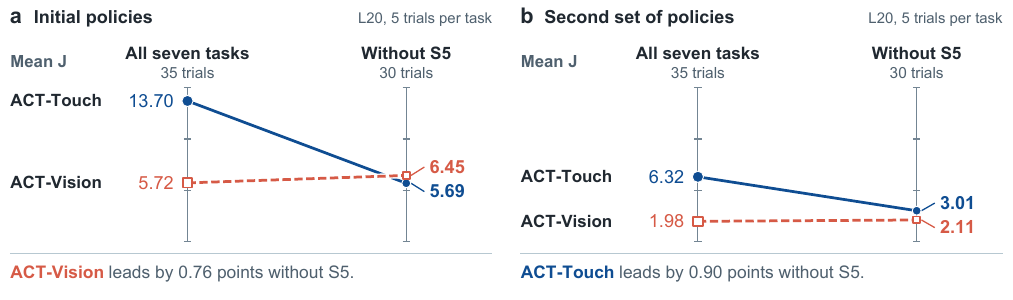}
\caption{\textbf{Effect of handover on the ACT ranking.} Each line follows one independently trained policy as we recompute its mean without handover (S5). Both sets use the L20 hand, the covered bin and five cloud trials per task. \textbf{a}, ACT-Vision overtakes ACT-Touch when S5 is omitted. \textbf{b}, With a second pair of policies the gap narrows, and ACT-Touch remains ahead. \autoref{tab:leaveone} reports all seven omissions.}
\label{fig:rank_intro}
\end{figure*}

Only the omission of handover reversed the first ACT ranking. The second pair retained its ordering under every omission (\autoref{tab:leaveone}, \autoref{fig:rank_intro}).

\begin{table*}[htbp]
\centering
\ntcaption{ACT scores after omitting one task}{Each column omits the named task and averages the other six scores in \autoref{tab:task_breakdown}C. Bold marks the results without handover.}
\label{tab:leaveone}
\ntsetup{9.0}{10.7}{2.8}{1.22}
\begin{tabular*}{\linewidth}{@{\extracolsep{\fill}\ntpad}l*{7}{r}@{\ntpad}}
\toprule
\ntheadrow
\nthead{Set and policy} & \nthead{S1} & \nthead{S2} & \nthead{S3} & \nthead{S4} & \nthead{S5} & \nthead{S6} & \nthead{S7}\\
\midrule
Initial ACT-Touch & 15.31 & 15.78 & 15.91 & 15.68 & \scorebest{05.69} & 15.73 & 11.79\\
Initial ACT-Vision & 06.53 & 06.33 & 06.45 & 06.38 & \scorebest{06.45} & 06.10 & 01.83\\
\addlinespace[2pt]
Second ACT-Touch & 07.04 & 07.22 & 07.22 & 06.68 & \scorebest{03.01} & 06.34 & 06.69\\
Second ACT-Vision & 01.76 & 02.06 & 02.16 & 02.24 & \scorebest{02.11} & 01.81 & 01.73\\
\bottomrule
\end{tabular*}
\end{table*}

\FloatBarrier
\section{O6 and L20 Cloud Evaluations}
\label{app:cloud}

\subsection{Effect of Image Resizing on O6 Scores}
\label{sec:o6_cloud}

\paragraph{Evaluation protocol.}
We tested six LinkerHand O6 policies under the same covered-bin rules as L20. We report the hands separately because their geometry, joint counts and tactile coverage differ and we could not verify matched initial states. The 350 scripted O6 demonstrations are excluded from the rankings (\autoref{tab:o6_companion}).

\paragraph{Progress with padded images.}
When padding preserved the image aspect ratio, none of 210 trials passed (\autoref{tab:o6_cloud}). Hard violations occurred in 152 trials, including all 30 cup stacks and 27 of 30 grasps. ACT-Touch reached every grasping stage in all five trials, yet violations capped its mean score at $15.00$ (\autoref{eq:episode_score}). The records do not identify the specific violations.

\begin{table*}[htbp]
\centering
\ntcaption{O6 cloud evaluation with padded images}{No policy passed any of the five trials per task with the covered bin. All S1--S4 scores were zero. The S1--S6 means use rounded scores.}
\label{tab:o6_cloud}
\ntsetup{9.0}{10.7}{2.8}{1.22}
\begin{tabular*}{\linewidth}{@{\extracolsep{\fill}\ntpad}l*{6}{r}@{\ntpad}}
\toprule
& \multicolumn{3}{c}{\nthead{Suite summary}} & \multicolumn{3}{c}{\nthead{Ball grasp (S7)}}\\
\cmidrule(lr){2-4}\cmidrule(lr){5-7}
\ntheadrow
\nthead{Policy} & \nthead{S1--S6} & \nthead{Mean $J$} & \nthead{Violations} & \nthead{Mean $J$} & \nthead{Progress $P$} & \nthead{Violations}\\
\midrule
ACT-Touch & 00.23 & 02.34 & 24/35 & 15.00 & 1.00 & 5/5\\
ACT-Vision & 00.45 & 01.52 & 28/35 & 07.95 & 0.49 & 3/5\\
\addlinespace[2pt]
SmolVLA-Touch & 00.33 & 00.89 & 28/35 & 04.28 & 0.31 & 5/5\\
SmolVLA-Vision & 00.31 & 00.80 & 27/35 & 03.75 & 0.25 & 5/5\\
\addlinespace[2pt]
Diffusion Policy (touch) & 00.00 & 00.58 & 26/35 & 04.05 & 0.31 & 5/5\\
Diffusion Policy (vision) & 00.00 & 00.26 & 19/35 & 01.80 & 0.16 & 4/5\\
\bottomrule
\end{tabular*}
\end{table*}

\paragraph{Dependence on grasping.}
With padding, touch-minus-vision score differences were $+0.81$ for ACT, $+0.09$ for SmolVLA and $+0.32$ for Diffusion Policy before rounding. Excluding S7 reversed the ACT ranking ($0.23$ versus $0.45$), narrowed the SmolVLA gap ($0.33$ versus $0.31$) and erased the Diffusion Policy gap. By comparison, on S7 in the second L20 evaluation, ACT-Vision made more progress than ACT-Touch ($0.47$ versus $0.25$) but incurred more violations and scored lower (\autoref{tab:clean}B).

\FloatBarrier

\paragraph{Direct resizing.}
Resizing O6 images directly to $384\times384$ pixels, as in training, coincided with higher scores for all six policies (\autoref{tab:current_cloud}). Across S1--S4, 23 of 24 policy--task combinations showed positive progress, up from zero. Only Diffusion Policy without touch remained at zero on S1. Violations rose to 185 of 210 trials and none passed. We retested both L20 SmolVLA policies and counted the four unchanged L20 results from \autoref{tab:clean}B only once.

\begin{table*}[htbp]
\centering
\ntcaption{Cloud scores before the evaluator revision}{Mean $J$ covers all seven tasks. Passes and violations count trials out of 35 per policy. The L20 ACT and Diffusion Policy results also appear in \autoref{tab:clean}B.}
\label{tab:current_cloud}
\ntsetup{9.0}{10.7}{2.8}{1.22}
\begin{tabular*}{\linewidth}{@{\extracolsep{\fill}\ntpad}l*{8}{r}@{\ntpad}}
\toprule
& \multicolumn{4}{c}{\nthead{LinkerHand L20}} & \multicolumn{4}{c}{\nthead{LinkerHand O6}}\\
\cmidrule(lr){2-5}\cmidrule(lr){6-9}
\ntheadrow
\nthead{Policy} & \nthead{Mean $J$} & \nthead{S7 score} & \nthead{Passes} & \nthead{Violations} & \nthead{Mean $J$} & \nthead{S7 score} & \nthead{Passes} & \nthead{Violations}\\
\midrule
ACT-Touch & 06.32 & 04.05 & 1 & 29 & 03.95 & 15.00 & 0 & 32\\
ACT-Vision & 01.98 & 03.52 & 0 & 29 & 04.04 & 15.00 & 0 & 32\\
\addlinespace[2pt]
SmolVLA-Touch & 01.02 & 04.50 & 0 & 20 & 02.74 & 07.88 & 0 & 31\\
SmolVLA-Vision & 03.80 & 20.94 & 1 & 27 & 01.94 & 03.23 & 0 & 29\\
\addlinespace[2pt]
Diffusion Policy (touch) & 00.69 & 03.00 & 0 & 27 & 02.94 & 15.00 & 0 & 29\\
Diffusion Policy (vision) & 00.58 & 02.85 & 0 & 29 & 02.37 & 10.35 & 0 & 32\\
\bottomrule
\end{tabular*}
\end{table*}

\paragraph{Partial credit.}
With direct resizing, both O6 ACT policies and Diffusion Policy with touch reached every S7 stage, yet all 15 trials incurred violations. Each policy averaged $15.00$ on S7. Across all tasks the touch-minus-vision differences were $-0.09$ for ACT, $+0.80$ for SmolVLA and $+0.57$ for Diffusion Policy before rounding. Omitting S7 reversed the Diffusion Policy ranking ($0.93$ versus $1.04$). \autoref{sec:revised_judge} reports the subsequent evaluation under revised rules.

\paragraph{Limits of the comparison.}
Archived judge hashes separate the six O6 entries in \autoref{tab:current_cloud} (\texttt{9b843cc44fdd0726}) from the 11 entries under the revised evaluator (\texttt{2fa1eb0eba036454}); we could not verify matched initial states or rendering settings. Excluding S1, both O6 ACT policies averaged $4.35$ after rounding, and all 18 combinations on S2--S4 showed progress. Even the unchanged L20 SmolVLA-Vision policy scored $3.15$ (0/5) and $20.94$ (1/5) on successive S7 evaluations. These comparisons cannot isolate the effects of resizing or hand design.

\FloatBarrier

\subsection{Changes Under the Revised Evaluator}
\label{sec:revised_judge}

The revised evaluator for the covered bin flags crushing only if ball deformation exceeds $12$\,mm for $50$\,ms. For trials reaching the touch stage, the motion window ends at the earlier onset of sustained force alone or sustained force with a tactile signal. The six L20 submissions remained unchanged. All six O6 submissions changed alongside the evaluator, so we cannot isolate either effect on O6.

\begin{table*}[htbp]
\centering
\ntcaption{Cloud scores under the revised evaluator}{Mean $J$ covers all seven tasks. Counts refer to 35 trials per policy. Both the evaluator and the O6 submissions changed.}
\label{tab:revised_cloud}
\ntsetup{9.0}{10.7}{2.8}{1.22}
\begin{tabular*}{\linewidth}{@{\extracolsep{\fill}\ntpad}l*{8}{r}@{\ntpad}}
\toprule
& \multicolumn{4}{c}{\nthead{LinkerHand L20}} & \multicolumn{4}{c}{\nthead{LinkerHand O6}}\\
\cmidrule(lr){2-5}\cmidrule(lr){6-9}
\ntheadrow
\nthead{Policy} & \nthead{Mean $J$} & \nthead{S7 score} & \nthead{Passes} & \nthead{Violations} & \nthead{Mean $J$} & \nthead{S7 score} & \nthead{Passes} & \nthead{Violations}\\
\midrule
ACT-Touch & 03.66 & 04.95 & 0 & 31 & 03.28 & 12.75 & 0 & 32\\
ACT-Vision & 02.05 & 04.65 & 0 & 29 & 05.58 & 27.12 & 1 & 31\\
\addlinespace[2pt]
SmolVLA-Touch & 00.78 & 03.00 & 0 & 20 & 01.67 & 04.50 & 0 & 30\\
SmolVLA-Vision & 01.45 & 05.40 & 0 & 26 & 01.52 & 04.50 & 0 & 32\\
\addlinespace[2pt]
Diffusion Policy (touch) & 00.54 & 03.00 & 0 & 26 & 01.02 & 05.25 & 0 & 24\\
Diffusion Policy (vision) & 00.63 & 02.77 & 0 & 29 & 02.05 & 09.30 & 0 & 29\\
\bottomrule
\end{tabular*}
\end{table*}

\paragraph{One pass in 420 imitation trials.}
Hard violations affected 161 of 210 L20 trials and 178 of 210 O6 trials (\autoref{tab:revised_cloud}). The only pass in this group was an O6 ACT-Vision grasp. Both O6 ACT policies averaged $P=0.85$ on S7, but ACT-Vision scored $27.12$ with four violations and ACT-Touch scored $12.75$ with five. Omitting S7 narrowed the ACT-Vision lead from $2.30$ to $0.29$ points. Five trials per task offer little evidence for a general advantage of either modality.

\begin{table*}[htbp]
\centering
\ntcaption{O6 violations under the revised evaluator}{Across six policies, 178 of 210 trials had at least one violation. Counts for individual rules can overlap. In S6, all 30 trials violated each of the four listed rules.}
\label{tab:o6_rules}
\ntsetup{8.9}{10.7}{2.7}{1.22}
\begin{tabularx}{\linewidth}{@{\ntpad}p{.21\linewidth}r@{\hspace{20pt}}X@{\ntpad}}
\toprule
\ntheadrow
\nthead{Task} & \nthead{Any} & \nthead{Violations by rule (number of trials)}\\
\midrule
S1 Slip recovery & 30/30 & Penetration (30), right-hand force (24), excess initial grip (11)\\
S2 Reorientation & 19/30 & External support (14), release gap (11), penetration (06)\\
S3 Blind insertion & 17/30 & Penetration (17), right-hand force (09)\\
S4 Unscrewing & 29/30 & Torque (21), base moved or released (14), left-hand force (12)\\
S5 Handover & 30/30 & Left-hand force (30), penetration (30), external support (25)\\
S6 Cup stacking & 30/30 & Wall, rim and base deformation (30 each), toppling (30)\\
S7 Ball grasp & 23/30 & Pre-contact motion (22), penetration (02), ball crushing (00)\\
\bottomrule
\end{tabularx}
\end{table*}

\paragraph{Overlapping contact violations.}
At least 97 of 210 O6 trials exceeded a penetration or hand-force limit (\autoref{tab:o6_rules}). To avoid double counting, we summed the highest count per task. All handovers exceeded both penetration and left-hand force limits. All cup-stacking trials triggered four violations. The counts cannot reveal which occurred first.

\paragraph{Finger motion before contact.}
Among 30 O6 grasps, crushing violations fell from 11 to zero and trials with any violation fell from 28 to 23. Of those 23, 21 exceeded only the motion limit, one exceeded both motion and penetration limits and one exceeded only the penetration limit. At least 11 of 15 tactile trials and 10 of 15 vision trials exceeded the motion limit. With at least two samples, a change in finger target above $0.06$\,rad from its initial value in the preceding $0.5$\,s triggers a flag in either direction. The flag alone cannot establish whether the fingers closed early.

\paragraph{Reference grasps.}
All 50 scripted O6 grasps in the revised dataset passed (mean $J=97.35$). These placements establish feasibility for that sample, which differs from the hidden trials and the archived demonstrations in \autoref{tab:o6_companion}.
\FloatBarrier

\subsection{Additional controls for search and grip}
\paragraph{Local search.}
In the local O6 intervention (\autoref{sec:paired_o6}), the baseline, gate alone and gate + search passed one, one and four of five development trials, respectively. We fixed the sweep and thresholds before running each controller once on 20 new initial states with matched ball positions. We excluded the pilot and development trials from all estimates.
On the 20 held-out trials, the gate-plus-search controller missed one grasp and exceeded the penetration limit once. In two other trials, the gate opened before sustained force began. Force and tactile readings jointly met the criterion for at most 35\,ms before judged touch, below the required 40\,ms. The respective finger targets changed by $0.141$ and $0.286$\,rad, exceeding the $0.06$\,rad limit (\autoref{app:contact_audit}).

\paragraph{Information given to the cloud controllers.}
For the skill-based submissions in \autoref{sec:o6_agents}, Direct received a lid height of 145\,mm and a sweep length of 110\,mm. Hybrid and Rules prescribed open-hand search after a stall. During the S7 sweep, Rules paused at the first tactile signal and required three positive observations to confirm contact. The local gate-plus-search controller required two (\autoref{sec:paired_o6}). Rules used ACT alone on the other tasks. The aggregate results do not identify which skills the agents selected.

\paragraph{Prompt limitations.}
Direct's instructions specified a lateral insertion limit of 35\,N instead of 15\,N and incorrectly ruled out partial credit after violations. The effect on decisions is unknown.

\paragraph{Alignment in slip recovery.}
E0--E2 align the reach with the can and target pad in the first camera image. Alignment alone raised full progress from three trials (A) to eight (E0), with two passes. Aligning frozen D gave four passes (E1). Training with noisy position corrections yielded 12 passes in 20 trials (E2, 60\%, 95\% Wilson interval 38.7--78.1\%). E2 gained eight passes and lost two relative to D (exact two-sided McNemar $p=0.109$ before adjustment). Training also differed, so the effect of alignment alone remains uncertain (\autoref{app:s1_ppo}).
E2 scored 100 in ten trials and passed every motion check. All eight failures exceeded the penetration limit, including four that reached every stage. Six also exceeded the force limit.

\subsection{Task routing and local development results}
\label{app:router}

\paragraph{Cloud configurations.}
The router matches keywords in the public instruction to a task. The frozen configuration assigns a separate residual PPO controller to each of S1--S5: the E2 checkpoint for S1 (\texttt{armE2\_vis\_tactile/\allowbreak s1\_residual\_ppo\_best.pt}), \texttt{s2\_a13\_it250}, \texttt{s3\_a8\_best}, \texttt{s4\_a4\_best} (iteration~79) and \texttt{s5\_a5\_it150}. For S6, a programmed controller (\texttt{s6\_controller~v2}) estimates cup offsets from the first image, adjusts a nominal trajectory and limits grip using fingertip readings. S7 uses ACT-Touch and search skills. The online configuration allows up to ten planner calls per trial. The offline configuration allows none. The task-specific routines for S1--S6 bypass the planner when loaded and selected. Unrecognized instructions fall back to the hybrid controller. We lack per-trial routing and call logs.

\paragraph{Leaderboard metadata.}
The three tracks cover end-to-end policies, offline reinforcement learning (RL) and contact controllers, and online agents. The repository name and network mode determine the layer tags. The training regime comes from the submission label or, if absent, the repository name. Zero-Shot entries use neither S1--S7 demonstrations nor simulator RL. Fine-Tuned entries train on public demonstrations without interactive RL. RL entries learn through interaction with the public simulator. Tags describe configurations, so a Sys2 agent such as Direct may still use tactile skills. Sys0 in a hybrid denotes contact control at the task command rate (28.57\,Hz for rigid tasks and 30\,Hz for deformable tasks). The local tests in \autoref{tab:o6_dev} use a separate 200\,Hz control interface.

\paragraph{Scope of the local records.}
We report the full offline development run, a second block of E2 trials and five S1 development runs with at least ten trials each on the 200\,Hz System~0 interface (\autoref{tab:o6_dev}). These records are separate from the cloud standings and the seven-controller analysis in \autoref{tab:s1_ppo}. We use the recorded task verdicts and count trials with any violation flag. The full run passed two trials each on S1 and S5, three on S6 and five on S7. We excluded incomplete runs and runs with platform or policy faults.

\begin{table*}[!htbp]
\centering
\ntcaption{Local O6 development results by control interface}{The first row covers five public seeds per task. Each subsequent row covers slip recovery only. Flags count trials with at least one hard violation. Rates describe the command interface. Repeated seeds and selected checkpoints preclude treating rows as independent replications.}
\label{tab:o6_dev}
\ntsetup{9.0}{10.7}{3}{1.20}
\begin{tabular*}{\linewidth}{@{\extracolsep{\fill}\ntpad}llrrrrr@{\ntpad}}
\toprule
\ntheadrow
\nthead{Controller} & \nthead{Tasks} & \nthead{Rate (Hz)} & \nthead{Seeds} & \nthead{Passes} & \nthead{Flags} & \nthead{Mean $J$}\\
\midrule
RUA-RL offline & S1--S7 & 028.57 & 20261--20265 & 12/35 & 22/35 & 37.47\\
Aligned tactile PPO (E2) & S1 & 028.57 & 30201--30220 & 08/20 & 10/20 & 48.62\\
\midrule
E2 wrapper & S1 & 200.00 & 30101--30110 & 05/10 & 05/10 & 53.90\\
E2 wrapper with guard & S1 & 200.00 & 30101--30110 & 06/10 & 04/10 & 64.95\\
Run B, iteration 166 & S1 & 200.00 & 30201--30220 & 02/20 & 15/20 & 18.00\\
Run B, iteration 466 & S1 & 200.00 & 30101--30120 & 11/20 & 07/20 & 60.35\\
Run B, iteration 466 & S1 & 200.00 & 30201--30220 & 12/20 & 07/20 & 63.70\\
\bottomrule
\end{tabular*}
\end{table*}

\paragraph{Control at 200\,Hz.}
System~0 supplies joint and tactile observations without camera frames. The E2 wrapper interpolates targets between recurrent updates every 35\,ms. Its optional guard responds to tactile peaks every 5\,ms. With the guard, three seeds changed from failure to pass and two changed in the opposite direction. Run B used a separate training run at 200\,Hz. Its training log records simulated alignment offsets. The early and later checkpoints reused the second block of seeds. These comparisons vary training, observations or control settings, so they cannot establish a benefit from increasing the command rate alone.

\FloatBarrier
\section{Datasheet for the Reference Trajectories}
\label{app:datasheet}
\small

\begin{enumerate}[leftmargin=1.5em,itemsep=1.5pt,topsep=2pt]
  \item \textbf{Purpose.} Scripted demonstrations support training and physical checks. We exclude them from policy rankings.
  \item \textbf{Task prompts.} Each hand has 50 demonstrations per task with distinct seeds. The benchmark accepts English and Chinese instructions. We list the default English prompts below.
  \begin{itemize}[leftmargin=1.2em,itemsep=1pt,topsep=1pt]
    \item \textbf{S1}. Grasp the aluminum can gently without pre-shock over-gripping, arrest slip under sudden downward load impulse using tactile feedback, and place it stably on the target zone.
    \item \textbf{S2}. Reorient the grasped object $+90^\circ$ about the palm $Z$ axis with palm facing downward using multi-finger tactile gaiting and zero external support.
    \item \textbf{S3}. Under complete camera blackout, search the hidden millimeter bore offset via compliant tactile probing and stably seat the peg into the hole.
    \item \textbf{S4}. Stabilize the unfixed bottle with the left hand while unscrewing and retaining the bottle cap with dexterous right-hand strokes.
    \item \textbf{S5}. Hand over the object from the left hand to the right hand in mid-air with continuous bilateral tactile contact overlap and zero drop.
    \item \textbf{S6}. Hover base craft cup B with the left hand while gently grasping, coaxially aligning, and nesting $8\,\text{g}$ deformable craft cup A with the right hand without crushing.
    \item \textbf{S7}. Sweep inside the opaque bin without pre-closing fingers, gently grasp the deformable therapy ball upon tactile contact without crushing, and transfer it to the sorting tray.
    \item \textbf{Changes in intent.} Alternative instructions select the left or right can in S1, exchange cup roles in S6 or specify a different source bin or ball color in S7.
  \end{itemize}
  \item \textbf{Recorded evidence.} Each trial pairs the task, seed and instruction with camera views, joint angles, tactile readings and commanded movements. At 200\,Hz the evaluator records object motion, contact forces, penetration and, in S6 and S7, deformation. This retains one in ten samples from rigid tasks and every sample from deformable tasks (\autoref{sec:exp_fusion}).
  \item \textbf{Licensing.} Both the public L20 and O6 reference trajectory cohorts (700 episodes total) and the simulation asset repository are released under the Apache License, Version 2.0, matching the Hugging Face and ModelScope dataset cards and manifests.
  \item \textbf{Selection.} Candidate pools varied by task (\autoref{tab:l20_demos}). We compared retained initial conditions with the sampling distributions using one-sample Kolmogorov--Smirnov (KS) tests (\autoref{sec:exp_signatures}). Retained L20 values spanned 90.2--100\% of the sampled ranges in S3, S4, S6 and S7 (all $p\ge0.149$). Hidden trials use separate seeds. Without trial-level initial conditions, aggregate scores cannot identify failures outside the demonstration range.
  \item \textbf{Load in S1.} Retained load ratios ranged from 1.51 to 2.39 on L20 (median 1.87, KS $D=0.290$, $p=3.3\times10^{-4}$) and from 1.51 to 2.46 on O6 (median 1.86, $D=0.248$, $p=0.0033$). All other L20 tests in S1 gave $p\ge0.10$.
  \item \textbf{Orientation in S2.} Only 0.61\% of candidate L20 seeds yielded retained trials. Initial yaw spanned $-21.25^\circ$ to $+0.25^\circ$ (median $-12.0^\circ$, two-sided KS $D=0.494$, $p=8.3\times10^{-12}$), covering 48.9\% of the uniform $\pm22^\circ$ sampling range and 35.8\% of the nominal task range. We detected no marginal shift in mass ($p=0.24$), friction ($p=0.91$) or horizontal position ($p\ge0.26$). O6 yaw spanned $-13.73^\circ$ to $-4.62^\circ$ (20.7\% coverage, KS $D=0.605$, $p=4.6\times10^{-18}$).
  \item \textbf{Availability.} We retain 350 public reference episodes per hand for at least five years (\autoref{tab:o6_companion}). The S7 records distinguish the open bin from the bin covered by bristles.
\end{enumerate}

\begin{table*}[htbp]
  \centering
  \ntcaption{Archived O6 demonstrations and fingertip contact}{All 50 demonstrations per task passed. Peaks are trial means of the largest finger sum and cell reading (ADC counts) and the most active cells per finger (out of 40). Contact is the share of frames with a nonzero signal.}
  \label{tab:o6_companion}
  \ntsetup{8.5}{10.1}{2.6}{1.18}
  \begin{tabular*}{\linewidth}{@{\extracolsep{\fill}\ntpad}lrrrrrr@{\ntpad}}
    \toprule
    \ntheadrow
    \nthead{Task} & \nthead{Seed span} & \nthead{Mean $J$ [range]} & \nthead{Finger peak} & \nthead{Cell peak} & \nthead{Active cells} & \nthead{Contact} \\
    \midrule
    S1 Slip recovery & 0991 & 99.97 [099.2, 100.0] & 517.5 & 119.6 & 16.1 & 69.3\% \\
    S2 Reorientation & 7754 & 93.23 [092.2, 094.7] & 361.4 & 104.8 & 11.0 & 44.0\% \\
    S3 Blind insertion & 0096 & 98.28 [096.7, 099.8] & 676.4 & 136.6 & 15.2 & 65.6\% \\
    S4 Unscrewing & 0065 & 96.58 [095.0, 096.7] & 446.2 & 105.2 & 16.4 & 91.4\% \\
    S5 Handover & 0088 & 95.09 [094.6, 095.8] & 434.2 & 100.8 & 14.6 & 72.8\% \\
    \midrule
    S6 Cup stacking & 0156 & 94.45 [093.5, 095.4] & 092.7 & 016.2 & 28.4 & 62.4\% \\
    S7 Ball grasp & 0160 & 94.06 [093.7, 094.7] & 069.9 & 012.2 & 20.2 & 38.6\% \\
    \bottomrule
  
\end{tabular*}
\end{table*}

\FloatBarrier
\section{L20 Policy Scores by Task}
\label{app:checklist}

\begin{table*}[!htbp]
\centering
\ntcaption{L20 policy scores by task}{Each mean covers five trials. A and B give the task scores behind \autoref{tab:main_baselines}. B omits SmolVLA-Vision because its local open-bin scores are unavailable. C gives the cloud scores for \autoref{tab:leaveone}.}
\label{tab:task_breakdown}
\ntsetup{8.9}{10.5}{3}{1.19}
\begin{tabular*}{\linewidth}{@{\extracolsep{\fill}\ntpad}l*{7}{r}@{\ntpad}}
\toprule
\ntheadrow
\nthead{Policy} & \nthead{S1} & \nthead{S2} & \nthead{S3} & \nthead{S4} & \nthead{S5} & \nthead{S6} & \nthead{S7}\\
\midrule
\multicolumn{8}{@{\ntpad}l@{\ntpad}}{\ntpanel{A}{Open bin, hidden cloud trials}}\\
ACT-Touch & 03.08 & 01.80 & 00.90 & 00.90 & 25.31 & 06.15 & 27.23\\
ACT-Vision & 00.00 & 01.20 & 01.57 & 00.45 & 04.65 & 03.45 & 60.07\\
SmolVLA-Touch & 00.90 & 01.50 & 00.00 & 00.68 & 00.60 & 01.35 & 06.00\\
SmolVLA-Vision & 00.00 & 00.60 & 00.00 & 01.12 & 00.00 & 05.33 & 03.75\\
Diffusion Policy (touch) & 00.00 & 00.00 & 00.45 & 00.00 & 00.00 & 02.25 & 03.30\\
Diffusion Policy (vision) & 00.00 & 00.00 & 00.00 & 00.00 & 00.00 & 02.25 & 03.60\\
\midrule
\multicolumn{8}{@{\ntpad}l@{\ntpad}}{\ntpanel{B}{Open bin, local trials}}\\
ACT-Touch & 00.45 & 01.80 & 00.90 & 01.35 & 15.75 & 04.05 & 47.18\\
ACT-Vision & 00.38 & 00.90 & 00.45 & 00.00 & 14.32 & 02.92 & 42.70\\
SmolVLA-Touch & 00.00 & 01.50 & 00.00 & 01.80 & 03.08 & 02.40 & 32.64\\
Diffusion Policy (touch) & 00.00 & 00.00 & 00.00 & 00.00 & 00.00 & 02.25 & 05.70\\
Diffusion Policy (vision) & 00.30 & 00.00 & 00.00 & 00.00 & 00.00 & 02.25 & 04.35\\
\midrule
\multicolumn{8}{@{\ntpad}l@{\ntpad}}{\ntpanel{C}{Covered bin, successive ACT cloud evaluations}}\\
Initial ACT-Touch & 04.05 & 01.20 & 00.45 & 01.80 & 61.76 & 01.50 & 25.13\\
Initial ACT-Vision & 00.90 & 02.10 & 01.35 & 01.80 & 01.35 & 03.45 & 29.10\\
Second ACT-Touch & 01.95 & 00.90 & 00.90 & 04.12 & 26.14 & 06.15 & 04.05\\
Second ACT-Vision & 03.30 & 01.50 & 00.90 & 00.45 & 01.20 & 03.00 & 03.52\\
\bottomrule
\end{tabular*}
\end{table*}

\FloatBarrier

\end{document}